\documentclass[10pt,twocolumn,letterpaper]{article}

\usepackage[pagenumbers]{cvpr}      

\usepackage{microtype}

\usepackage{colortbl} 
\definecolor{dPos}{HTML}{2CA02C}
\definecolor{dNeg}{HTML}{D62728}
\usepackage{placeins} 
\usepackage{float}    
\usepackage{capt-of}  
\usepackage{textcomp}

\definecolor{mSalmonn}{HTML}{2E9B5F}
\definecolor{mOmniMem}{HTML}{0A5235}
\definecolor{mTextMem}{HTML}{16548F}
\definecolor{mGatedVL}{HTML}{2F80C9}
\definecolor{mSimpleStream}{HTML}{4D9BE6}
\definecolor{mQwenTwoFive}{HTML}{7FB3E8}
\definecolor{mQwenThree}{HTML}{A8D4F5}
\definecolor{mReMA}{HTML}{F4A261}
\definecolor{mLightOmni}{HTML}{D95926}
\definecolor{mMThree}{HTML}{5B3FB0}

\definecolor{cvprblue}{rgb}{0.21,0.49,0.74}
\usepackage[pagebackref,breaklinks,colorlinks,allcolors=cvprblue]{hyperref}

\def\confName{CVPR}
\def\confYear{2027}

\title{A Systematic Study of Long-Context Streaming \\ Audiovisual Memory Representations for Embodied Agents}

\author{%
Haochen Zhang\textsuperscript{1} \quad
Sachit Mahajan \quad
Omid Alizadeh \\
Richard Kim \quad
Yonatan Bisk\textsuperscript{1} \quad
Luca Carlone\textsuperscript{2} \\[2pt]
{\normalsize \textsuperscript{1}Carnegie Mellon University \qquad
\textsuperscript{2}Massachusetts Institute of Technology}
}

\makeatletter
\patchcmd{\@maketitle}{\vspace*{24pt}}{\vspace*{10pt}}{}{}
\patchcmd{\@maketitle}{\vspace*{12pt}}{\vspace*{0pt}}{}{}
\makeatother

\begin{document}

\twocolumn[{%
\maketitle
\vspace{-2.25em} 
\begin{center}
    \includegraphics[width=0.92\textwidth]{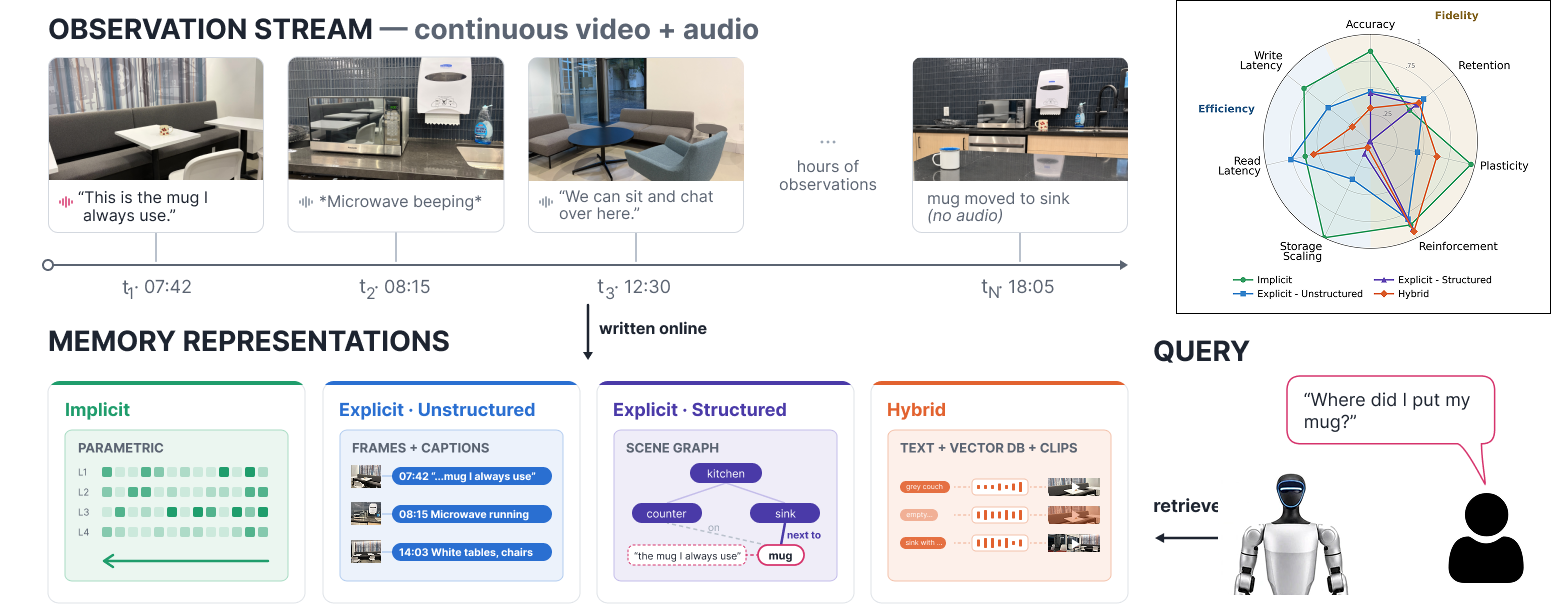}
    \captionof{figure}{Embodied agents need to form memories of long-context, streaming, and multi-modal data, to support downstream tasks. 
    We investigate performance and tradeoffs arising from different memory representations (evaluating both their fidelity and efficiency), analyze bottlenecks in the most promising methods, and propose enhancements to improve memory retention while maintaining efficient operation.
    }
    \label{fig:teaser}
\end{center}
\vspace{0.5em}
}]

\begin{abstract}
Long-term embodied agents operation requires a persistent memory they can update in real time and query for reasoning. Scaling this memory to a deployed system however, remains challenging due to finite storage, increasing multimodal context, and latency constraints. Thus we ask, what makes a useful memory representation for embodied agents? Recent work has proposed many ways to represent memory, yet their evaluations are primarily focused on one or two metrics, and often in a full-context non-streaming manner, making it difficult to compare.
Instead, we implement a systematic evaluation protocol across existing representation paradigms by defining a set of necessary key performance indicators and corresponding probes. We organize existing streaming audiovisual memory methods into a taxonomy of implicit, raw, structured, and hybrid paradigms, and select representative state-of-the-art methods per category. Then, we measure memory \emph{fidelity} in terms of accuracy, retention, reinforcement, and plasticity, as well as \emph{efficiency}-related indicators such as storage, read and write latency. Applying this evaluation protocol, we find clear tradeoffs between fidelity and efficiency across different representations and identify gaps in the state of the art. Finally, we target the best holistic method to identify its memory retention bottlenecks and design an extension which improves retention while maintaining efficient operation.
\end{abstract}

\section{Introduction}
\label{sec:intro}

Embodied agents operating as user assistants should be able to work in an always-on manner, consuming audio and visual inputs in real-time and storing them as context for future tasks. In applications including domestic robotics, this could involve remembering conversations, instructions, or actions to answer questions, provide reminders, or complete tasks later in time.  
While humans have the ability to remember highly multimodal sensory experiences over their lifetime and selectively query this memory, such a capability is still lacking in deployed robotics systems. Multimodal binding and ingestion of streaming data under compute and latency constraints, scaled over long deployments, is an open problem for the field, with attempts reliant on scaling context windows of language models. These challenges are exacerbated by the fact that the agent does not know \textit{a priori} what questions will be asked, or what memory to prioritize. 

The key question, therefore, is \textbf{what makes a useful memory structure for capturing embodied multimodal experience?} In the computer vision domain, there exists prior work in video reasoning, streaming video understanding, and omnimodal reasoning, however little prior work is focused on methods that combine all the above capabilities for embodied deployment. Prior video reasoning methods treat the memory problem as an offline search and retrieval task~\cite{VideoRAG, VideoLLaMA, VideoLLM, VideoChat}, and benchmarks focus on the vision modality alone \cite{VideoMME, VSIBench, LongVideoBench, MVBench, MLVU}. While streaming video methods \cite{HERMES, Flash-VStream, StreamForest, StreamOV, OmniMem, video-SALMONN-S} focus on efficient online ingestion, they are frequently evaluated on unimodal or short video benchmarks \cite{StreamingBench, OVOBench}. Omnimodal models handle audiovisual input \cite{SEATS, Light-Omni, OmniZip, Qwen-Omni, Gemini, Llama} but are not always tested in a streaming fashion on corresponding benchmarks \cite{DailyOmni, WorldSense, OmniVideoBench, LVOmniBench}. 
Most recently, the field has shifted towards agentic memory methods with iterative retrieval and reasoning \cite{REMA, Light-Omni, M3-Agent, LensWalk}. While extensive in number, prior work has approached the multimodal memory problem largely by focusing on a few individual properties, metrics, or tasks at a time, leading to inconsistent comparisons between methods, and an unclear picture of whether these methods can operate in real-time for deployment. In particular, existing work proposes varying representations of memory and it remains a debate which representations should be used. 

To better understand where the state of the art (SOTA) sits, we provide a holistic assessment of different memory representations by introducing a necessary set of memory tests. First, we organize existing methods into a taxonomy and select representative SOTA methods in each. Going beyond question-answering accuracy alone and inspired by memory tests from human psychology, we define a set of key performance indicators (KPIs) and corresponding tests that cover cognitive memory capabilities such as retention, reinforcement, and plasticity, as well as efficiency metrics. Using existing video memory datasets, we evaluate methods across the KPIs and analyze how different memory representations perform as a function of context length and complexity. Finally, we take the best existing method as a case study, identify bottlenecks in memory retention, and propose an extended memory selection and retrieval method to improve retention while maintaining short-term accuracy. 
In summary, our contributions are as follows:

\begin{itemize}
    \item A taxonomy of audiovisual memory representations and a set of necessary KPIs to evaluate memory systems for embodied agents.
    
    \item A systematic evaluation and comparison of diverse memory representations on streaming audiovisual memory, covering 7 axes across efficiency and fidelity.
    
    \item A robust memory-read adapter for fine-grained retrieval that improves retention of the best existing method by 13.9 percentage points.
\end{itemize}

\begin{table*}[t]
  \centering
  \caption{Breakdown of evaluated memory systems. $^*$Proprietary backbone in the original method replaced with Qwen3-VL-8B.}
  \label{tab:methods}
  \setlength{\tabcolsep}{4pt}
  \resizebox{\linewidth}{!}{%
  \begin{tabular}{lllllll}
    \toprule
    \textbf{Category} & \textbf{Method} & \textbf{Backbone(s)} & \textbf{Memory unit} & \textbf{Write mechanism} & \textbf{Read mechanism} & \textbf{Segment (s)} \\
    \midrule
    Implicit & \textcolor{mSalmonn}{\textbf{Video-SALMONN S}}~\cite{video-SALMONN-S} & Qwen3-VL-8B + Whisper & TTT fast weights + token cache & Encode, TTT update, token pruning & Generation over pruned cache & 64 \\
             & \textcolor{mOmniMem}{\textbf{OmniMem}}~\cite{OmniMem} & video-SALMONN-2+ (Qwen3-VL-8B + Whisper) & Fixed-size compressed KV cache & Encode, prune KV cache & Generation over compressed KV cache & 64 \\
    \midrule
    Explicit - & \textcolor{mTextMem}{\textbf{TextMemory}} & Qwen3-VL-8B + Whisper & Timestamped captions + transcript & Caption + transcribe each segment & LLM generation over full caption log & 10 \\
    Unstructured & \textcolor{mSimpleStream}{\textbf{SimpleStream}}~\cite{SimpleStream} & Qwen3-VL-8B & Last 4 frames (1\,fps, FIFO) & Decode + buffer & VLM generation over frame window & 1 \\
             & \textcolor{mGatedVL}{\textbf{Gated VL Buffer}} & Qwen3-VL-8B + Whisper & Keyframes + captions of new segments & Caption segments + select keyframes & VLM generation over frames + captions & 10 \\
             & \textcolor{mQwenTwoFive}{\textbf{Qwen2.5-Omni-7B}}~\cite{Qwen-Omni} & Qwen2.5-Omni-7B & Raw A/V in context & -- & Full forward pass & N/A \\
             & \textcolor{mQwenThree}{\textbf{Qwen3-Omni-30B}}~\cite{Qwen-Omni} & Qwen3-Omni-30B-A3B & Raw A/V in context & -- & Full forward pass & N/A \\
    \midrule
    \begin{tabular}[t]{@{}l@{}}Explicit -\\Structured\end{tabular} & \textcolor{mMThree}{\textbf{M3-Agent}}~\cite{M3-Agent} & Qwen2.5-Omni-7B (FT) + Qwen3-32B (FT) & Multimodal user entity graph & Entity + event extraction into graph & Iterative graph search + VLM generation & 30 \\
    \midrule
    Hybrid & \textcolor{mReMA}{\textbf{ReMA}}~\cite{REMA} & Qwen3-VL-8B$^*$ + Whisper & Vector-indexed captions + raw video & Caption + transcribe clips & Agent search + video inspection + generation & 300 \\
           & \textcolor{mLightOmni}{\textbf{Light-Omni}}~\cite{Light-Omni} & Qwen2.5-Omni-7B (FT) + Whisper & Vector-indexed multi-level captions & Caption segments and summarize & Top-k caption retrieval + generation & $\leq$30 \\
    \bottomrule
  \end{tabular}}
  \vspace{-1em}
\end{table*}

\section{Related Work}
\label{sec:related_work}

\textbf{Video Reasoning.}
Long-video understanding has advanced through video-language models such as LLaVA-Video~\cite{LLaVA-Video}, VideoLLaMA~\cite{VideoLLaMA}, LongVILA~\cite{LongVILA}, and retrieval-based methods~\cite{VideoRAG}. Many methods treat this task as an offline retrieval task and handle only vision as a single modality. Omnimodal models, including the Qwen Omni family~\cite{Qwen-Omni} take audio as input, though the video is provided in full context and searched with respect to the question. More recently, agentic approaches build and search an external memory with foundation models. M3-Agent~\cite{M3-Agent} maintains long-term multimodal memory graphs, ReMA~\cite{REMA} answers questions through iterative inspection of video segments, and WorldMM~\cite{WorldMM} adaptively retrieves episodic, semantic, and visual memories. These methods are promising for memory-based reasoning, but how they scale in efficiency is less characterized. 

\textbf{Streaming Video Models.}
Streaming video models process frames as they arrive and maintain a bounded memory queried at  question time instead of taking the video full-context. Representative methods include StreamForest~\cite{StreamForest}, Flash-VStream~\cite{Flash-VStream}, HERMES~\cite{HERMES}, ReMem~\cite{ReMem}, and SEATS \cite{SEATS}, which adapts pretrained offline video-language models to streaming input without additional training. 
SelectStream~\cite{SelectStream} treats streaming memory as a budgeted allocation problem. These works are typically evaluated in terms of QA accuracy together with responsiveness measures such as time-to-first-token (TTFT) \cite{patel2024splitwise}. Most focus on visual input, with a few audiovisual exceptions: StreamOV~\cite{StreamOV}, video-SALMONN~S~\cite{video-SALMONN-S}, and \cite{SelectStream}.

\textbf{Embodied Agent Memory.}
Memory for embodied agents involves combining multiple modalities into compressed representations. RoboMME~\cite{RoboMME} compares memory representations for robot policies through 16 simulated tasks covering temporal, spatial, object, and procedural memory. Its focus is on short-horizon manipulation tasks. Also in the manipulation domain, IMPRINT~\cite{IMPRINT} learns to encode multimodal robot streams into latent memory through a reconstruction objective. M3-Agent~\cite{M3-Agent} is closest to our application: it simulates household robot memory over long multimodal streams and contributes both a benchmark and an agentic QA method. A related line of work, including Spatial-TTT~\cite{Spatial-TTT}, focuses on spatial memory, using fast weights as a compact streaming memory of 3D scene information. These approaches capture geometric structure that is complementary to the audiovisual memory we study.

\textbf{Memory Evaluation Benchmarks.}
Across neuroscience, NLP, computer vision, and robotics, a number of memory benchmarks have been proposed. Common video reasoning benchmarks \cite{VideoMME, LVBench, VideoEvalPro, QAEgo4D} only test the vision modality offline while streaming video benchmarks \cite{OVOBench, StreamingBench} often involve shorter content.
More recent benchmarks such as MMOU~\cite{MMOU} and TraceAV-Bench~\cite{TraceAVBench} contain longer audiovisual content. MM-Lifelong~\cite{REMA} provides multimodal footage at day, week, and month scales. We use datasets of this kind as the source of QA content and augment them when needed to test specific KPIs. Additional related datasets and their properties are in the Supplementary.
Several recent works examine streaming evaluation analyses closer to our work. SimpleStream~\cite{SimpleStream} reveals a bias in existing benchmarks for a recent-vision shortcut. StreamingEval~\cite{StreamingEval} compares offline and online video-LLMs under a fixed token budget to measure efficiency and accuracy.
ReMem~\cite{ReMem} tests memory retention through needle-in-a-haystack (NIAH) probes and improves retention of existing VLMs. 
A concurrent work, MeMoREval~\cite{MeMoREval}, is similarly motivated, but proposes a benchmark to evaluate task memory in simulation, and considers a smaller set of memory representations. 
\section{Taxonomy, Metrics, and Memory Tests}
\label{sec:task}

We cast every method as a streaming memory system $\mathcal{M}$ that observes an audiovisual stream $x_{1:T}$ in segments and must later answer a question $q$ at time $t_q$ without knowing $q$ or $t$ in advance. 
We split every method's computation into a \emph{write} phase, comprising all query-independent work that builds the memory representation $m_t$ (e.g., encoding, captioning, test-time weight updates, KV compression, graph insertion) at each segment, and a \emph{read} phase, comprising all query-dependent work (e.g., retrieval, prefill over memory, and generation). Segments range from 10 seconds to 5 minutes depending on the method. 
Next, we first introduce a taxonomy of memory representations (\cref{sec:taxonomy}), define key performance indicators (\cref{sec:kpi}), and present the benchmarks we use for our memory tests (\cref{sec:benchmarks}). 

\subsection{Taxonomy of Memory Representations}
\label{sec:taxonomy}

We categorize existing representations of memory into the four categories below. \cref{tab:methods} lists examples of each.

\begin{itemize}
\item \textbf{Implicit Memory} 
includes representations where the memory has been compressed into a latent or parametric space, 
such that there no longer exists a direct human-readable mapping between video segments to units of memory.
This includes parametric model weights (e.g., test-time training) and KV caches.

\item \textbf{Explicit Unstructured Memory}
is defined as memory that maintains a flat sequential order, spanning one or multiple modalities. This includes image frames, audio segments, text captions, or combinations of these. 

\item \textbf{Explicit Structured Memory}
consists of one or more modalities (e.g., text, images), organized in a relational or hierarchical structure. Memory of this form can include temporal trees, knowledge graphs, or scene graphs.

\item \textbf{Hybrid Memory}
involves a combination of the former representation types, often consisting of multiple memory banks storing different representations and retrieved through an agentic orchestrator.
\end{itemize}

Within each category, we choose a few representative SOTA methods as baselines, see \cref{tab:methods}. To compare with the full-context non-streaming case, we also evaluate the proprietary Gemini-Flash-3.8 model \cite{google_gemini_3_8_flash} and use two Qwen-Omni models as open-source counterparts.

\begin{figure*}[t]
  \centering
  \begin{subfigure}[t]{0.3\linewidth}\centering
    \includegraphics[width=\linewidth]{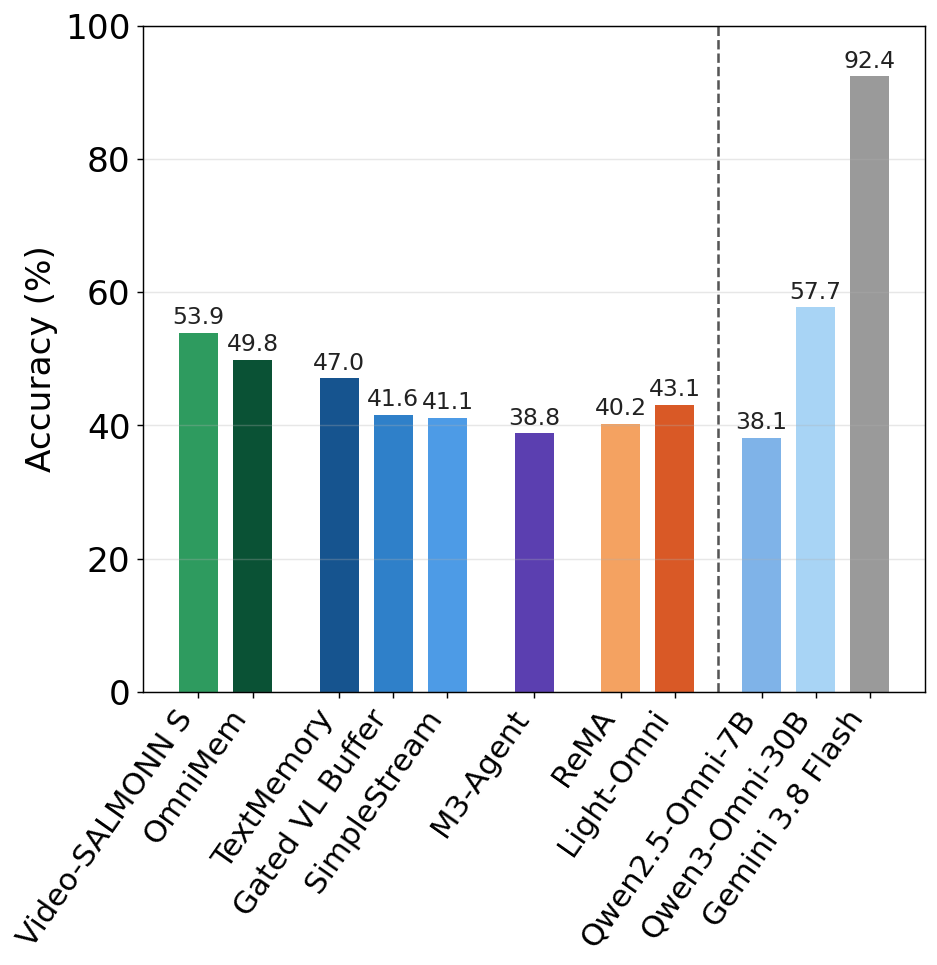}
    \caption{MMOU-mini (5{,}000 q)}\label{fig:acc_mmou}
  \end{subfigure}\hfill
  \begin{subfigure}[t]{0.3\linewidth}\centering
    \includegraphics[width=\linewidth]{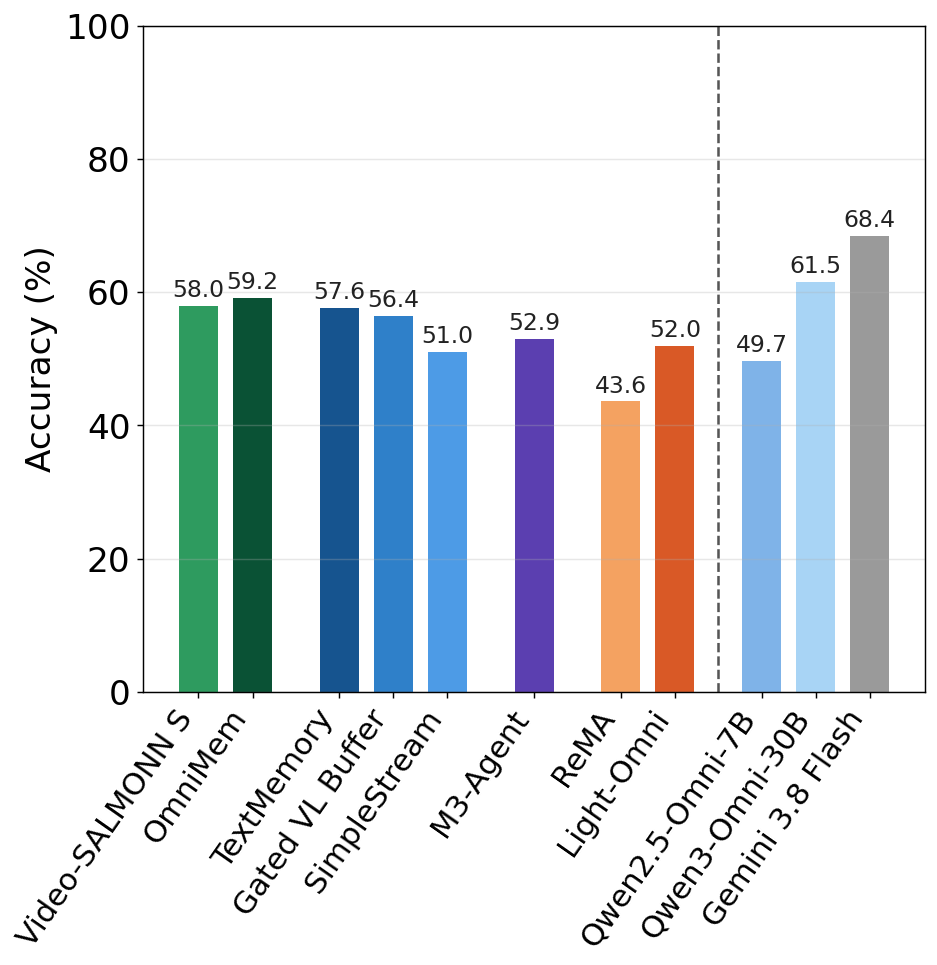}
    \caption{TraceAV-Bench (2{,}200 q)}\label{fig:acc_traceav}
  \end{subfigure}\hfill
  \begin{subfigure}[t]{0.3\linewidth}\centering
    \includegraphics[width=\linewidth]{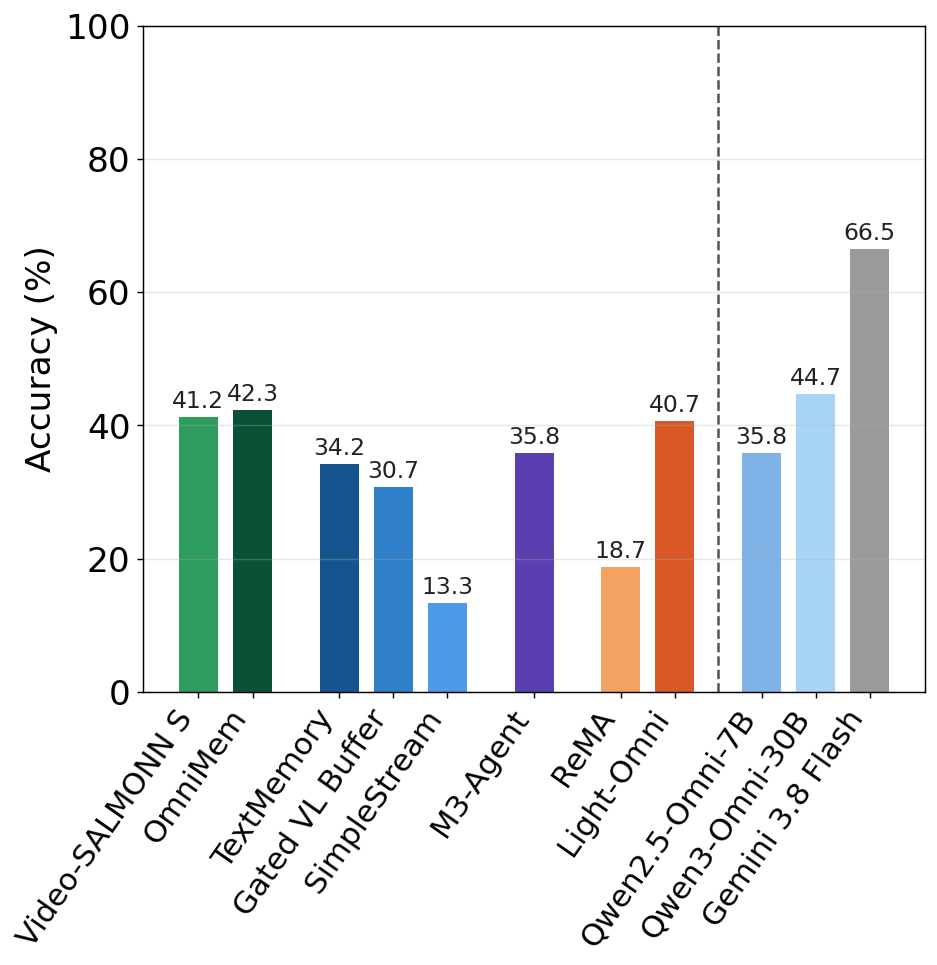}
    \caption{M3-Bench-robot (1{,}276 q)}\label{fig:acc_m3bench}
  \end{subfigure}
  \caption{\mbox{{\bf Accuracy} over (a) MMOU-mini, (b) TraceAVBench, and (c) M3-Bench-robot. Full-context methods are on the right.}}
  \label{fig:accuracy}
  \vspace{-1.5em}
\end{figure*}

\subsection{Key Performance Indicators (KPIs)}
\label{sec:kpi}
To holistically evaluate memory representations, we measure necessary performance indicators covering multiple aspects of fidelity and efficiency. For efficiency, we define three KPIs: \textit{storage scaling}, \textit{write latency}, and \textit{read latency}. To test the fidelity of memory representations, we go beyond accuracy and take inspiration from the field of psychology \cite{johnson1994sources, brown1958some, delis2000california, roediger2006test, kirchner1958age} by testing for \textit{retention}, \textit{plasticity}, and \textit{reinforcement}. 
Let $T$ be the video duration and $m_T$ the memory state after the full stream has been written. We define the following KPIs: 

\begin{enumerate}
\item \textbf{Storage scaling:} the size $S(T)$ in bytes of the persistent memory $m_T$ carried from ingestion to right before query time, as a function of $T$. 
\item \textbf{Write latency:} wall-clock time of the query-independent write phase, as a function of $T$. A real-time streaming system typically needs a write time less than the ingested segment duration to remain online.

\item \textbf{Read latency:} wall-clock time of the query-dependent read phase given a fully written memory, as a function of $T$. For full-context models, which defer all computation to query time, the whole forward pass counts as read and the write time is effectively zero.

\item \textbf{Accuracy:} multiple-choice accuracy or judged accuracy (open-ended) on the questions a method answers. Together with \emph{coverage} ---the fraction of questions answered without OOM, timeout, or context overflow--- this is the most common indicator used in related work.

\item \textbf{Retention:} how well a method can recall evidence from further back in time. Reported as $R(\tau)$, 
retention is defined as the fraction of questions answered correctly right after the relevant event, and that are still answered correctly after $\tau$ minutes ($\tau \in \{10,20,30,40\}$). To test delays of up to 40 minutes, videos are padded with similar non-evidence clips from the same video. This KPI is inspired by retention memory tests from psychology \cite{roediger2006test}, including tests when the content after the evidence contains similar-looking distractor information \cite{brown1958some}.

\item \textbf{Plasticity (preference revision):} how flexible memory is to being \emph{updated} when a stored detail changes. Measured as percent accuracy \textit{pre} update, immediately \textit{post} update, and at the \textit{end} of the video. This test is inspired by the \emph{N-back task} in psychology for measuring human response to rapidly changing short-term information \cite{kirchner1958age} and the \emph{continued influence effect}, which demonstrated a bias towards initial information rather than a revision \cite{johnson1994sources}.
For embodied agents, this ability to do a targeted, real-time memory overwrite or update is important as users can update their preferences and objects can change locations.

\item \textbf{Reinforcement:} whether the memory improves with repetition. This is reported as accuracy as a function of $n$ where $n \in \{1,2,3,4,5\}$ is the number of repetitions. Typical human memory retains information better through replay. 
Tests such as the \emph{California Verbal Learning Test} \cite{delis2000california} measures acquisition rate over time for multi-trial repetitions. Using a similar protocol for audiovisual input, we aim to understand whether existing systems can take advantage of replay.

\end{enumerate}

\subsection{Benchmarks and Memory Tests}
\label{sec:benchmarks}

We use three existing long-context audiovisual QA benchmarks as sources of questions with grounded evidence for our evaluations, and augment a fourth dataset to design a custom plasticity test. The datasets are chosen to cover desired benchmark features and to span diverse video content. 

\textbf{MMOU-mini} \cite{MMOU}. 5{,}000 multiple-choice questions over 2{,}841 videos up to 60 minutes long, 
with broad domain coverage, annotated evidence intervals, and 10-choice multiple-choice questions with hard distractors.

\textbf{TraceAV-Bench} \cite{TraceAVBench}. 2{,}200 multiple-choice questions over 578 long videos up to 140 minutes long requiring multiple evidence ``hops''. The dataset has been chosen to test explicit multi-hop reasoning and long-context videos.

\textbf{M3-Bench-Robot} \cite{M3-Agent}. Egocentric videos recorded from a household robot perspective up to 58 minutes long with 1{,}276 open-ended questions about people, objects, and events. This dataset is the closest to our target application of household robot memory, with humans conversing and performing daily activities.

\textbf{Preference-revision dialogues in PersonaMem.} Existing benchmarks for audiovisual memory rarely probe the update of a fine-grained piece of information. 
Simplifying and modifying chat outlines in PersonaMem \cite{PersonaMem}, we generate 118 two-speaker conversation videos for 437 preference update threads. Each speaker first establishes a preference and later revises it as: \emph{supersede}, \emph{addition}, or \emph{deletion}. Further details on this benchmark are in the supplementary material.

Samples and statistics from each dataset are shown in the supplementary. Efficiency and accuracy is measured across the first three benchmarks, the retention and reinforcement probes use augmented subsets of MMOU-mini, and the plasticity probe uses augmented data on top of PersonaMem.

\section{Memory Test Results}
\label{sec:eval_framework}

\begin{figure*}[t]
  \centering
  \includegraphics[width=\linewidth]{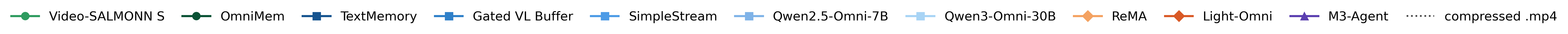}\\[2pt]
  \begin{subfigure}[t]{0.31\linewidth}\centering
    \includegraphics[width=\linewidth]{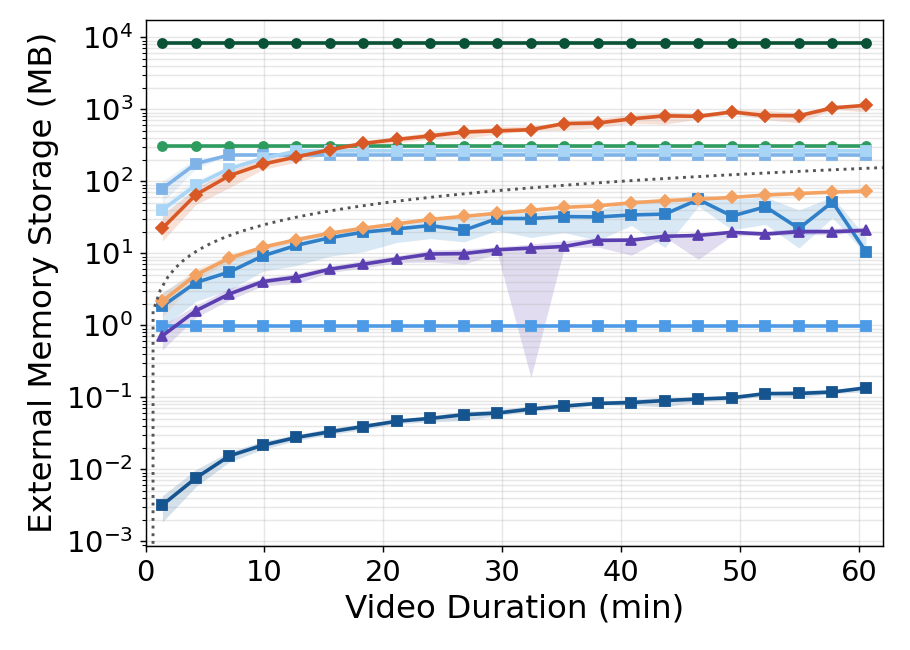}
    \caption{MMOU-mini}\label{fig:storage_mmou}
  \end{subfigure}\hfill
  \begin{subfigure}[t]{0.31\linewidth}\centering
    \includegraphics[width=\linewidth]{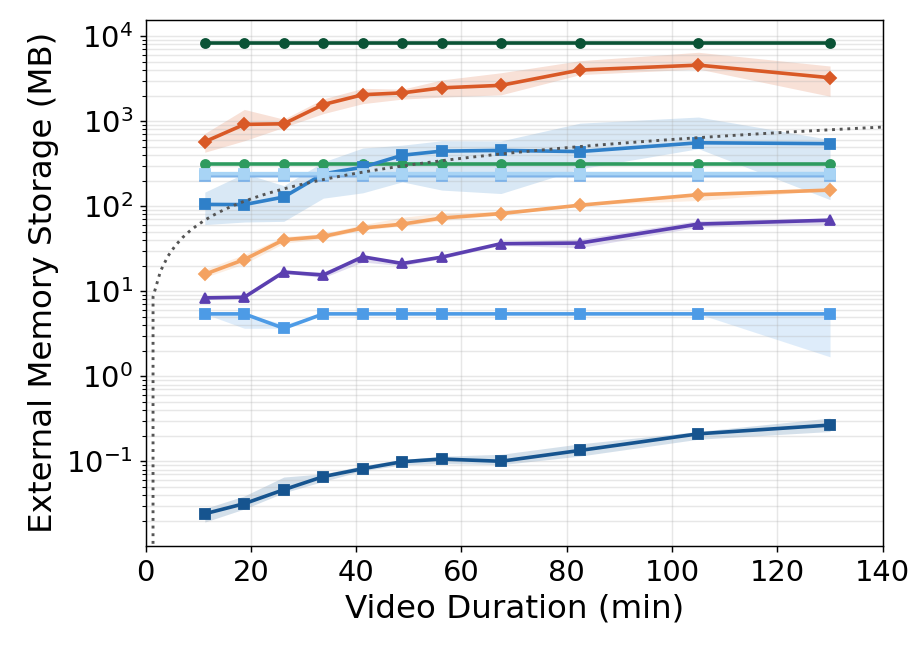}
    \caption{TraceAV-Bench}\label{fig:storage_traceav}
  \end{subfigure}\hfill
  \begin{subfigure}[t]{0.31\linewidth}\centering
    \includegraphics[width=\linewidth]{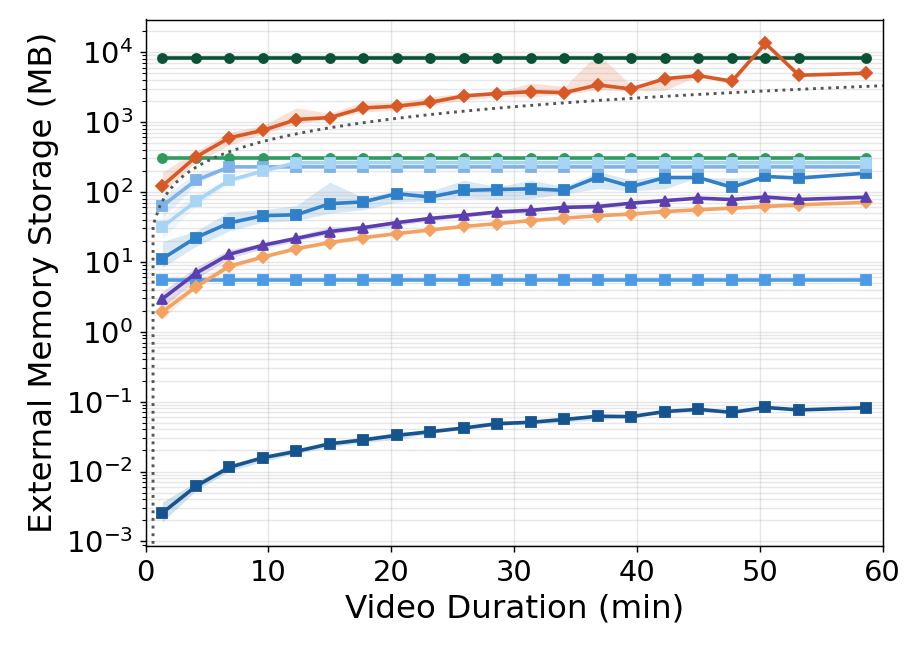}
    \caption{M3-Bench-robot}\label{fig:storage_m3bench}
  \end{subfigure}
  \caption{{\bf Storage.} External memory size vs.\ input video length. Shaded band is the interquartile range for that video duration bin. Dashed line: the compressed mp4 video file size. Note: M3-Agent hangs on the longest TraceAV-Bench videos (storage extrapolated).} 
  \label{fig:storage_main}
  \vspace{-1em}
\end{figure*}
\begin{figure}[t]
  \centering
  \includegraphics[width=0.84\linewidth]{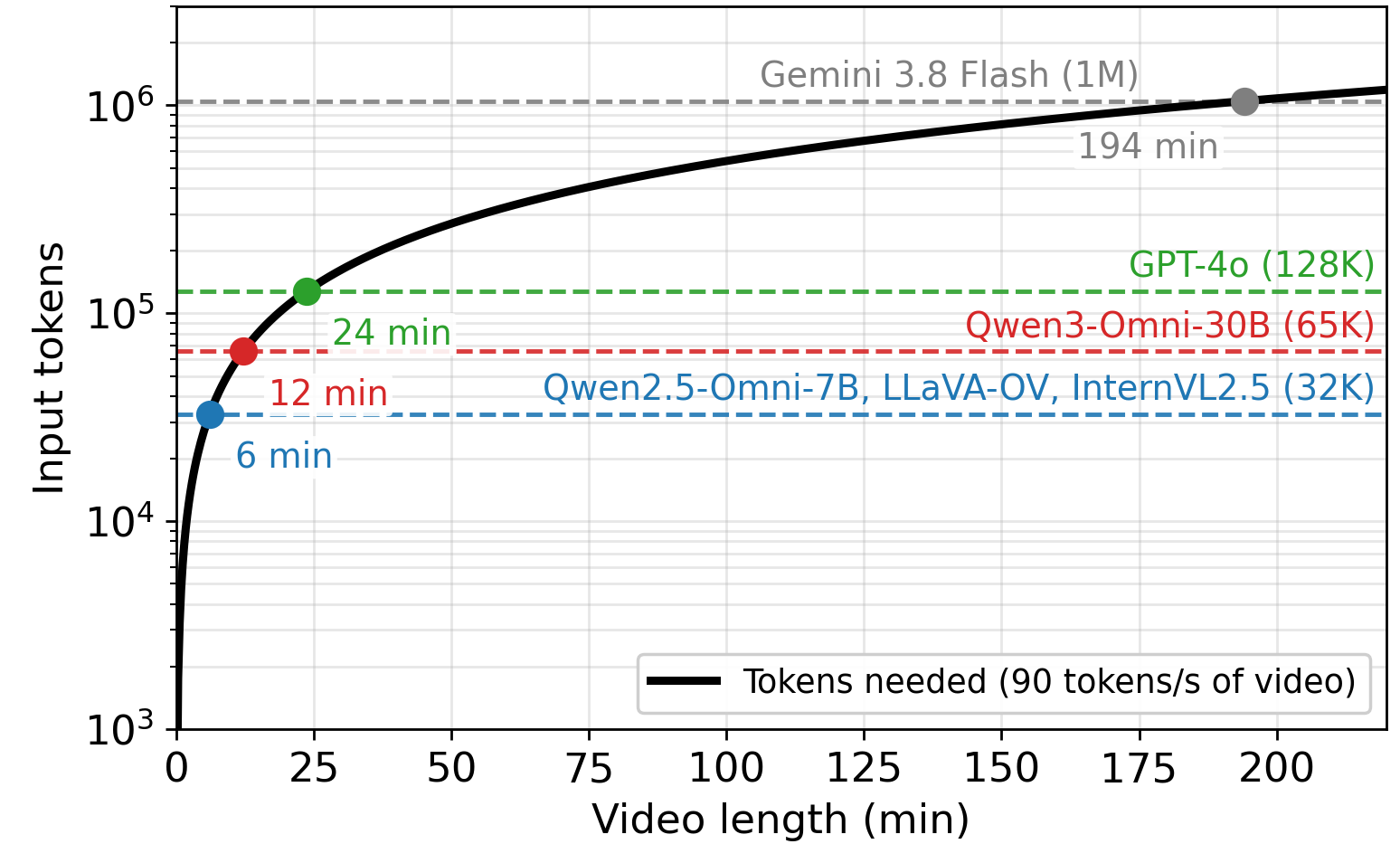}
  \caption{\textbf{Context capacity of current full-context MLLMs.} Input tokens needed versus video length at 90 tok/s.}
  \label{fig:ctx_capacity}
  \vspace{-1.5em}
\end{figure}
\begin{figure*}[t]
  \centering
  \includegraphics[width=\linewidth]{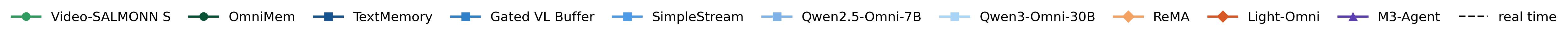}\\[2pt]
  \begin{subfigure}[t]{0.32\linewidth}\centering
    \includegraphics[width=\linewidth]{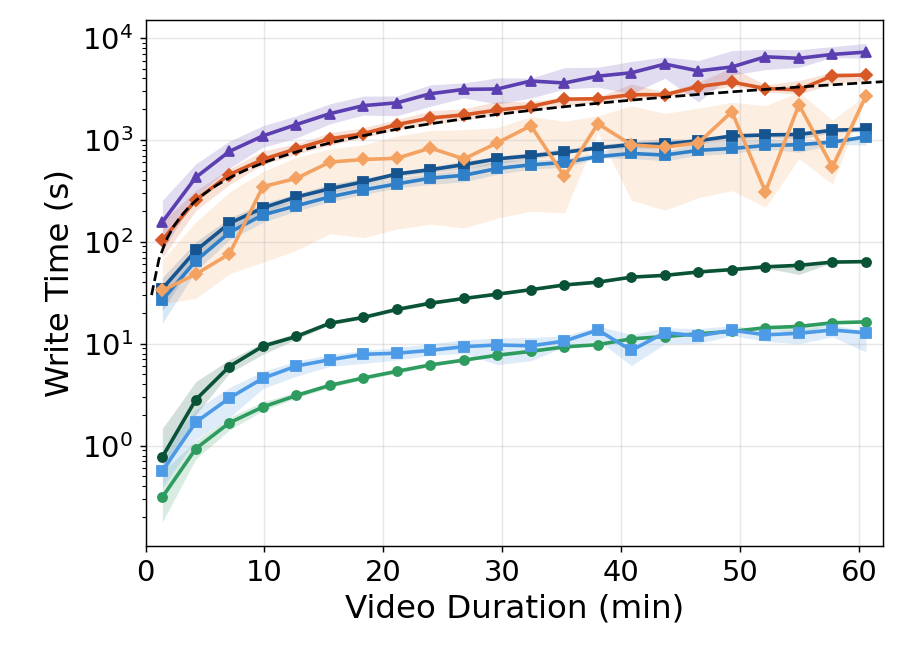}
    \caption{Write, MMOU-mini}\label{fig:write_mmou}
  \end{subfigure}\hfill
  \begin{subfigure}[t]{0.32\linewidth}\centering
    \includegraphics[width=\linewidth]{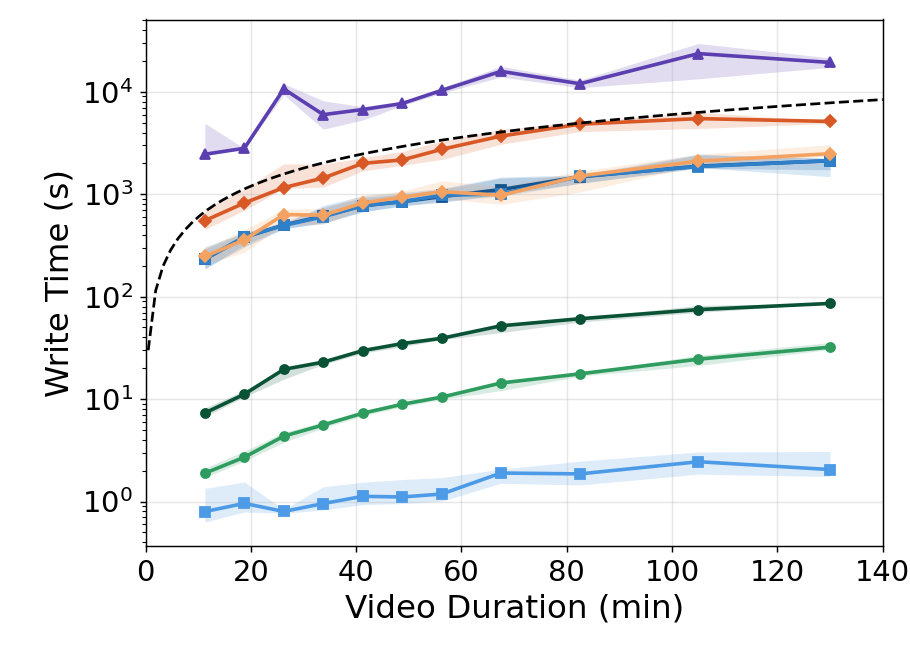}
    \caption{Write, TraceAV-Bench}\label{fig:write_traceav}
  \end{subfigure}\hfill
  \begin{subfigure}[t]{0.32\linewidth}\centering
    \includegraphics[width=\linewidth]{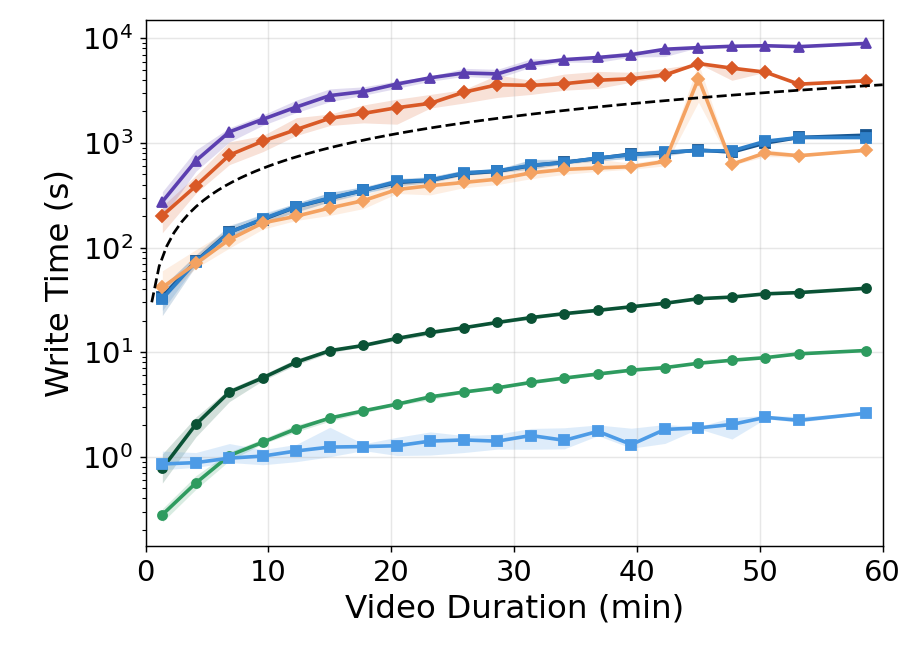}
    \caption{Write, M3-Bench-robot}\label{fig:write_m3bench}
  \end{subfigure}
\\[4pt]
  \begin{subfigure}[t]{0.32\linewidth}\centering
    \includegraphics[width=\linewidth]{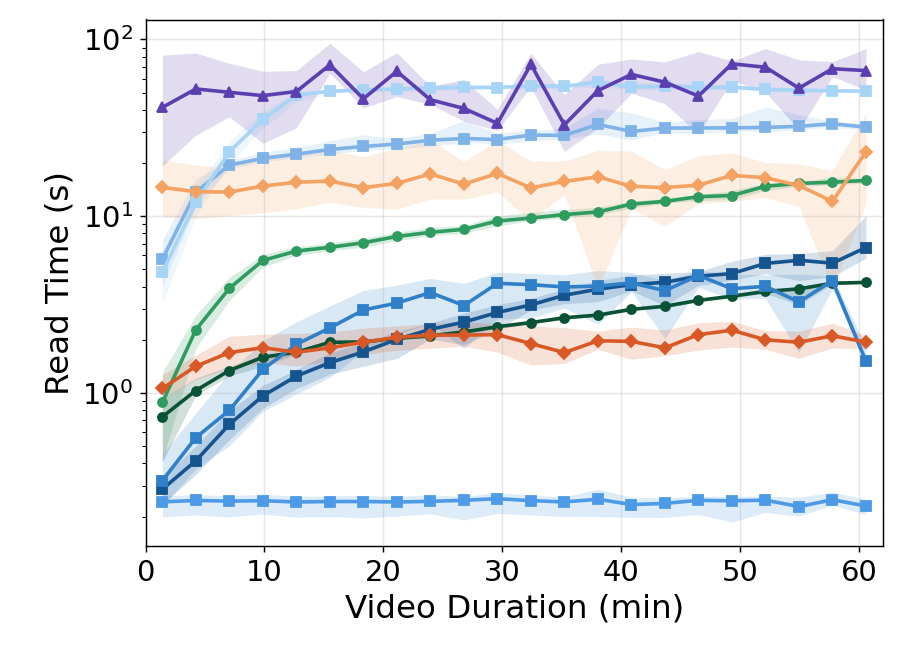}
    \caption{Read, MMOU-mini}\label{fig:read_mmou}
  \end{subfigure}\hfill
  \begin{subfigure}[t]{0.32\linewidth}\centering
    \includegraphics[width=\linewidth]{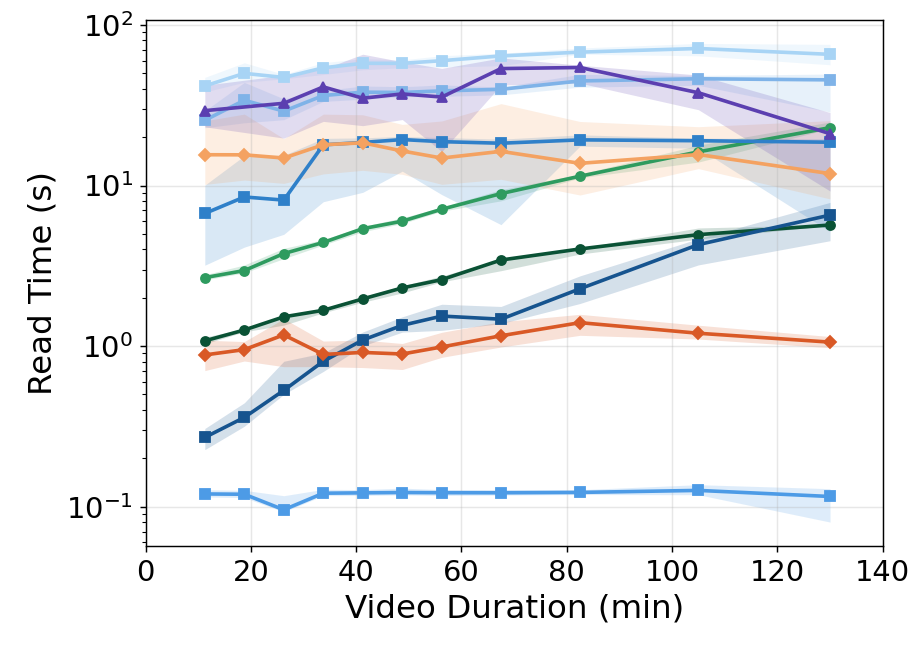}
    \caption{Read, TraceAV-Bench}\label{fig:read_traceav}
  \end{subfigure}\hfill
  \begin{subfigure}[t]{0.32\linewidth}\centering
    \includegraphics[width=\linewidth]{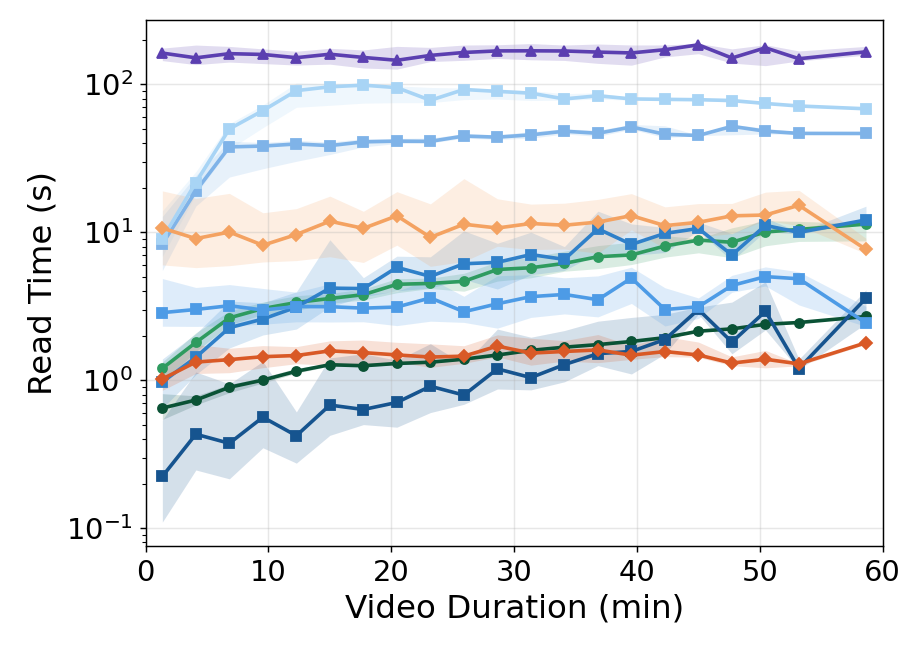}
    \caption{Read, M3-Bench-robot}\label{fig:read_m3bench}
  \end{subfigure}
  \caption{{\bf Write time} (top), excluding full-context models, and {\bf read time} (bottom) vs.\ video length. Dashed line: real time write.}
  \label{fig:latency_main}
  \vspace{-1.5em}
\end{figure*}

We test the methods in \cref{tab:methods} for accuracy (\cref{sec:accuracy}), efficiency (\cref{sec:efficiency}), and fidelity
(\cref{sec:res_retention}).
To ensure fairness, we follow this protocol: 1) fidelity to released configurations of each model, 2) using a unified answering model where possible, and 3) hardware consistency using a single NVIDIA L40S 48GB GPU unless more RAM is required.
Implementation details are given in the supplementary.

\subsection{Overall Accuracy Comparison}
\label{sec:accuracy}

The overall accuracy comparison for all methods across the three benchmarks is shown in~\cref{fig:accuracy}. As we will see shortly, accuracy alone does not provide the full picture of the performance of the different representations.
Among all streaming methods, implicit methods (green) are consistently the strongest in accuracy overall, with simple explicit methods such as TextMemory and Gated VL Buffer being competitive. However, these methods all score below 60\% across benchmarks, indicating significant room for improvement. A detailed breakdown of accuracy by question type is in the Supplementary. We observe Qwen3-Omni-30B and Gemini-Flash-3.8 have high performance as full-context offline models. As these models take in the entire observation stream into context at once, the memory retrieval problem becomes an NIAH task \cite{wu2025visual}. Gemini significantly outperforms all streaming methods on MMOU-mini and M3-Bench-robot, with a smaller gap on TraceAV-Bench, indicating that multi-hop temporal reasoning remains challenging. A key question is then, why not use full-context models as ``memory''? Examining the context capacity of current models (\cref{fig:ctx_capacity}), even the largest proprietary models can only handle up to 3 hours of context before requiring some form of compression of raw observations, while practical deployments may stretch to multiple days, weeks, or months. Even if the context length of new models continues to scale, using full-context methods in lieu of memory systems requires storing all raw context as it streams in, resulting in significant storage costs. Without compressing the input stream, this entails storing gigabytes of raw data per minute (e.g., 720p at 30FPS). With re-encoding and video compression, videos up to 60-70 minutes stored on disk already surpass methods such as Video-SALMONN S that keep memory constant (\cref{fig:storage_main}).

\subsection{Efficiency: Storage and Latency}
\label{sec:efficiency}

\paragraph{Compression/storage scaling.}

While many memory systems have similar accuracy, examining how their storage scales with increasing observations reveals key tradeoffs. \cref{fig:storage_main} shows the memory size in MB as the length of the streamed video increases. With the exception of both implicit memory methods (Video-SALMONN S, OmniMem) and SimpleStream which all have constant memory, all other systems have linearly scaling memory as the input context increases. Explicit unstructured methods such as TextMemory and the Gated VL Buffer are guaranteed to scale worse as information is directly appended over the observation stream without any deletion or replacement. Other forms of explicit memory such as M3-Agent scales slightly slower as the graph structure allows for stored entities such as faces to stay static through repeated occurrences. While implicit forms of memory stored in KV caches or parametric weights can take up more storage on shorter videos, 
these methods scales gracefully and often outperforms competitors after 20-30 minutes of content. Storage variance for one method across benchmarks depends on what it stores. M3-Agent for example, stores a multimodal graph focused on entities and events, scaling better on content with repeated entities where the number of entity nodes remains constant.

\paragraph{Write Latency.}
\cref{fig:latency_main} (top) shows that almost all methods scale linearly in memory write time as the input length increases, with only the simple frame memory in SimpleStream scaling slower. However, there are clear gaps in absolute write time between methods, with hybrid and explicit structured memory methods incurring the highest write-time latency. These memory systems (Light-Omni and M3-Agent) require embedding, captioning, summarizing, and multiple MLLM calls per segment. Light-Omni for example, takes up to 15 minutes to process 10 minutes of observations. Other explicit memory methods such as TextMemory with audio transcription per segment also have high latency, whereas implicit methods (Video-SALMONN S and OmniMem) that rely on gradient updates or embedding calls builds compressed memory significantly faster. Overall, if we take real-time performance as having a write time equal to or less than the duration of arriving input context, all methods except for Light-Omni and M3-Agent meet this bar. While some existing work reports standard metrics such as time-to-first-token (TTFT) \cite{OmniMem, SelectStream, Flash-VStream}, this only quantifies memory read and QA time assuming a pre-built memory, while the time it takes to build memory online is crucial to consider when designing embodied systems.

\paragraph{Read Latency.}

Examining how the read and write latencies for different methods scale with input context reveals a different tradeoff. For read time latency (\cref{fig:latency_main} bottom), all memory representations scale linearly except for the structured explicit memory (purple) and hybrid memory (orange). These systems, M3-Agent, ReMA, and Light-Omni, while poorly scaling in write time, leverage agentic search loops with a fixed iterations for read. While they scale better with increasing context length, the read latency is consistently high, varying between 10-80 seconds for M3-Agent and ReMA. Despite having a fixed size memory, both the implicit methods (green), Video-SALMONN S and OmniMem, have increasing read times due to query-time selection of an increasing number of input tokens up to the maximum context length of the answering model. However, the read latency for these methods and other representations remain under $\sim$10 seconds for context up to 60 minutes. Overall, none of these methods have read latency suitable for real-time operation. Existing work in human-robot communication on perceived notions of responsiveness has determined that users expect system responsiveness of $\sim$1s second, with satisfaction dropping significantly after 2.5-3 seconds for factual queries \cite{shiwa2008quickly, miller2025timing}. Even for proprietary model APIs, we find that mean API query times ranged from 11 to 20 seconds for passing in a full-context videos (details in Supplementary). Thus, existing multimodal memory approaches have significant room for improvement for read latency.

\subsection{Fidelity: Retention, Plasticity, Reinforcement}
\label{sec:res_retention}

\subsubsection{Retention probe}
\label{sec:retention_probe}
\begin{figure}[t]
  \centering
  \includegraphics[width=\linewidth]{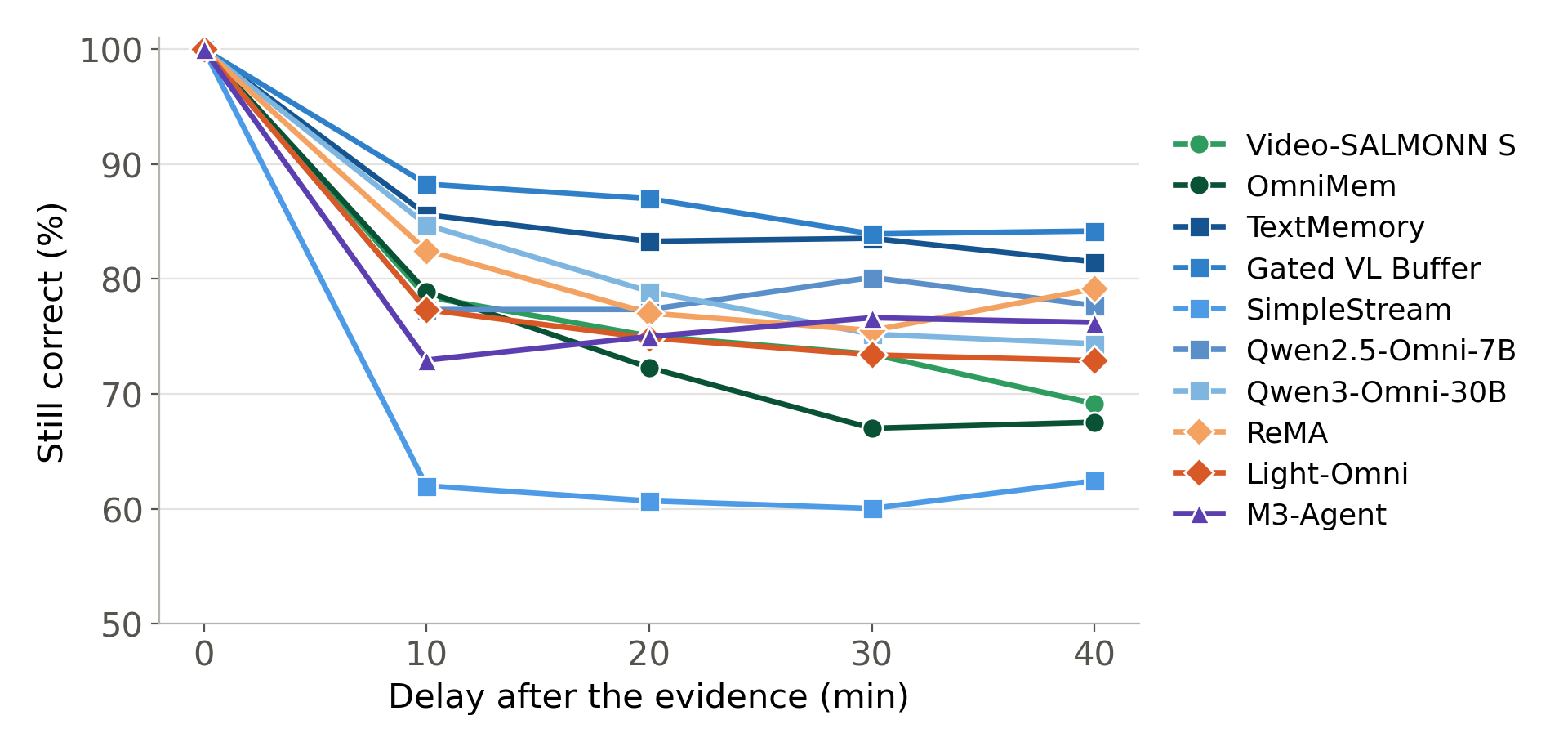}
  \caption{{\bf Retention.} Percentage of questions still answered correctly with increasing time delay after the evidence.}
  \label{fig:retention800}
  \vspace{-1em}
\end{figure}

Probing memory systems by asking the same question as more ``distractor'' context follows the evidence allows us to pinpoint where retention starts decaying.  \cref{fig:retention800} plots retention, the percentage of questions still answered correctly after 10, 20, 30, and 40 minutes.
We observe that all methods decay immediately starting around 10 minutes of delay. Methods like SimpleStream which prioritize recent frame windows and exploit recency biases in data decays the fastest. Across methods, TextMemory and Gated VL Buffer have the best retention, as they continue appending context, with the reduced performance being a read-side NIAH problem instead.
Here, we observe a major disadvantage of implicit memory systems, Video-SALMONN S, and OmniMem, on long-context retention as the accuracy decreases rapidly, dropping 20\% after just a 10-minute delay. 
We provide more insights and improvements in~\cref{sec:experiment}.

\subsubsection{Plasticity probe}
\begin{figure}[t]
  \centering
  \includegraphics[width=\linewidth]{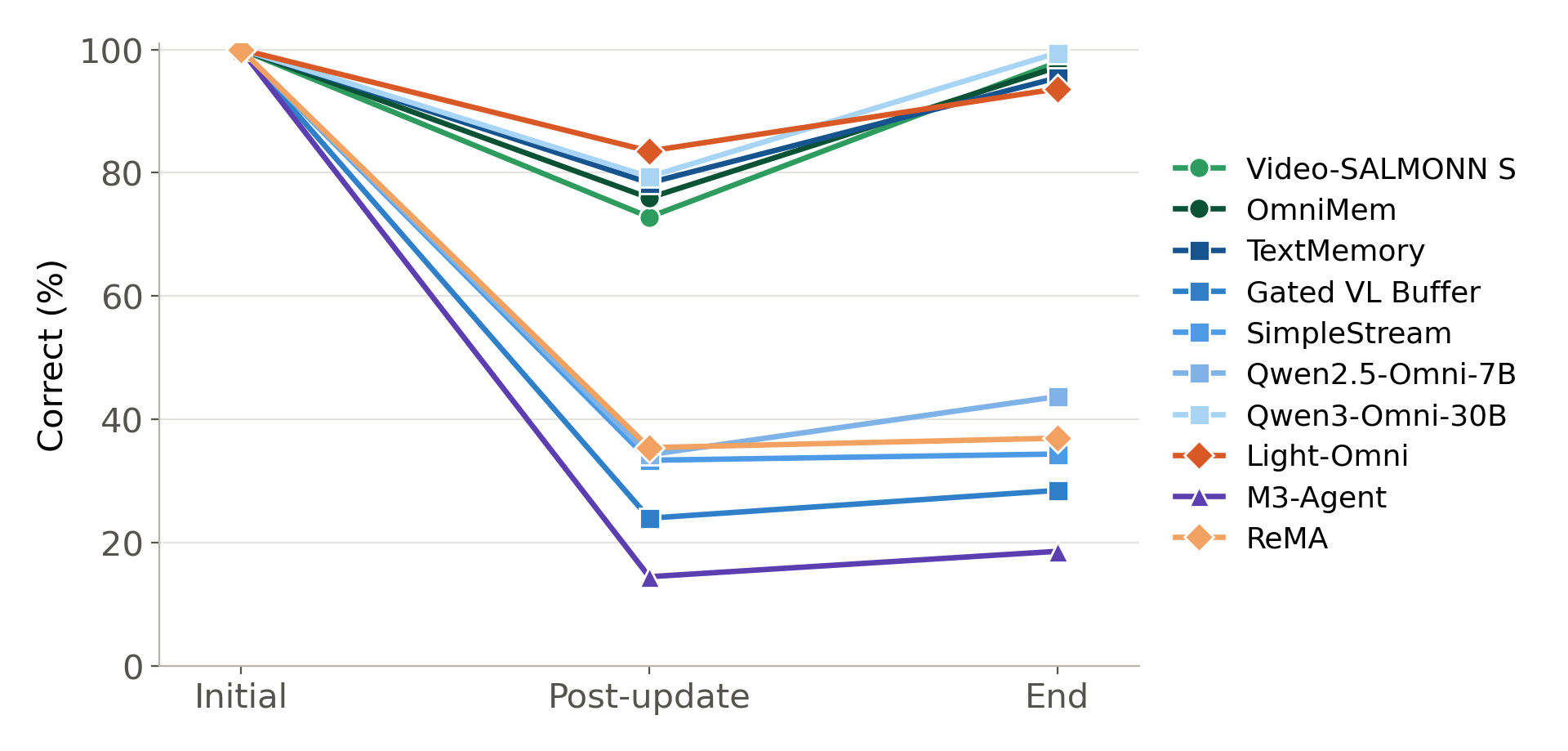}
  \caption{{\bf Plasticity.}  QA accuracy before, right after, and farther after a fine-grained information update.}
  \label{fig:plasticity_main}
  \vspace{-0.5em}
\end{figure}

To quantify the plasticity of each memory system, we augment conversation data where a specific detail is updated later in conversation and probe the memory system with the same question initially, right after the update, and at the end of the video. The initially correct question accuracy and how it changes is shown in Fig. \ref{fig:plasticity_main}. We find that how well methods reflect the change immediately depends on the frequency of memory writes (segment size), and whether fine-grained details such as one sentence in a long conversation are captured in the representation. For most of the systems we benchmark, there is a drop of ~20\% real-time information right after the update, but the updated preference is captured by the end of the video. 
A number of methods such as the Qwen variants, SimpleStream, ReMA, and M3-Agent do not reflect these fine-grained updates overall. This is likely because these methods do not capture detailed audio transcription (SimpleStream), focus on higher-level visual changes (ReMA, M3-Agent), or do not have the update infrastructure to capture fine-grained differences over time (Qwen variants).

\subsubsection{Replay/reinforcement probe}

\begin{table}[t]
  \centering
  \caption{\textbf{Reinforcement under repetition}. Change in \% accuracy from $n=1$ to $n=5$ repetitions.}
  \label{tab:redundancy}
  \scriptsize
  \setlength{\tabcolsep}{6pt}
  \begin{tabular}{lc}
    \toprule
    Method & $\Delta$Accuracy ($n=5$) \\
    \midrule
    \textcolor{mSalmonn}{\textbf{Video-SALMONN S}} & \cellcolor{dPos!35}+3.9 \\
    \textcolor{mOmniMem}{\textbf{OmniMem}}         & \cellcolor{dPos!15}+1.0 \\
    \textcolor{mTextMem}{\textbf{TextMemory}}      & \cellcolor{dPos!15}+1.0 \\
    \textcolor{mGatedVL}{\textbf{Gated VL Buffer}} & \cellcolor{dPos!29}+3.0 \\
    \textcolor{mSimpleStream}{\textbf{SimpleStream}}    & \cellcolor{dPos!15}+1.0 \\
    \textcolor{mQwenTwoFive}{\textbf{Qwen2.5-Omni-7B}} & \cellcolor{dNeg!35}$-$8.8 \\
    \textcolor{mQwenThree}{\textbf{Qwen3-Omni-30B}}  & \cellcolor{dPos!33}+3.6 \\
    \textcolor{mMThree}{\textbf{M3-Agent}}        & \cellcolor{dPos!29}+3.0 \\
    \textcolor{mReMA}{\textbf{ReMA}}              & \cellcolor{dPos!35}+4.2 \\
    \textcolor{mLightOmni}{\textbf{Light-Omni}}      & \cellcolor{dPos!25}+2.5 \\
    \bottomrule
  \end{tabular}
\vspace{-1.2em}
\end{table}

Finally, we evaluate how QA accuracy changes when content is replayed by repeating a subset of videos from MMOU-mini $n$ times and asking the same question. The change in accuracy after five repetitions is shown in Table \ref{tab:redundancy}. We find that unlike human memory, repetition only reinforces recall slightly for all methods. We hypothesize this is because most methods have a similarity gate or pruning phase that reduces redundant information storage.
Video-SALMONN S has the highest accuracy gain from repetition, likely because the parametric weights go through gradient updates as the content repeats and directly alters the memory tokens. 

\section{Improving Retention of Implicit Memory}
\label{sec:experiment}

From our evaluation we observe that implicit memory methods such as Video-SALMONN S and OmniMem perform the best holistically, offering a better trade-off between fidelity and efficiency. 
We note however that implicit methods are weaker in their memory retention, as memory is directly overwritten as more context streams in and what is retained in memory is difficult to observe. Taking the Video-SALMONN S model as a case study, we conduct a series of studies to pinpoint where the retention bottleneck is. We then use these findings to propose an improved version of the model, showing that retention and overall QA accuracy can be improved without sacrificing efficiency.

\subsection{Case Study: Analysis of Memory Bottlenecks}
\label{sec:bottleneck}

\paragraph{Memory pipeline.}
To identify the bottlenecks in performance and specifically retention, we decompose Video-SALMONN S~\cite{video-SALMONN-S} into three parts:
\textbf{Encode:} Vision tokens are encoded through an external fast-weight MLP updated by test-time gradient steps. \textbf{Write / evict:} A fixed token memory budget of 32k holds encoded vision and audio tokens with cosine similarity merging when it overflows. \textbf{Read:} At question time, a question-attention top-$k$ inside the LLM selects 4k query-relevant tokens from the 32k tokens. 
To identify bottlenecks in this pipeline, we replace each part at a time with an oracle that has the ground-truth evidence window $[t_s,t_e]$. ``Oracle read'' ensures the 4k input context has evidence tokens within, while ``Oracle crop'' means only the evidence clip is given to the model without other context.

\begin{table}[t]
  \centering
  \caption{\textbf{Video-SALMONN S accuracy} on 117 longest MMOU-mini videos. Each row removes one source of performance loss.} 
  \label{tab:oracle_ladder}
  \small
  \setlength{\tabcolsep}{3pt}
  \begin{tabular}{lcc}
    \toprule
    Read / input & TTT on & TTT off \\
    \midrule
    Default 4K read                     & 44.4 & 43.6  \\
    Oracle read of the memory           & 59.8 & 61.5  \\
    Oracle crop (evidence clip only)    & 70.1 & 70.9 \\
    \bottomrule
  \end{tabular}
  \vspace{-1.3em}
\end{table}

\paragraph{Findings.} 
\cref{tab:oracle_ladder} shows that the \emph{fast weight encoding is not the bottleneck} in performance as removing it (``TTT off'') only changes accuracy by 1\%. We hypothesize this is because the cosine-based token eviction and pruning stage later removes most of the encoding variance and irrelevant tokens. Next, we find that there is \emph{some retention decay due to the cosine-similarity eviction procedure}. At 40-minute evidence delay, up to 72\% of relevant evidence tokens are no longer retained by the default method. An oldest-first token retention strategy that prioritizes older tokens is able to retain 96\% of evidence tokens and shrink the accuracy drop by 8\% with the same encoding and memory reader. Finally, we find that the \emph{read process results in the largest losses}. In particular, reading the 4k input context containing the oracle evidence tokens that pass the encoding and eviction steps (``Oracle read'') results in a 9.8\% gain in accuracy, indicating some loss in the query-dependent token selection phase. Additionally, giving just the oracle evidence clip to the model without any additional context (``Oracle crop'') results in an extra 10.3\% performance gain. This reveals that the query-dependent token selection is made more difficult by the presence of distractor-context given to the model.

\subsection{Improving Retention}
\label{sec:improving}
From the analysis in \cref{sec:bottleneck}, we target the identified bottlenecks  and improve retention by (i) improving token eviction, (ii) enhancing  query-dependent token selection, and (iii) improving the model's robustness to distractor context.
We first change the \emph{token write and eviction stage} to preserve budget for older tokens. In particular,  a fraction of the budget of total tokens is reserved for older tokens that cannot be evicted by newer content, reducing the need for older tokens to continuously be compared with cosine similarity.
Then, we learn a \emph{lightweight linear scorer} to better score and select the query-relevant tokens as input to the VLM. In particular,  a learned linear scorer over the model's question-to-memory attention selects half of the 4K tokens; the default score selects the other half.
Finally, to increase robustness to distractor context, 
we train a \emph{small LoRA adapter} (43.6M parameters) on the answer VLM. Our training mixes answer formats, varies the read budget, and replaces part of the read with visually similar non-evidence tokens, so the VLM learns to answer from distractor-heavy context. Training details and data are discussed in the supplementary material.

\begin{figure}[t]
  \centering
  \includegraphics[width=0.82\linewidth]{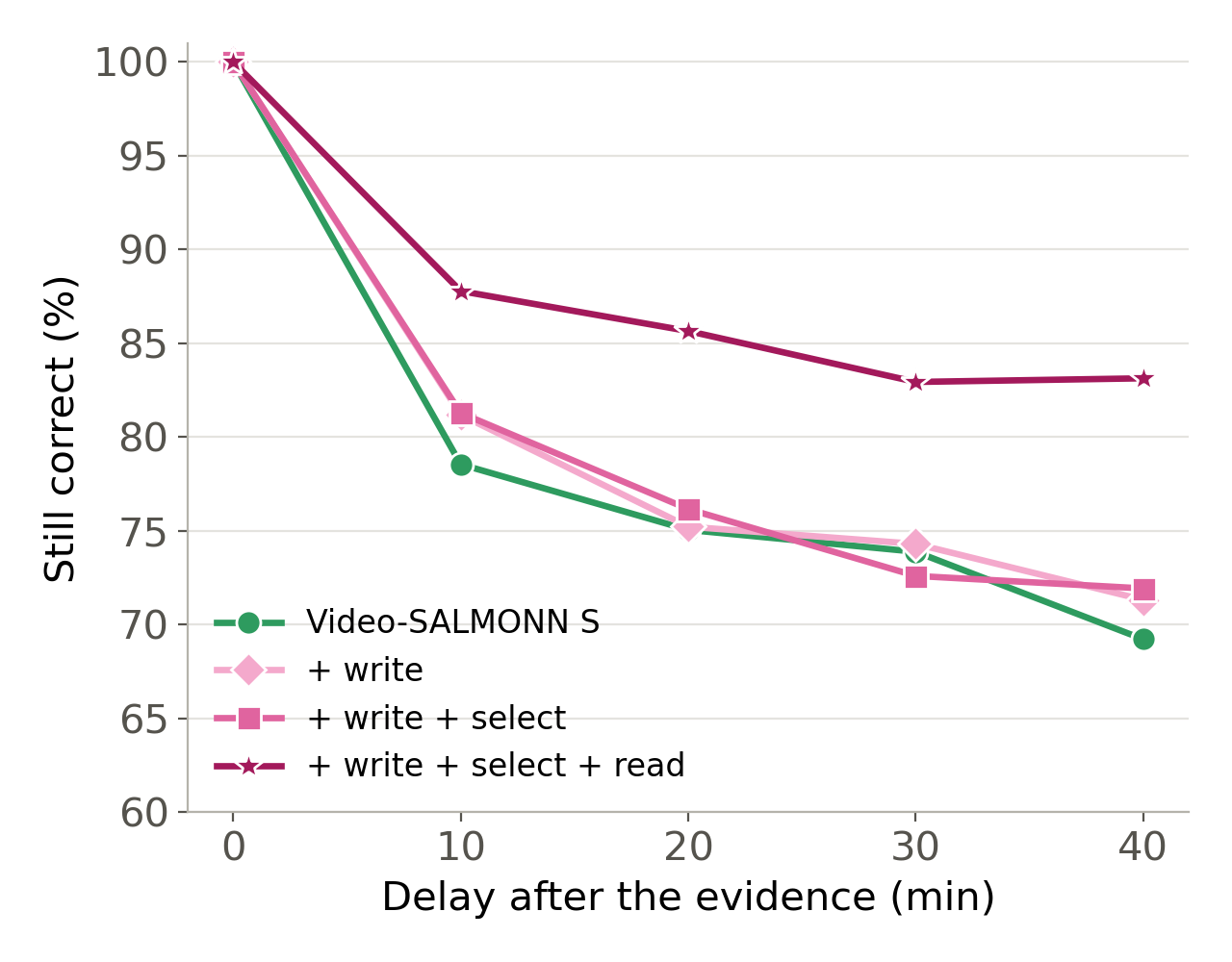} \vspace{-0.5em}
  \caption{\textbf{Retention decay} probe on our improved method compared to default Video-SALMONN S on MMOU-mini.}
  \label{fig:rra_decay}
  \vspace{-1.5em}
\end{figure}

\paragraph{Results.}

We quantify the results of these changes on retention and accuracy across three benchmarks. Retention results on the MMOU-mini set used in \cref{sec:retention_probe} are given in \cref{fig:rra_decay}, showing that the proposed changes 
improve retention significantly. The decay curve is flattened, and 83.1\% of correct answers are retained after 40 minutes compared to 69.2\% for the default model. 
The proposed changes also improve QA accuracy on MMOU-mini and TraceAV-Bench, while producing statistically insignificant changes (as measured by a paired two-sided McNemar test) on M3-Bench-robot.
In particular, MMOU-mini accuracy rises by 6.7 points (54.0 $\rightarrow$ 60.7, $p<10^{-33}$), TraceAV-Bench increases by 3.2 points (58.3 $\rightarrow$ 61.5, $p<10^{-4}$), while M3-Bench-robot is 0.2 points lower (41.2 $\rightarrow$ 41.0, $p=0.9$). 
We show through this experiment that simple targeted changes can significantly improve the retention of implicit memory systems, making them holistically stronger methods. 
\section{Conclusion}
Motivated by the application of household embodied agents taking in a continuous stream of observations and building memory online over multiple days of deployment, we conduct a systematic evaluation of different memory representations. We define a taxonomy of representation types, define a set of KPIs covering fidelity and efficiency, and identify key tradeoffs and bottlenecks in existing memory systems. Finally, we conduct a case study on an implicit memory system and use targeted adapters to improve retention and accuracy,  while maintaining efficient operation.

\clearpage
\section*{LLM Usage Statement}
For code development and experiments, coding agents such as Claude Code and Cursor were used to set up evaluation and training infrastructure, configure baseline models, write analysis scripts, and run experiments. To search for related work, Claude was used to find related papers and disambiguate prior work. For figure generation, Claude Code was used to generate charts directly as well as write code to plot results with captions. For paper writing, an overall skeleton, planning notes, and formatting was generated by Claude and the model was used to edit wording. The full manuscript or sections of text were not passed to an LLM for review or editing.
\section*{Acknowledgments}
We thank Nicolas Gorlo, Omar Alama, and Mingqi Jiang for their feedback throughout the project and insightful discussions.
\par

{
    \small
    \bibliographystyle{ieeenat_fullname}
    \bibliography{main}
}

\clearpage
\appendix
\onecolumn

\begin{center}\Large\textbf{\thetitle}\\[0.5em]Supplementary Material\end{center}\vspace{1em}
\renewcommand{\topfraction}{0.95}\renewcommand{\bottomfraction}{0.9}\renewcommand{\textfraction}{0.05}
\renewcommand{\floatpagefraction}{0.85}\setcounter{topnumber}{4}\setcounter{totalnumber}{6}
\makeatletter\setlength{\@fptop}{0pt}\setlength{\@fpsep}{14pt plus 2pt}\setlength{\@fpbot}{0pt plus 1fil}\makeatother 

\makeatletter
\newcommand{\appneedspace}[1]{\par\penalty-100\begingroup
  \setlength{\dimen@}{#1}\dimen@ii\pagegoal\advance\dimen@ii-\pagetotal
  \ifdim\pagetotal>\z@\ifdim\dimen@>\dimen@ii\ifdim\dimen@ii>\z@\vfil\fi\break\fi\fi\endgroup}
\makeatother
\newlength{\apppanelh}\setlength{\apppanelh}{0.235\textheight}
\newcommand{\apppanel}[2]{%
  \begin{subfigure}[t]{\linewidth}\centering
    \includegraphics[width=\linewidth,height=\apppanelh,keepaspectratio]{#1}
    \caption*{#2}
  \end{subfigure}}
\newcommand{\appmissing}[1]{\fbox{\parbox[c][0.13\textheight][c]{0.9\linewidth}{\centering\small #1}}}
\newcommand{\appbench}[3]{\apppanel{#1}{(a) MMOU-mini}\\[2pt]\apppanel{#2}{(b) M3-Bench-robot}\\[2pt]\apppanel{#3}{(c) TraceAV-Bench}}

\newcommand{\apptocsec}[2]{\par\vspace{4pt}\noindent\hyperref[#1]{\textbf{\ref*{#1}\quad #2}}\dotfill\textbf{\pageref*{#1}}\par}
\newcommand{\apptocsub}[2]{\noindent\hspace*{2em}\hyperref[#1]{\ref*{#1}\quad #2}\dotfill\pageref*{#1}\par}
\noindent{\large\textbf{Table of Contents}}\par\vspace{2pt}
\apptocsec{sec:app_details}{Experimental Details for Evaluation}
\apptocsub{sec:app_benchmarks}{Benchmark Details}
\apptocsub{sec:app_kpi}{KPI Implementation}
\apptocsub{sec:app_hw}{Evaluation Protocols}
\apptocsec{sec:app_evalres}{Additional Evaluation Results}
\apptocsub{sec:app_profiles}{KPI Profiles}
\apptocsub{sec:appendix_plots}{Detailed Results}
\apptocsub{sec:app_gemini}{Full-Context Reference: Gemini 3.8 Flash}
\apptocsec{sec:app_casestudy}{Additional Results for the Case Study}
\apptocsub{sec:app_cs_acc}{Overall Accuracy}
\apptocsub{sec:app_cs_oracle}{Ablations}
\apptocsub{sec:app_cs_budget}{Read Budget Experiments}
\apptocsub{sec:app_cs_rra}{Method Details}
\vspace{1em}

\section{Experimental Details for Evaluation}
\label{sec:app_details}

\subsection{Benchmark Details}
\label{sec:app_benchmarks}
\begin{figure}[!htbp]
  \centering
  \includegraphics[width=0.85\linewidth,height=0.36\textheight,keepaspectratio]{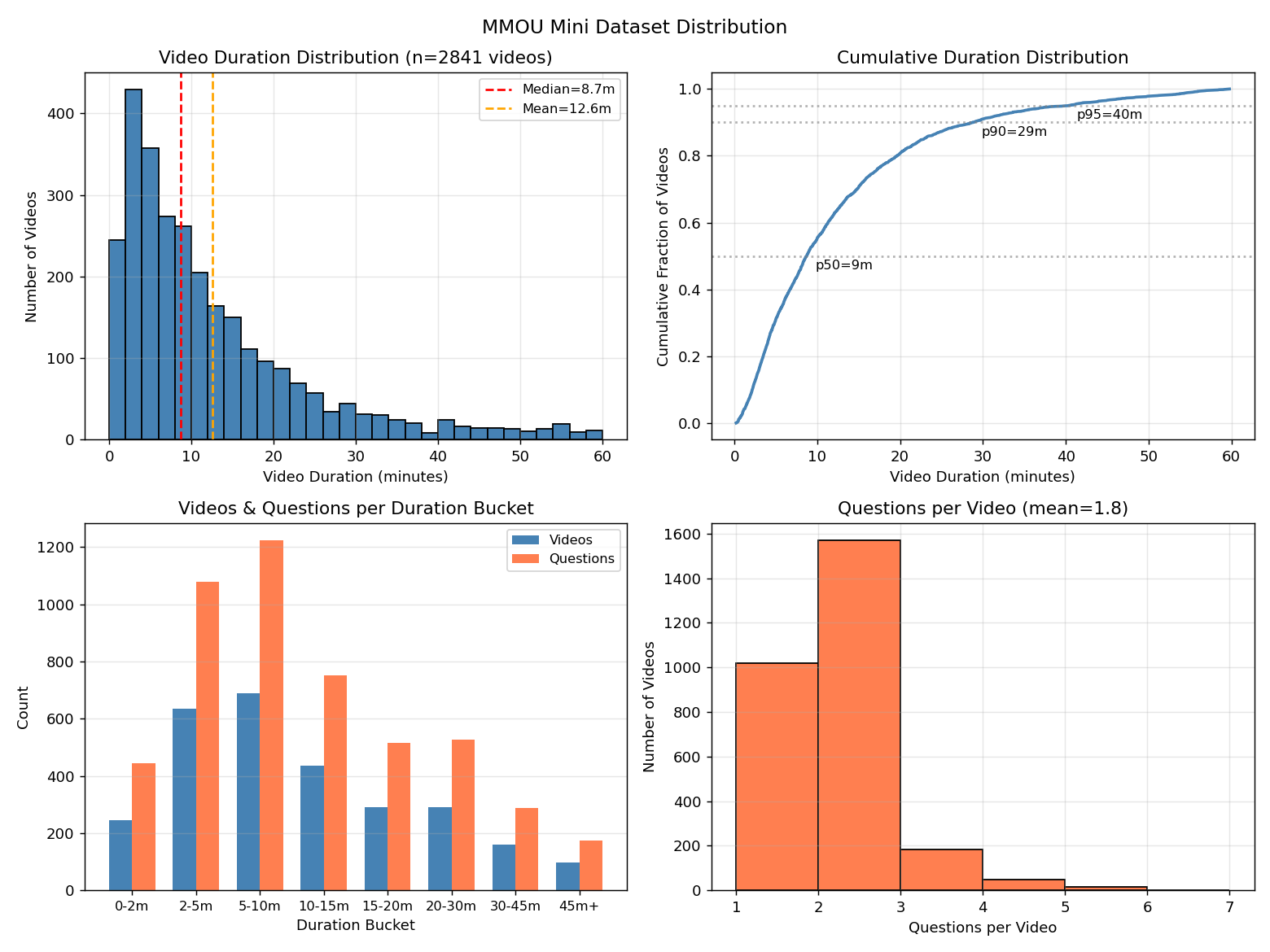}
  \caption{\textbf{MMOU-mini statistics.} (a) Video duration histogram (2{,}841 videos, median 8.7\,min, mean 12.6\,min, max 59.8\,min); (b) cumulative duration distribution; (c) videos and questions per duration bucket; (d) questions per video.}
  \label{fig:app_data_mmou}
\end{figure}

\begin{figure}[!htbp]
  \centering
  \includegraphics[width=0.85\linewidth,height=0.36\textheight,keepaspectratio]{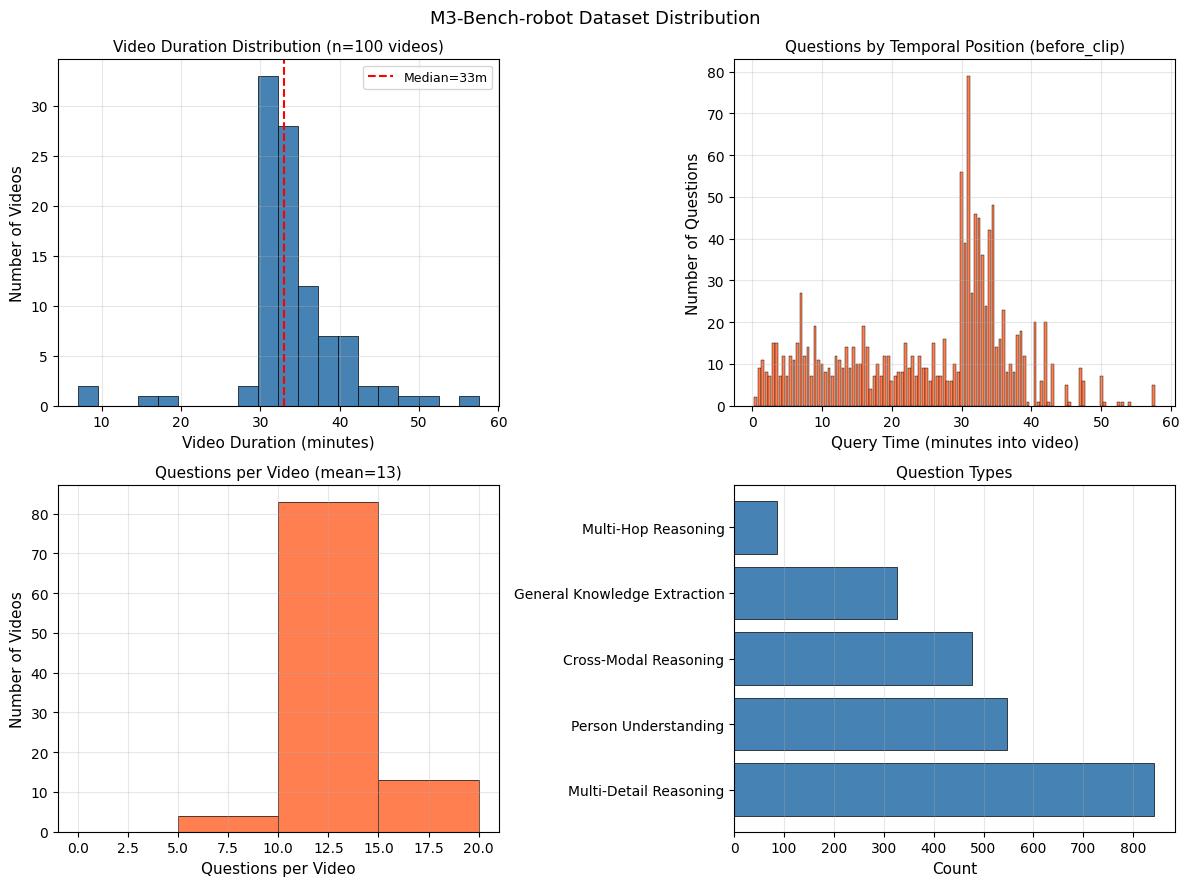}
  \caption{\textbf{M3-Bench-robot statistics.} (a) Video durations (100 videos, median 33\,min); (b) time at which questions are asked; (c) questions per video; (d) question-type counts (all 1{,}276 questions).}
  \label{fig:app_data_m3}
\end{figure}

\begin{figure}[!htbp]
  \centering
  \includegraphics[width=0.85\linewidth,height=0.36\textheight,keepaspectratio]{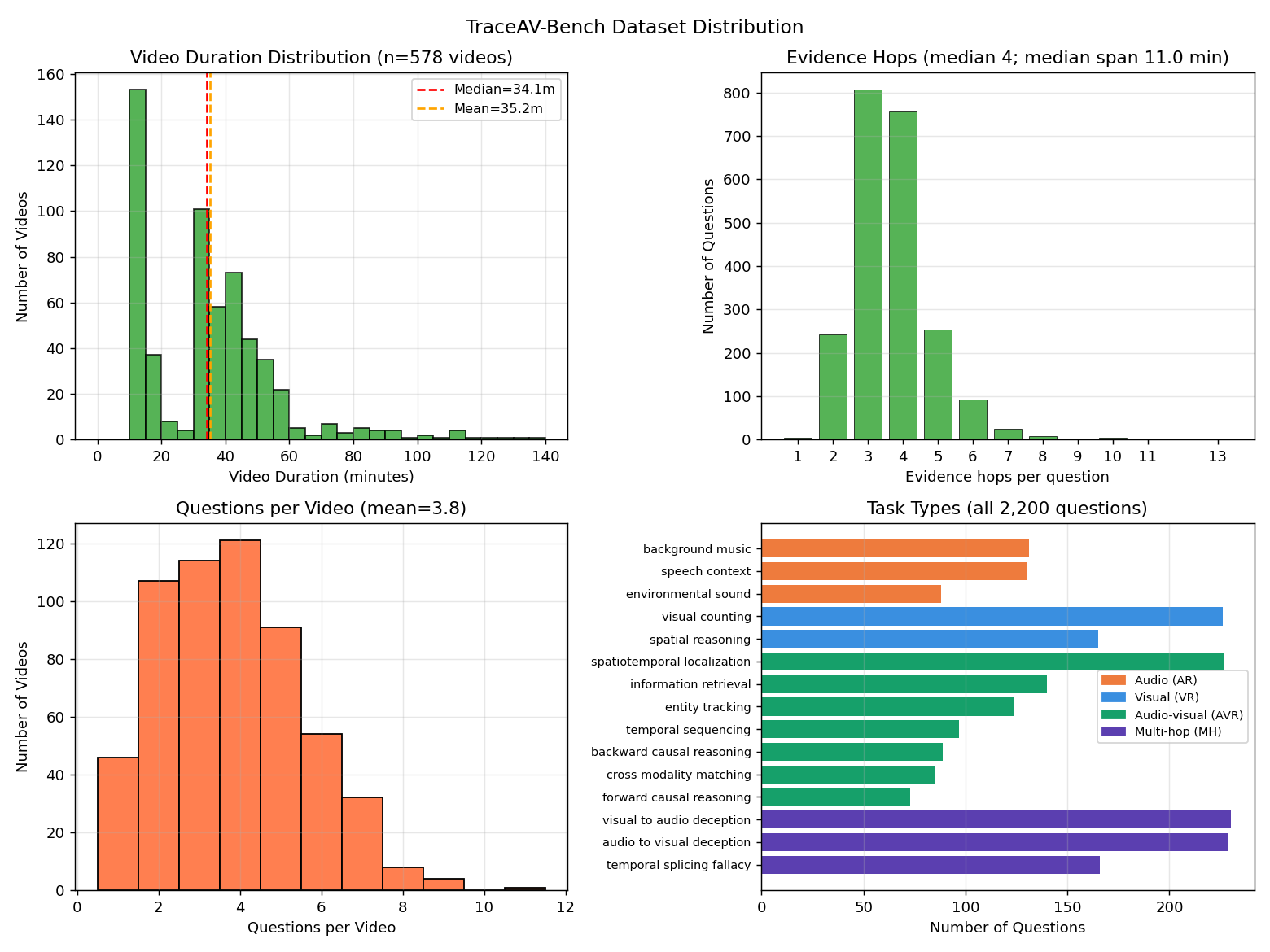}
  \caption{\textbf{TraceAV-Bench statistics.} (a) Video durations (578 videos, median 34.1\,min, 10--140\,min); (b) evidence hops per question (median 4, range 1--13; median span from first to last hop 11.0\,min); (c) questions per video (mean 3.8); (d) task types, colored by dimension (all 2{,}200 questions; 352 have multiple correct options).}
  \label{fig:app_data_traceav}
\end{figure}

Dataset statistics for the benchmarks used are shown in \cref{fig:app_data_mmou} to \cref{fig:app_data_traceav}.

\paragraph{Comparison with existing video benchmarks.}
\cref{tab:app_bench_compare} compares a longer list of video QA benchmarks from related work, including those our baselines report on, against the properties our study needs: longer-context, audiovisual multimodality, and temporal evidence labels for measuring retention. Additional statistics on each dataset are also shown, taken from each benchmark's paper or website. For the three benchmarks we evaluate on, statistics are computed from the released data as used here.

\begin{table*}[!htbp]
  \centering
  \caption{\textbf{Video benchmarks compared on the properties our evaluation needs.}
  \emph{Input}: V = video, A = audio, I = image. \emph{Audio}: \checkmark\ Videos have some questions relying on audio or multimodal binding. \emph{\#Questions}: QA pairs in the whole benchmark (all splits). \emph{Avg.\ len.}: mean video length (s = seconds, m = minutes, h = hours). \emph{$\geq$30\,min}: share of videos at least 30\,min long: \checkmark\ a third or more; $\circ$ some, but less than a third; $\times$ none. \emph{Evidence Timestamp}: contains temporal evidence labels (timestamps or segments); $\circ$ = only the question time or partial annotations included. \emph{Question Format}: MC-$k$ = multiple choice with $k$ options, OE = open-ended, Y/N = yes/no. ``--'' marks values we could not find.}
  \label{tab:app_bench_compare}
  \scriptsize
  \setlength{\tabcolsep}{4pt}
  \begin{tabular}{llcrrrccl}
    \toprule
    Benchmark & Input & Audio & \#Videos & \#Questions & Avg.\ len. & $\geq$30\,min & Evidence Timestamp & Question Format \\
    \midrule
    \multicolumn{9}{l}{\textit{Long-video, vision-centric}} \\
    Video-MME~\cite{VideoMME}           & V+A   & \checkmark     & 900    & 2{,}700 & 17.0\,m & \checkmark & $\times$   & MC-4 \\
    LVBench~\cite{LVBench}              & V     & $\times$    & 103    & 1{,}549 & 68.4\,m & \checkmark & \checkmark & MC-4 \\
    LongVideoBench~\cite{LongVideoBench}& V     & $\times$    & 3{,}763 & 6{,}678 & 7.9\,m & $\circ$    & \checkmark & MC-4/5 \\
    MLVU~\cite{MLVU}                    & V     & $\times$    & 1{,}730 & 3{,}102 & 15.5\,m & $\circ$   & $\times$   & MC-4/6 + OE \\
    MVBench~\cite{MVBench}              & V     & $\times$    & 3{,}641     & 4{,}000 & $<$1\,m & $\times$   & $\times$   & MC-3--5 \\
    VideoEval-Pro~\cite{VideoEvalPro}   & V     & $\times$    & 465    & 1{,}289 & 38.3\,m & \checkmark & $\times$   & OE \\
    QAEgo4D~\cite{QAEgo4D}              & V     & $\times$    & 1{,}325 & 14{,}513 & 8.3\,m & $\times$   & \checkmark & OE \\
    VSI-Bench~\cite{VSIBench}           & V     & $\times$    & 288    & 5{,}130 & $\sim$100 s     & $\times$   & $\times$   & MC + numeric \\
    \midrule
    \multicolumn{9}{l}{\textit{Streaming}} \\
    OVO-Bench~\cite{OVOBench}           & V     & $\times$    & 644    & 2{,}814 & --      & $\circ$    & \checkmark & MC (+ OE) \\
    StreamingBench~\cite{StreamingBench}& V+A   & \checkmark     & 900    & 4{,}500 & $\leq$24\,m (max) & $\times$   & \checkmark & MC-4 (+ proactive output) \\
    \midrule
    \multicolumn{9}{l}{\textit{Audio-visual, short}} \\
    AVQA~\cite{AVQA}                    & V+A   & \checkmark     & 57{,}015 & 57{,}335 & 10\,s & $\times$   & $\times$   & MC-4 \\
    AV-Odyssey~\cite{AVOdyssey}         & I/V+A & \checkmark  & --     & 4{,}555 & 16\,s   & $\times$   & $\times$   & MC-4 \\
    AVHBench~\cite{AVHBench}            & V+A   & \checkmark  & 2{,}136 & 5{,}302 & 10\,s  & $\times$   & $\times$   & Y/N + caption \\
    OmniBench~\cite{OmniBench}          & I+A   & \checkmark  & --     & 1{,}142 & 9\,s (audio) & $\times$ & $\times$ & MC-4 \\
    AVUT~\cite{AVUT}                    & V+A   & \checkmark  & 2{,}662 & 11{,}609 & 67.8\,s & $\times$  & $\circ$    & MC-4 + OE \\
    Daily-Omni~\cite{DailyOmni}         & V+A   & \checkmark  & 684    & 1{,}197 & 30--60\,s & $\times$ & $\times$   & MC-4 \\
    JointAVBench~\cite{JointAVBench}    & V+A   & \checkmark  & --     & 2{,}853 & 97.2\,s & $\times$   & $\times$   & MC-4 \\
    WorldSense~\cite{WorldSense}        & V+A   & \checkmark  & 1{,}662 & 3{,}172 & 141.1\,s & $\times$ & $\times$   & MC-4 \\
    LongVALE~\cite{LongVALE}            & V+A   & \checkmark      & 8{,}411 & --      & 3.9\,m & $\times$   & \checkmark & OE (grounding, captioning) \\
    OmniVideoBench~\cite{OmniVideoBench}& V+A   & \checkmark  & 628    & 1{,}000 & 6.4\,m  & $\circ$    & $\times$   & MC-4 \\
    \midrule
    \multicolumn{9}{l}{\textit{Audio-visual, long}} \\
    MMOU~\cite{MMOU}             & V+A   & \checkmark  & 11{,}877 & 20{,}000 & 11.9\,m & $\circ$    & \checkmark & MC-10 \\
    LVOmniBench~\cite{LVOmniBench}      & V+A   & \checkmark  & 275    & 1{,}014 & 34.5\,m & \checkmark & $\times$   & MC-4 \\
    M3-Bench-web~\cite{M3-Agent}        & V+A   & \checkmark     & 920    & 3{,}214 & 27.2\,m & $\circ$    & $\times$   & OE \\
    ELViM~\cite{video-SALMONN-S}        & V+A   & \checkmark  & 1{,}021 & 1{,}849 & 48.7\,m & \checkmark & $\circ$   & MC \\
    MM-Lifelong~\cite{REMA}             & V+A   & \checkmark     & $\sim$61 & 1{,}289 & 13m - 12.5h & \checkmark & \checkmark & OE \\
    \midrule
    \multicolumn{9}{l}{\textit{Used in this work}} \\
    \textbf{MMOU-mini}~\cite{MMOU}      & V+A   & \checkmark  & 2{,}841 & 5{,}000 & 12.6\,m & $\circ$   & \checkmark & MC-10 \\
    \textbf{TraceAV-Bench}~\cite{TraceAVBench} & V+A & \checkmark & 578  & 2{,}200 & 35.2\,m & \checkmark & \checkmark & MC-4 \\
    \textbf{M3-Bench-robot}~\cite{M3-Agent} & V+A & \checkmark   & 100    & 1{,}276 & 34.1\,m & \checkmark & $\circ$    & OE \\
    \bottomrule
  \end{tabular}\\[2pt]
\end{table*}

\begin{figure}[!htbp]
  \centering
  \includegraphics[width=0.85\linewidth,height=0.36\textheight,keepaspectratio]{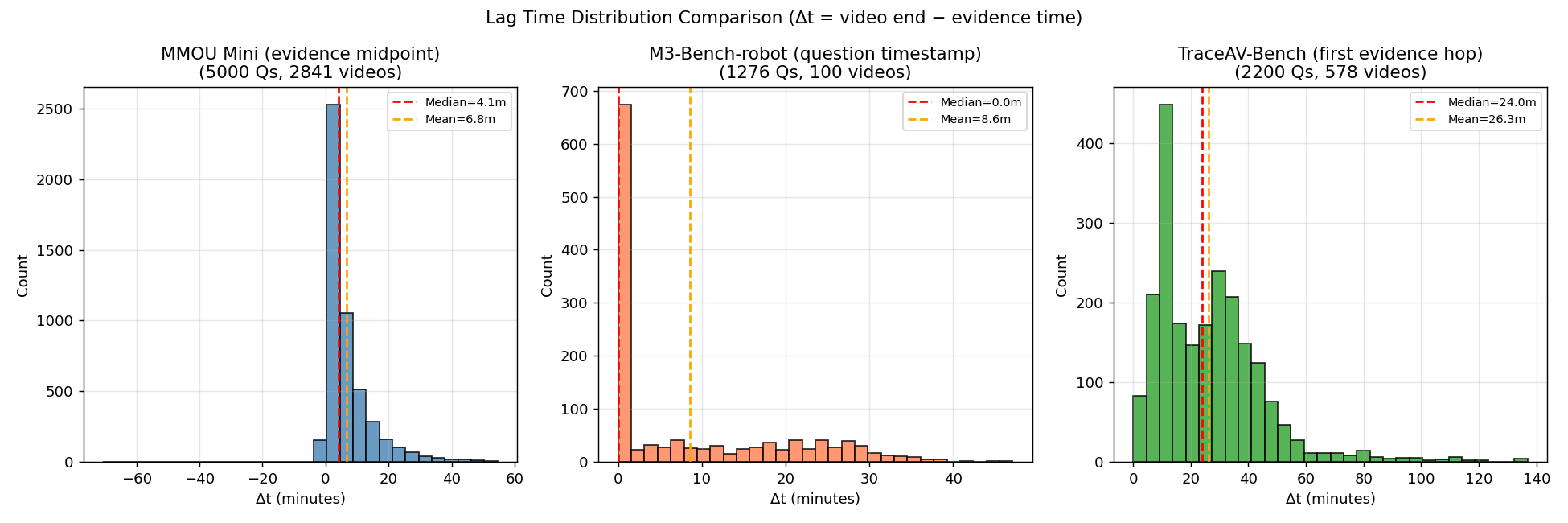}
  \caption{\textbf{Evidence lag $\Delta t$} (video end minus evidence time) for MMOU-mini (evidence-span midpoint; median 4.1\,min), M3-Bench-robot (question timestamp; median $\approx$0\,min, mean 8.6\,min) and TraceAV-Bench (first evidence hop; median 24.0\,min, tail to 137\,min).}
  \label{fig:app_data_lag}
\end{figure}

\begin{figure}[!htbp]
  \centering
  \includegraphics[width=\linewidth]{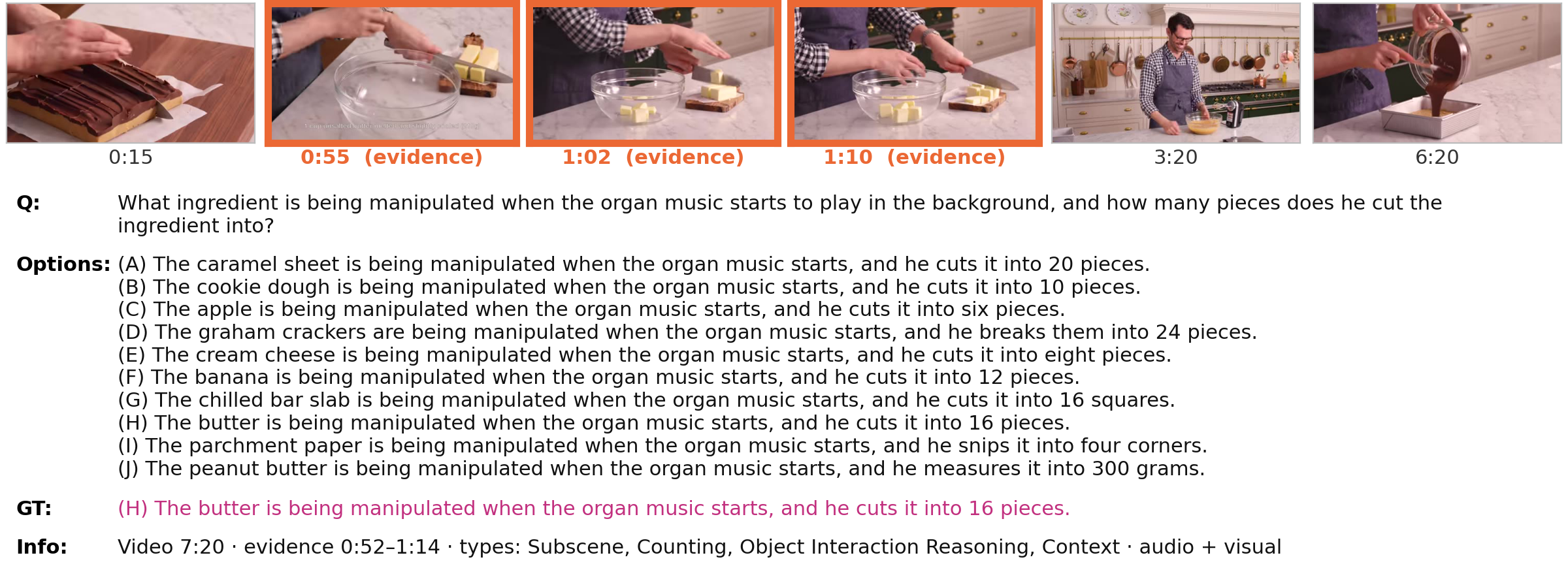}
  \caption{\textbf{MMOU-mini example.} An audio-visual counting question where binding audio and visual evidence is required as well as visual counting.}
  \label{fig:app_ex_mmou}
\end{figure}

\begin{figure}[!htbp]
  \centering
  \includegraphics[width=\linewidth]{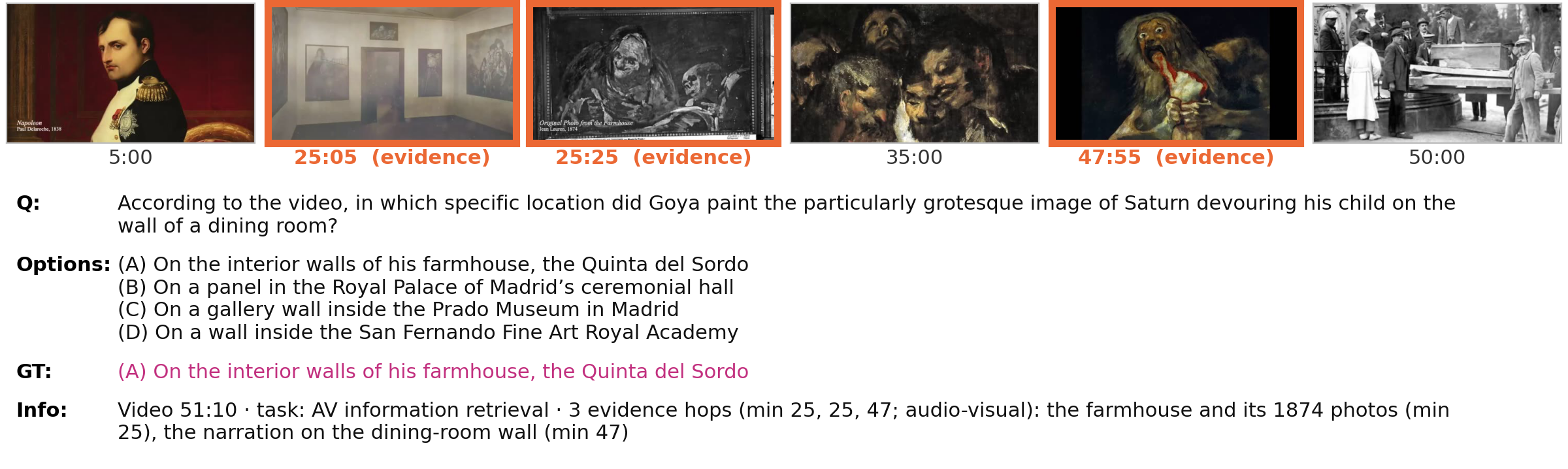}
  \caption{\textbf{TraceAV-Bench example.} A multi-hop question with evidence hops that are 22 minutes apart: the farmhouse and its original photographs (minute 25) and the narration about the dining-room wall (minute 47).}
  \label{fig:app_ex_traceav}
\end{figure}

\begin{figure}[!htbp]
  \centering
  \includegraphics[width=\linewidth]{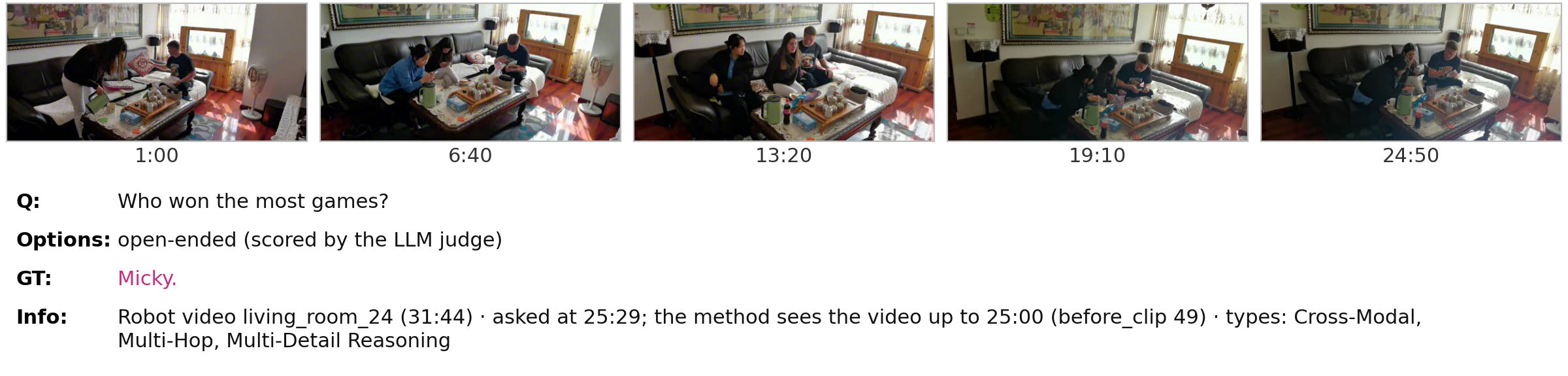}
  \caption{\textbf{M3-Bench-robot example.} An open-ended question about a card game played over the preceding 25 minutes; the answer requires counting each round's winner from speech and video. The annotation gives no evidence timestamps.}
  \label{fig:app_ex_m3}
\end{figure}

\paragraph{Examples.} \cref{fig:app_ex_mmou,fig:app_ex_traceav,fig:app_ex_m3} show one sample question from each benchmark we evaluate on. We show frames sampled from the video (annotated evidence outlined in orange), the question, and the ground truth answer.

\paragraph{Plasticity benchmark (dialogue data).}
We took chat transcripts from PersonaMem~\cite{PersonaMem} which have annotations for preference update threads, and simplified some of the conversation threads to limit each preference to one update. We take 118 two-speaker conversations containing a total of 437 preference threads and generate videos with video avatars voiced with text-to-speech. Each video contains multiple instances of a preference being established then updated with either supersede (information replacement), addition (information addition), or deletion (information removal). Every thread is annotated with the time the preference is established and the time it is updated, and the multiple-choice question contains distractor options including the stale (pre-update) state. The videos range from 5 to 10 minutes, with a mean length of 7.5 minutes.

\begin{figure}[!htbp]
  \centering
  \fbox{\parbox{0.92\linewidth}{\small
  \textbf{Video 1000} (``Kai and friend Dan'', 445\,s, 4 sessions, 4 threads). Thread \emph{music}, update type \emph{supersede}.\\[3pt]
  \textbf{Establish} (16.5--23.8\,s) --- \emph{Kai:} ``Nah, I love collaborating with other musicians. Something about another brain in the room just unlocks things.''\\[2pt]
  \textbf{Update} (241.1--248.4\,s) --- \emph{Kai:} ``Constantly. Honestly I'm writing solo from here on. Collaboration just stifles what I'm actually hearing.''\\[3pt]
  \textbf{Question:} What is Kai's current approach to writing music?
  \begin{itemize}
    \item He's writing solo from here on, since collaboration stifles what he's hearing \hfill \emph{(new state)}
    \item He loves collaborating, since another brain in the room unlocks things \hfill \emph{(stale state)}
    \item He still co-writes, but only with longtime friends like Nadia and the bassist
    \item He writes alone first, then brings drafts to sessions for arranging help
  \end{itemize}
  \textbf{Probes:} pre-update at 25.8\,s (correct: stale state), post-update at 250.4\,s and end at 444.7\,s (correct: new state).
  }}
  \caption{\textbf{Example preference-revision thread} from our modified PersonaMem dialogue data. Options are shuffled at each probe.}
  \label{fig:app_plasticity_example}
\end{figure}

\subsection{KPI Implementation}
\label{sec:app_kpi}
The notation here follows \cref{sec:task}: $T$ is the stream length, $[t_s,t_e]$ the evidence interval of a question and $m_T$ the memory after ingesting the stream.

\paragraph{Accuracy.}
\begin{itemize}
  \item Accuracy over all questions of a benchmark; unanswered questions count as wrong (\cref{fig:accuracy}).
\end{itemize}

\paragraph{Storage scaling.}
\begin{itemize}
  \item Size $S(T)$ in bytes of the persistent memory carried from ingestion to query time (KV or token caches, fast weights, text logs, graphs, vector indices, retained frames), excluding the frozen model weights.
  \item Logged per question at query time and plotted against $T$ (median and IQR per length bin).
  \item ReMA and Light-Omni retain frames for later inspection; these are counted as part of the memory.
\end{itemize}

\paragraph{Write and read latency.}
\begin{itemize}
  \item Write: wall-clock time of the query-independent phase as a function of $T$. Full-context methods count as having zero write time.
  \item Read: wall-clock time of the query-dependent retrieval and generation phase given a fully written memory.
\end{itemize}

\begin{figure}[H]
  \centering
  \begin{subfigure}[t]{0.49\linewidth}\centering
    \includegraphics[width=\linewidth,height=0.165\textheight,keepaspectratio]{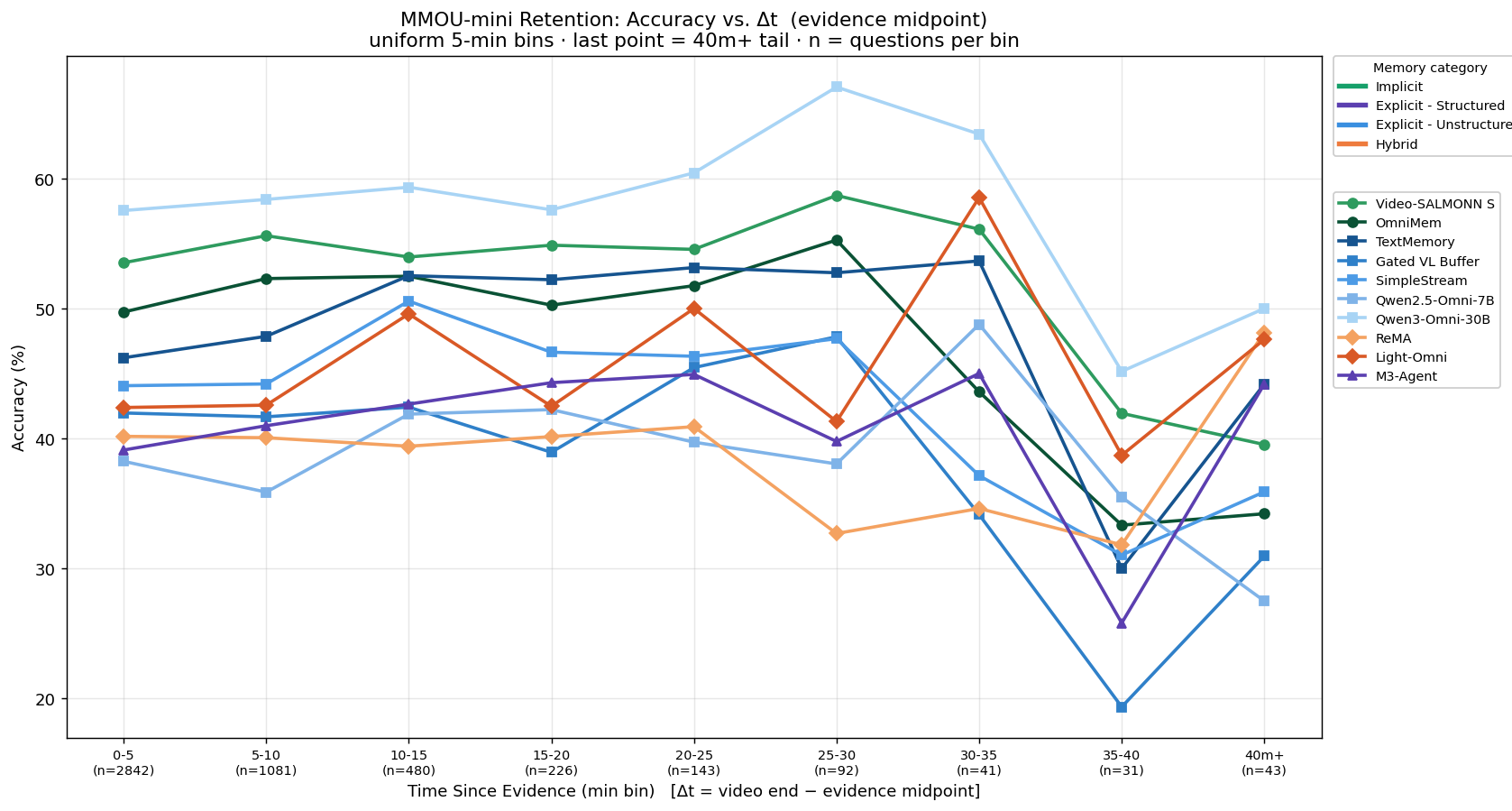}
    \caption*{(a) MMOU-mini: accuracy vs.\ $\Delta t$}
  \end{subfigure}\hfill

  \begin{subfigure}[t]{0.49\linewidth}\centering
    \includegraphics[width=\linewidth,height=0.165\textheight,keepaspectratio]{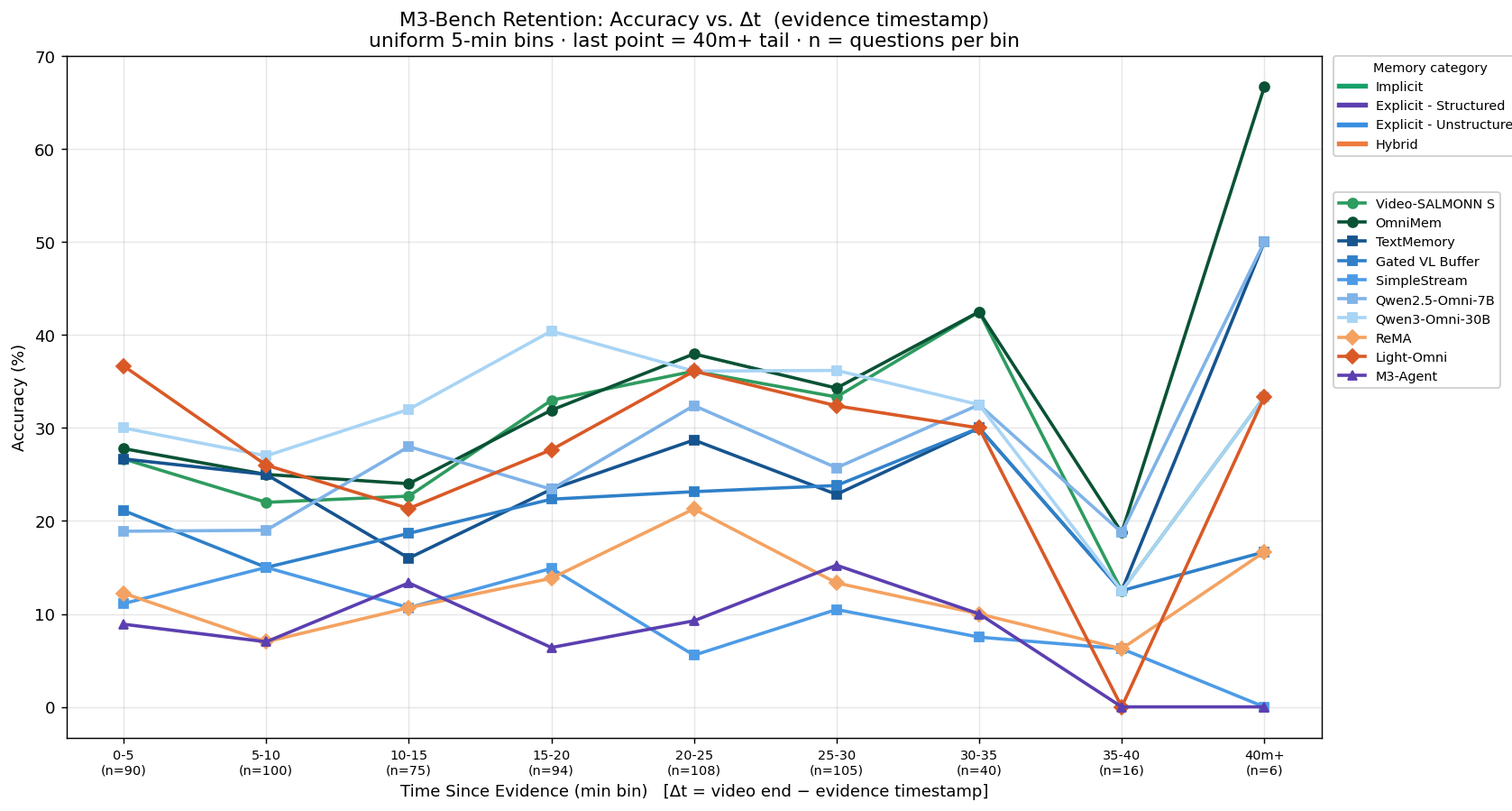}
    \caption*{(b) M3-Bench-robot: accuracy vs.\ $\Delta t$}
  \end{subfigure}\hfill
  \begin{subfigure}[t]{0.49\linewidth}\centering
    \includegraphics[width=\linewidth,height=0.165\textheight,keepaspectratio]{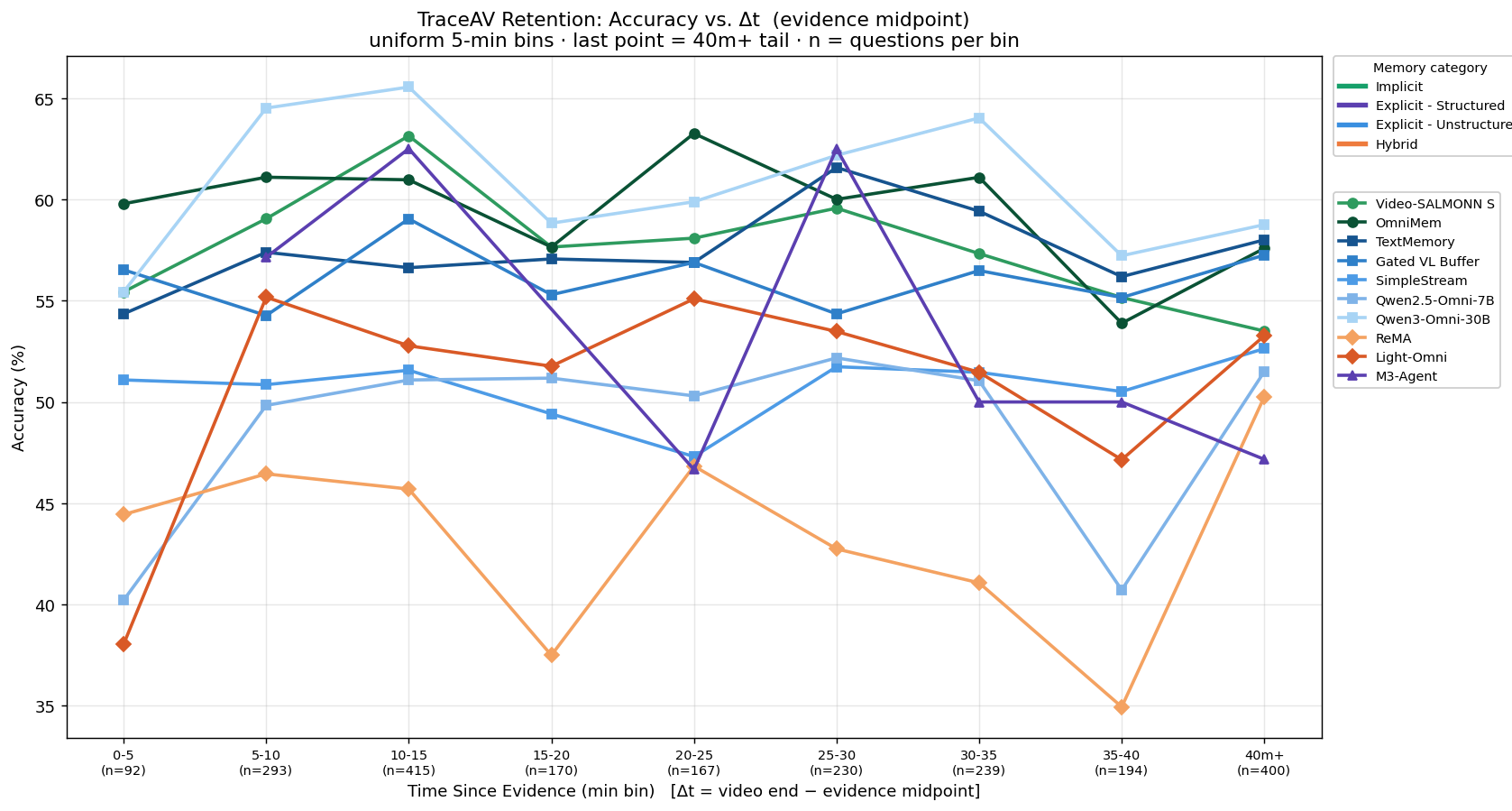}
    \caption*{(c) TraceAV-Bench: accuracy vs.\ $\Delta t$}
  \end{subfigure}\hfill
  \caption{\textbf{Retention.}
  (a)-(c) $\Delta t$ = video end $-$ evidence midpoint; Most methods do not decline monotonically with $\Delta t$, because different bins contain different numbers of questions, different native video length, and different question difficulty. Especially for the longer lag bins, there are very few questions available. Note: M3-Agent times out on some longer TraceAV-Bench videos.}
  \label{fig:app_mmou_retention}\label{fig:app_decay}\label{fig:app_m3_ret}\label{fig:app_tr_ret}
\end{figure}

\paragraph{Retention.}
\begin{itemize}
  \item \emph{Static native retention (Fig. \ref{fig:app_mmou_retention}):} accuracy binned by the evidence lag $\Delta t = T - t$, where $t$ is each benchmark's evidence time (\cref{fig:app_data_lag}). Bins mix different questions and video lengths, so this is confounded by difficulty.
  \item \emph{Active decay probe (main protocol):} 800 random MMOU-mini questions. Each question is asked with the stream cut at $t_e+\tau$ for $\tau\in\{0,10,20,30,40\}$\,min.
  \item Streams that end before $t_e+\tau$ are padded with shuffled 2-min chunks of the same video, taken from outside the evidence window, so every video reaches 40\,min.
  \item Reported as raw accuracy per delay and the drop in accuracy conditioned on a correct answer at $\tau=0$ at each delay.
\end{itemize}

\paragraph{Plasticity (preference revision).}
\begin{itemize}
  \item Each dialogue thread is probed with the same question at three points: \emph{pre-update} (just after the preference is established; correct = old state), \emph{post-update} (just after the revision; correct = new state) and \emph{end} (end of the video; correct = new state). The stream is cut at the probe time and a multiple-choice question with shuffled options is asked.
  \item Reported as accuracy conditioned on threads answered correctly at pre-update, then the post-update dip accuracy and clip-end accuracy.
\end{itemize}

\begin{figure}[H]
  \centering
  \begin{subfigure}[t]{0.49\linewidth}\centering
    \includegraphics[width=\linewidth,height=0.3\textheight,keepaspectratio]{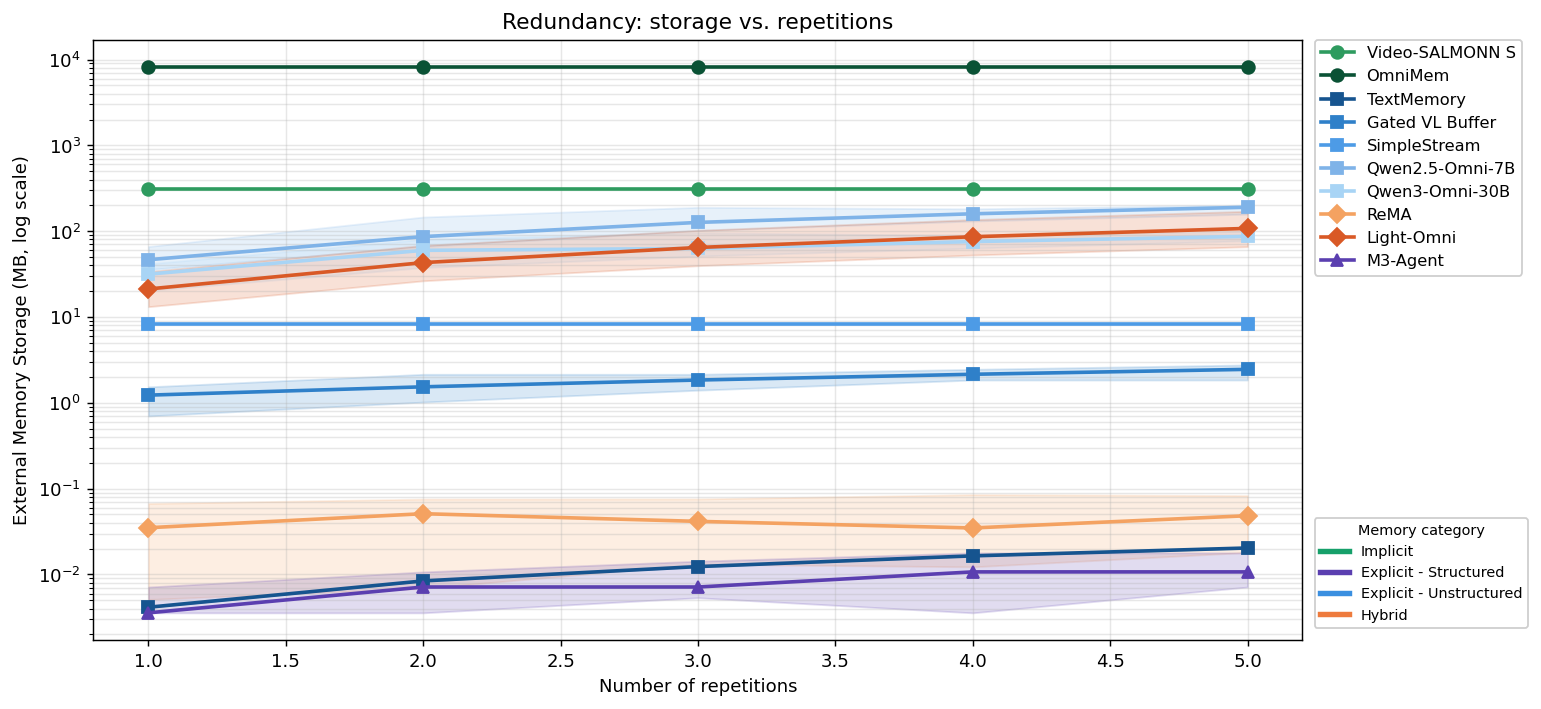}
    \caption*{(a) Storage}
  \end{subfigure}\hfill
  \begin{subfigure}[t]{0.49\linewidth}\centering
    \includegraphics[width=\linewidth,height=0.3\textheight,keepaspectratio]{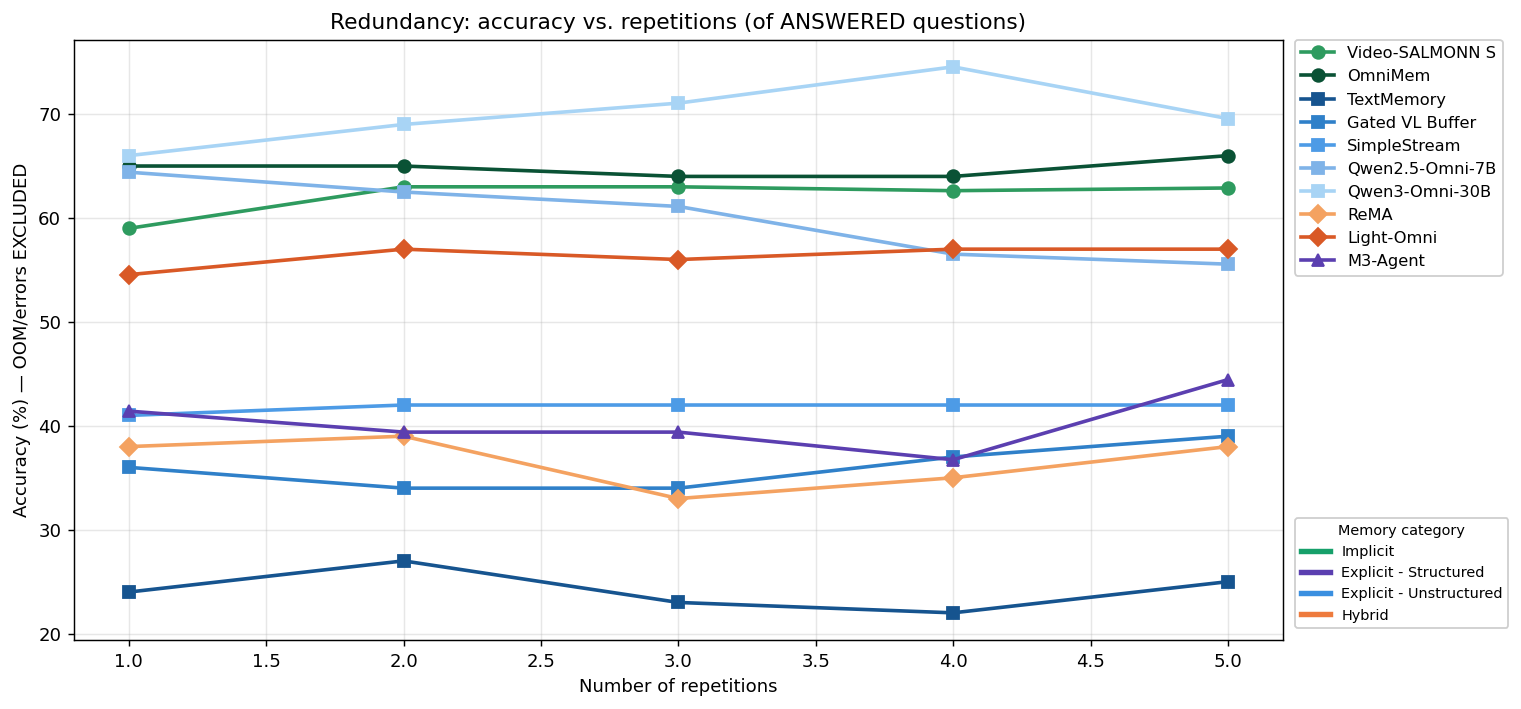}
    \caption*{(b) Accuracy}
  \end{subfigure}\hfill
  \caption{\textbf{Storage and accuracy under repetition.} (a) Bounded memories stay constant. TextMemory and Light-Omni grow linearly ($\sim$5$\times$ at $n=5$). Gated VL ($\sim$2$\times$) and M3-Agent ($\sim$3$\times$) partially consolidate. (b) Though most methods increase in accuracy after $n=5$ times of repetition, the accuracy plot does not increase monotonically as expected. The effect of repetition depends on how each method consolidates new information that's exactly similar to previously seen information.}
  \label{fig:app_redundancy}
\end{figure}

\begin{figure}[H]
  \centering
  \includegraphics[width=0.85\linewidth,height=0.36\textheight,keepaspectratio]{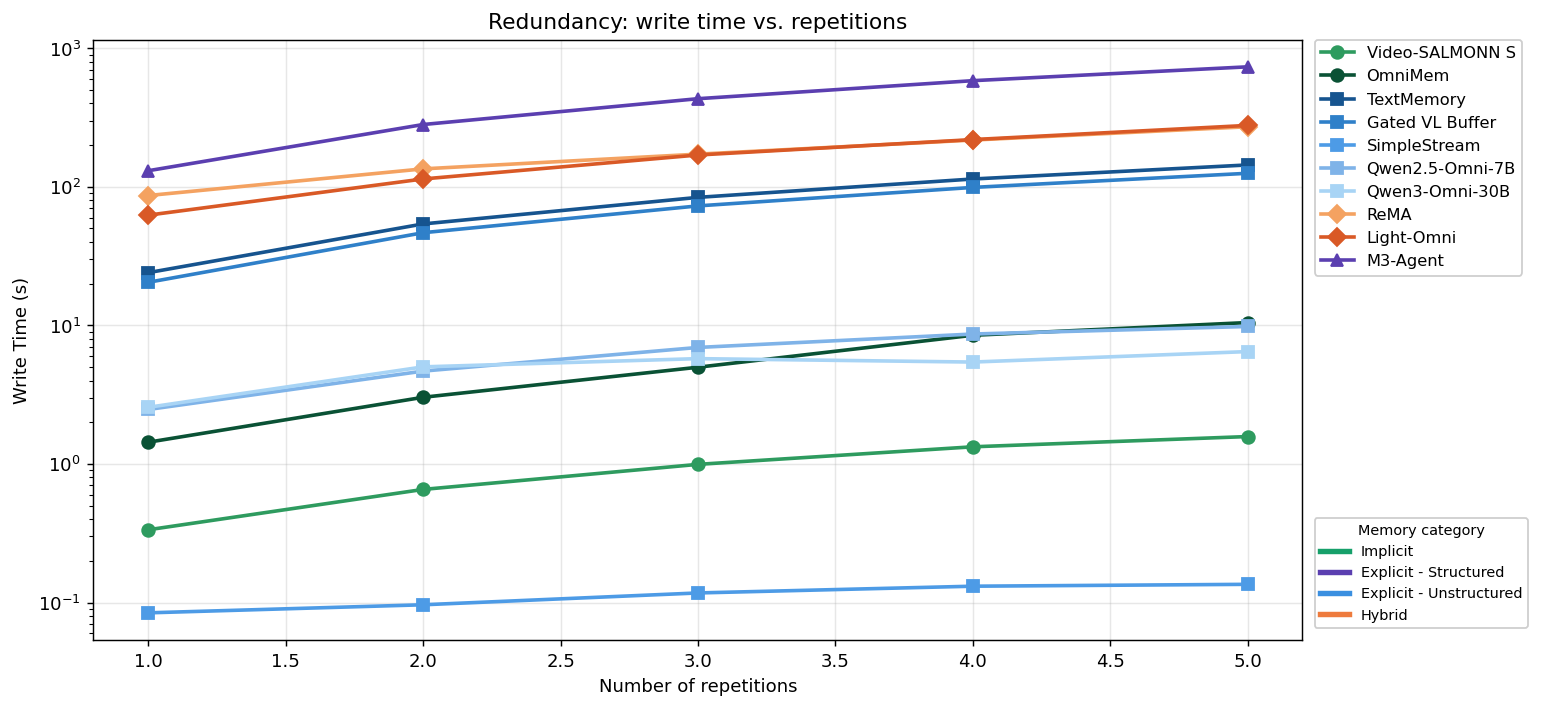}
  \caption{\textbf{Write time under repetition (log scale).} Almost all methods grow linearly in write-time, even if they have similarity discarding in their method. For example, implicit methods have to re-encode repeated content even though their storage is constant. }
  \label{fig:app_redundancy_write}
\end{figure}

\paragraph{Reinforcement (redundancy).}
\begin{itemize}
  \item Probed with the same question at each repetition.
  \item Reported as the change in accuracy from $n=1$ to $n=5$ (\cref{tab:redundancy}), together with storage and write time versus $n$ (\cref{fig:app_redundancy,fig:app_redundancy_write}).
\end{itemize}

\begin{figure}[H]
  \centering
  \appbench{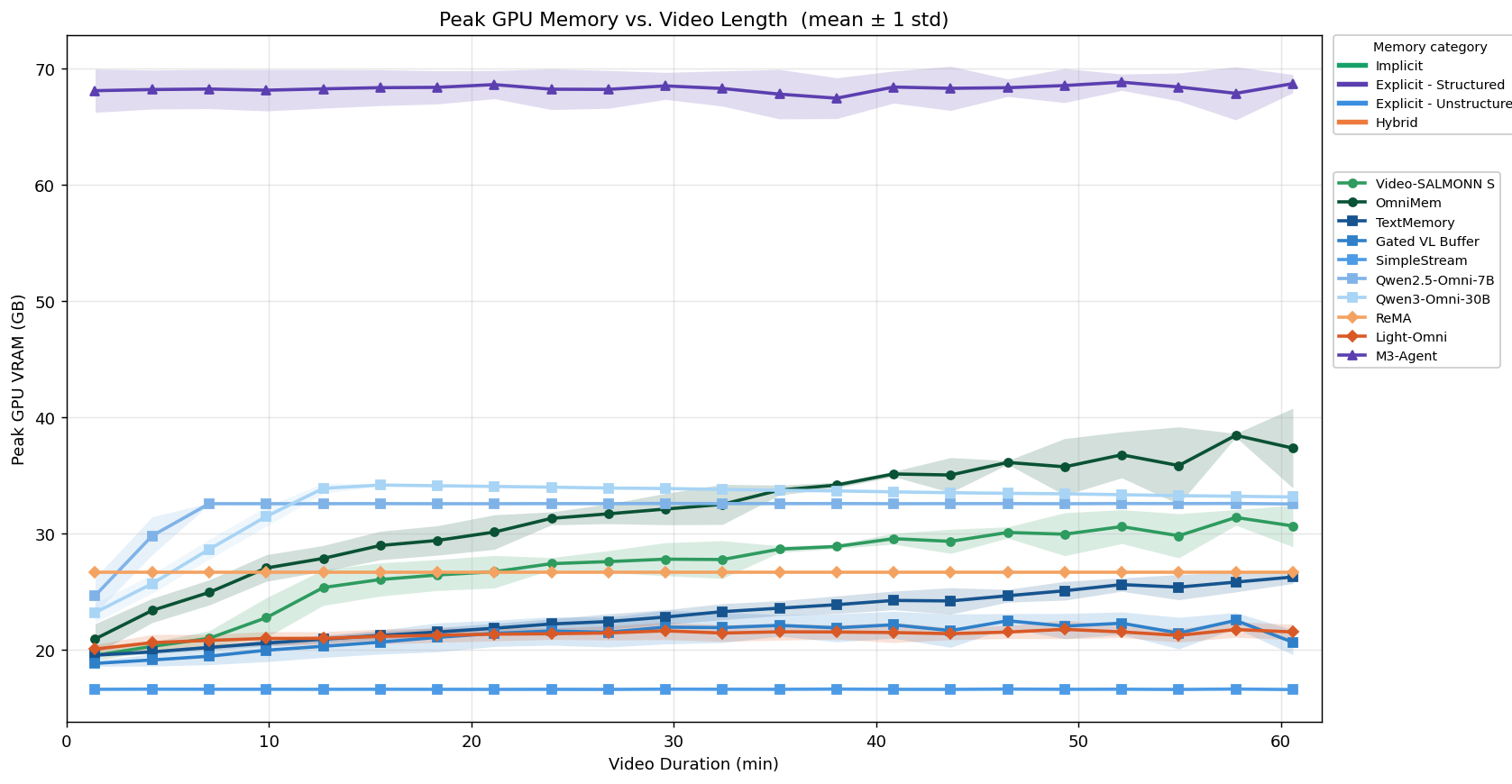}{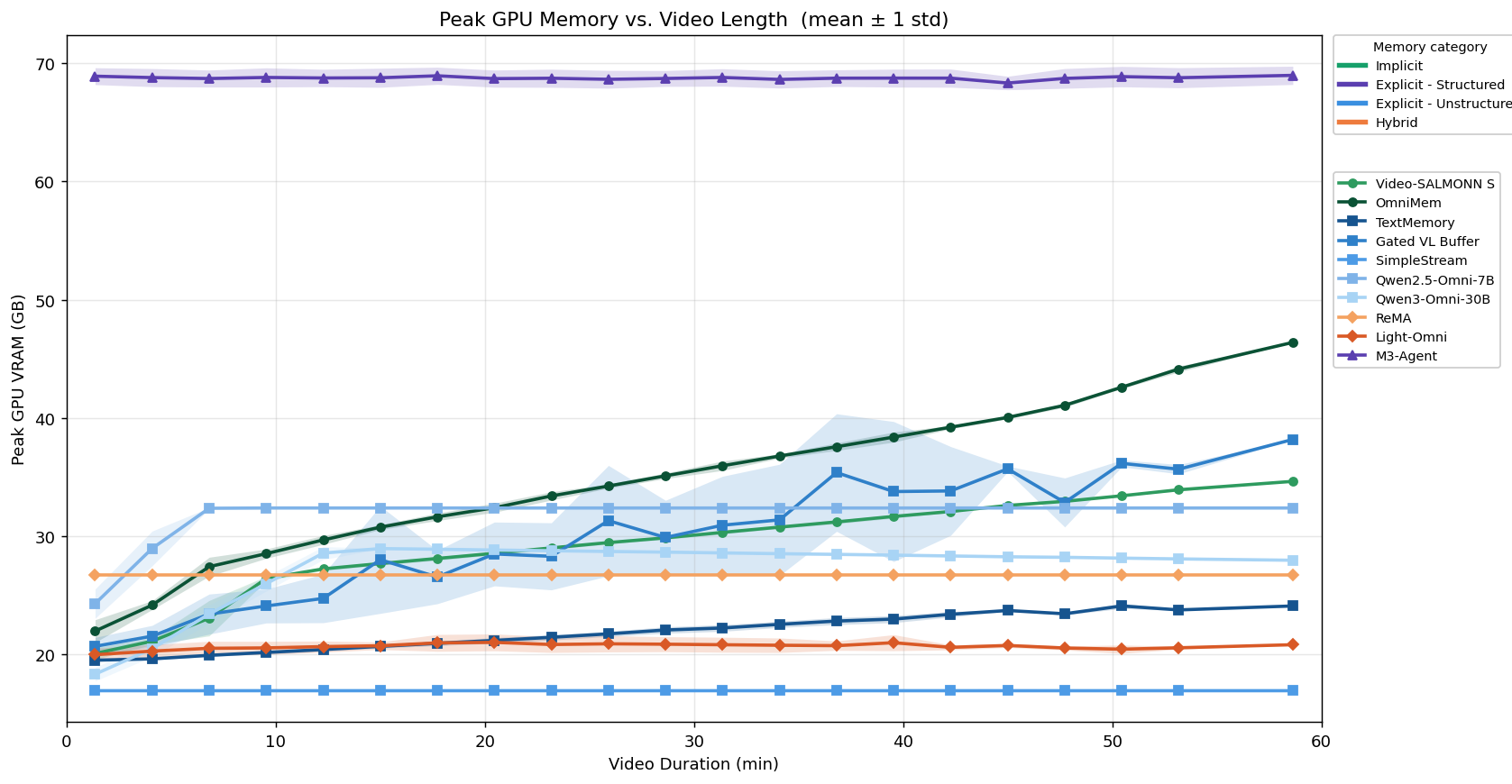}{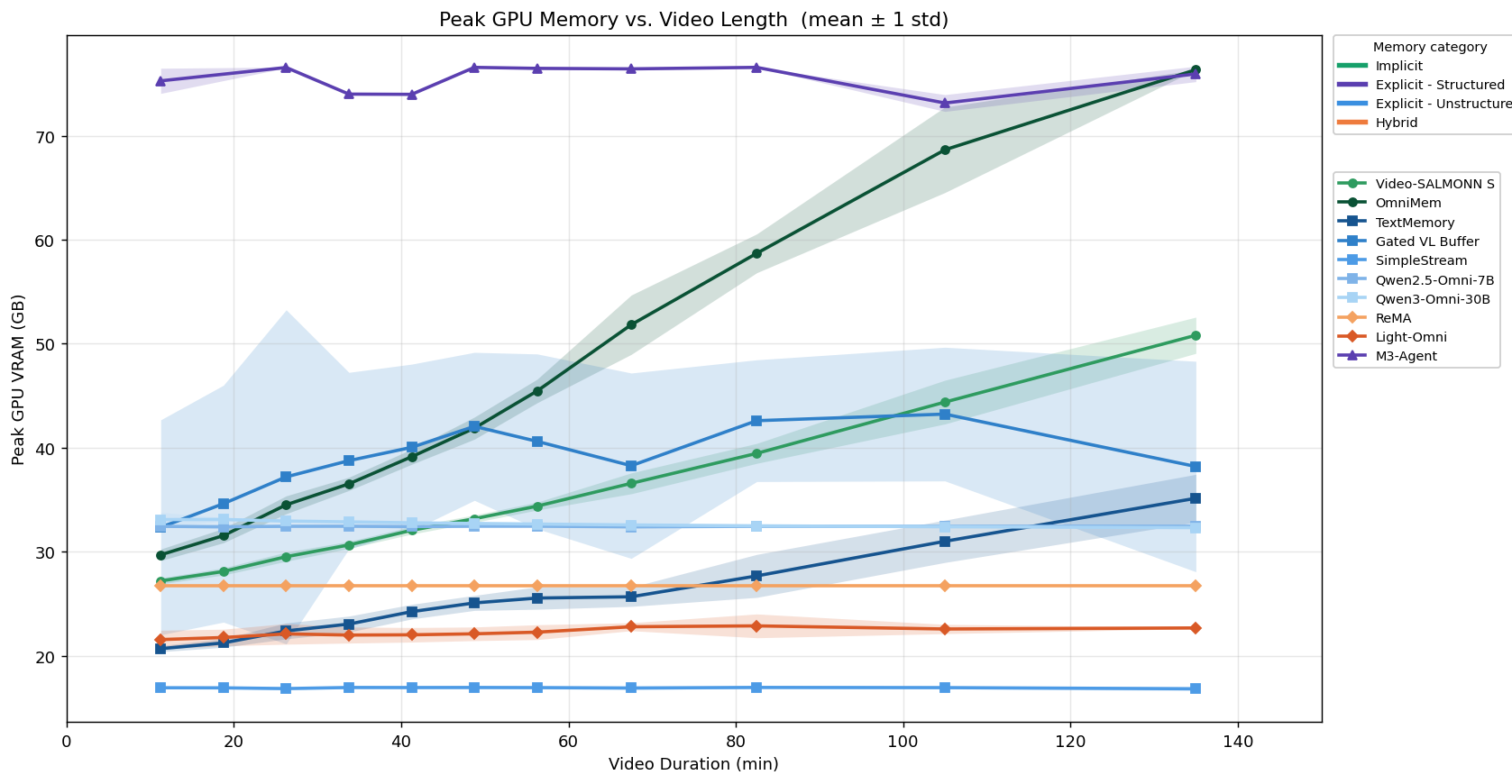}
  \caption{\textbf{Peak GPU memory} (mean $\pm$1 std). Note that this is not equal to the size of written memory for each representation.
  In general, OmniMem (21$\rightarrow$38\,GB) and Video-SALMONN S (21$\rightarrow$31\,GB) grow because their implementation encodes the whole video before any pruning, while hybrid methods (ReMA, and Light-Omni) stay relatively stable with vLLM-occupied memory. On TraceAV-Bench, OmniMem VRAM grows significantly for videos past 60 minutes.}
  \label{fig:app_mmou_vram}\label{fig:app_m3_vram}\label{fig:app_tr_vram}
\end{figure}

\paragraph{Peak GPU memory.}
\begin{itemize}
  \item Peak PyTorch-allocated GPU memory during a query, versus $T$ (\cref{fig:app_mmou_vram}).
\end{itemize}

\subsection{Evaluation Protocols}
\label{sec:app_hw}
\paragraph{Hardware and measurement.}
\begin{itemize}
  \item All eval methods run on a single NVIDIA L40S (48\,GB) at batch size 1, unless a method needs tensor parallelism (M3-Agent's served LLM ran on two L40S GPUs). 
  \item The case study and our improved method (\cref{sec:bottleneck}; training and evaluation) were run on nodes with two NVIDIA H100 (80\,GB) GPUs.
  \item Each question builds its own memory in a streaming manner and reads its own memory from scratch (assuming no caching across questions).
\end{itemize}

\paragraph{Write/read split.}
\begin{itemize}
  \item \emph{Write} is all query-independent work that builds the persistent memory; \emph{read} is all query-dependent work (retrieval, selection, prefill of the question and decoding).
  \item Full-context models (Qwen2.5-Omni, Qwen3-Omni) have no persistent memory and thus their whole forward pass is counted as read.
\end{itemize}

\paragraph{Scoring.}
\begin{itemize}
  \item MMOU-mini and TraceAV-Bench are multiple choice, parsed by each method's own answer parser. Unanswered questions (OOM, context overflow, parse failure) count as wrong.
  \item M3-Bench-robot is open-ended and scored by a local off-the-shelf Qwen3-8B judge for all baselines.
\end{itemize}

\label{sec:app_methods}
\paragraph{Method configurations.}
\begin{itemize}
  \item Every method runs in its released configuration: its own prompts, answer parser, checkpoints, frame and token budgets, and hyperparameters. Our adapters wrap each repository's inference code rather than reimplementing it.
  \item The only substitution is the reasoning or answering model of methods that call a proprietary LLM: it is replaced by a local Qwen3-VL-8B model, with the method's prompt unchanged.
  \item Backbones, memory units and write/read mechanisms per method are listed in \cref{tab:methods}.
  
  \item Decoding is greedy for all methods except ReMA and M3-Agent, which keep their released sampling (temperature 0.6; M3-Agent also top-$p$ 0.95, top-$k$ 20). Gemini uses temperature 0.
\end{itemize}

\clearpage
\section{Additional Evaluation Results}
\label{sec:app_evalres}

\subsection{KPI Profiles}
\label{sec:app_profiles}

\begin{figure}[!htbp]
  \centering
  \newcommand{\appspider}[2]{%
    \begin{subfigure}[t]{0.32\linewidth}\centering
      \includegraphics[width=\linewidth,height=0.24\textheight,keepaspectratio]{#1}
      \caption*{#2}
    \end{subfigure}}
  \appspider{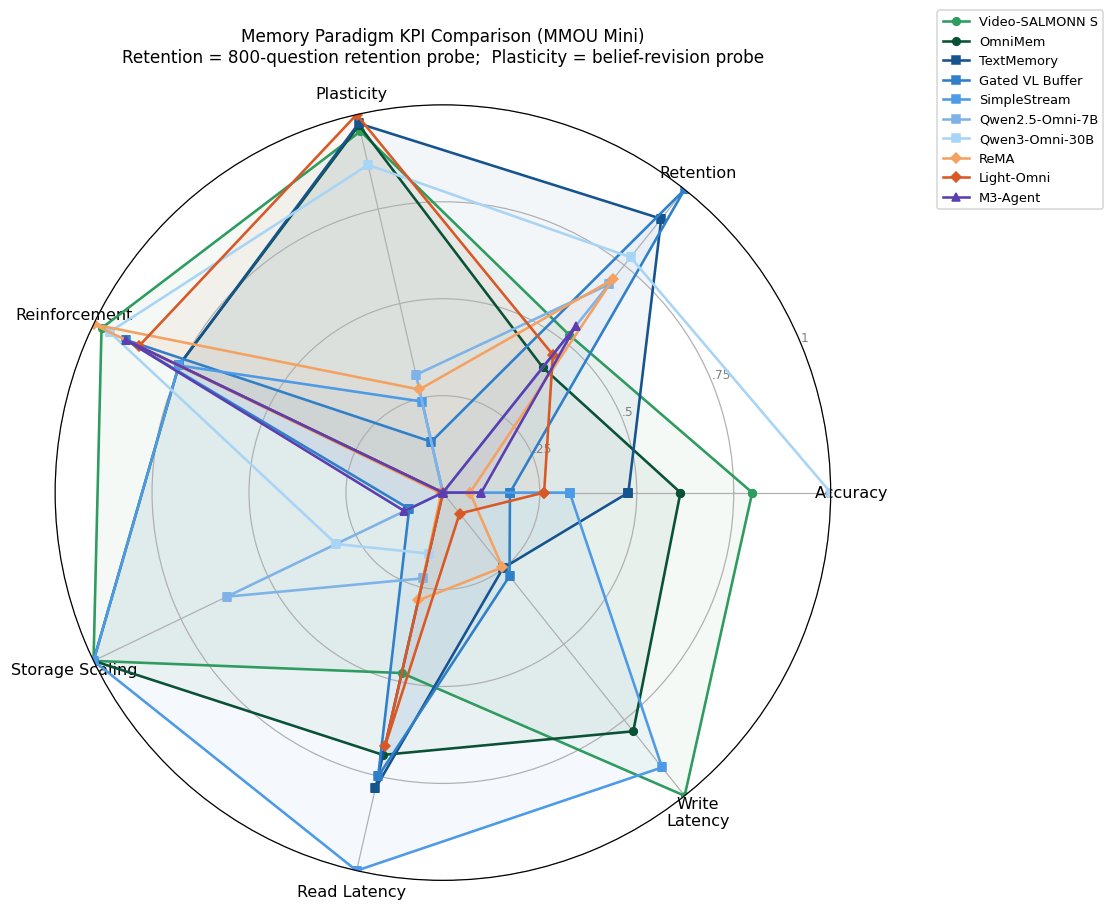}{(a) MMOU-mini: all KPIs}\hfill
  \appspider{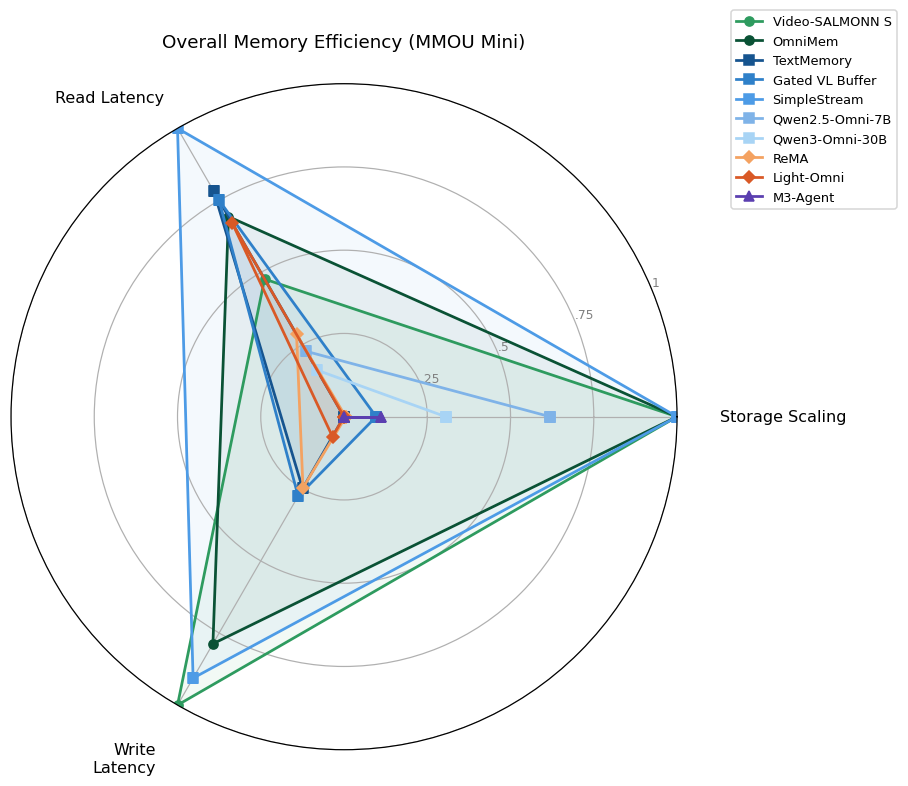}{(b) MMOU-mini: efficiency}\hfill
  \appspider{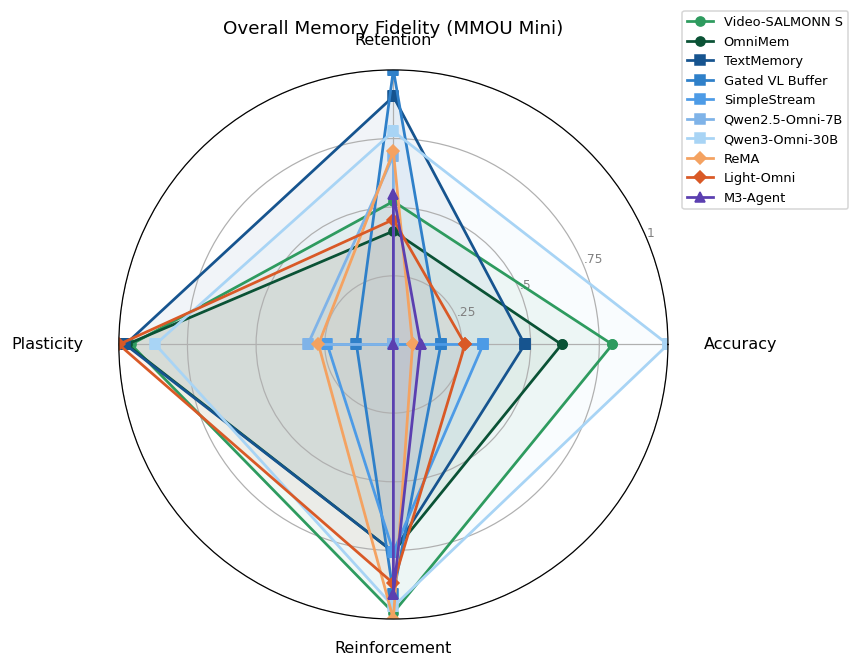}{(c) MMOU-mini: fidelity}\\[4pt]
  \appspider{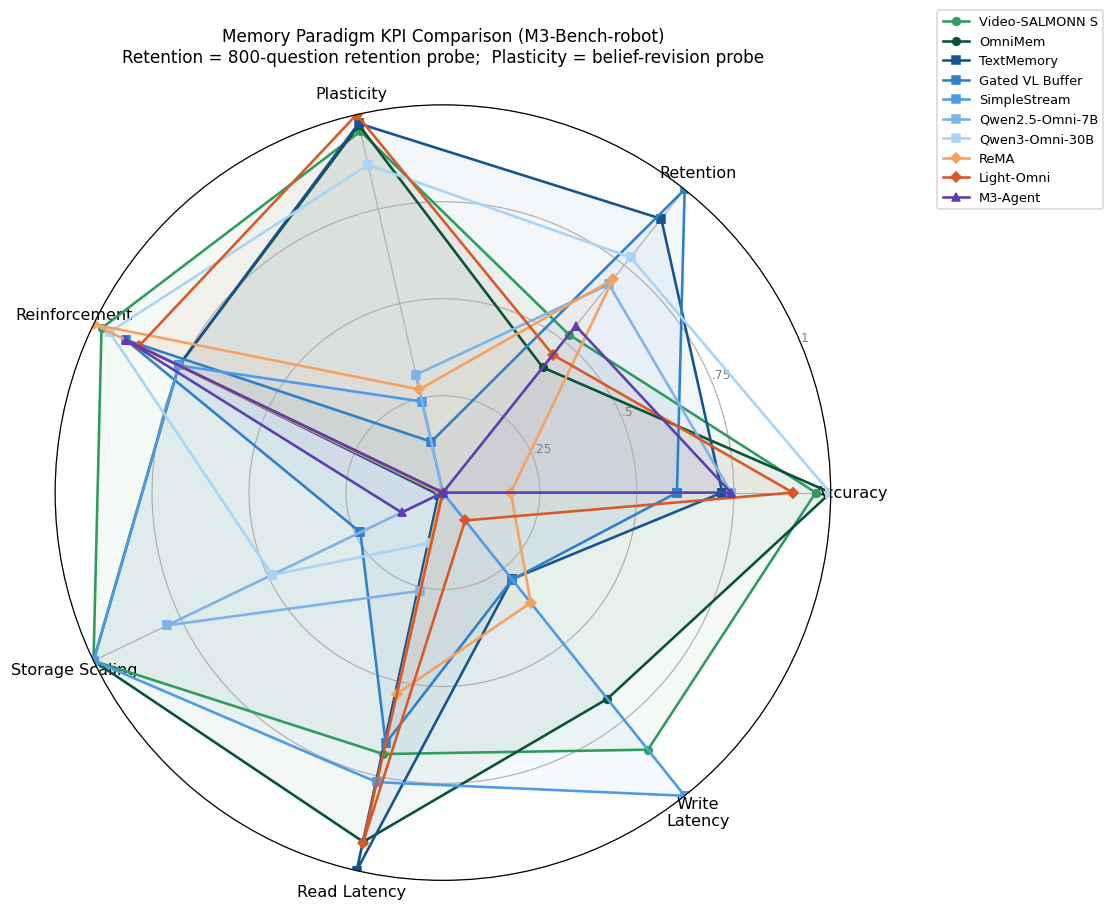}{(d) M3-Bench-robot: all KPIs}\hfill
  \appspider{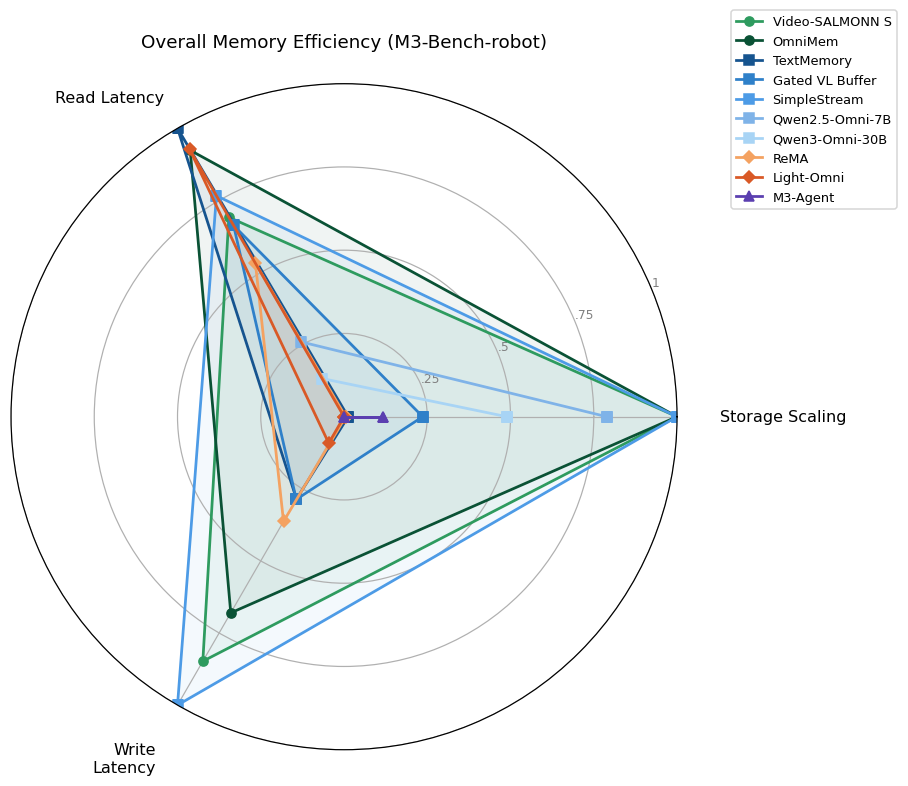}{(e) M3-Bench-robot: efficiency}\hfill
  \appspider{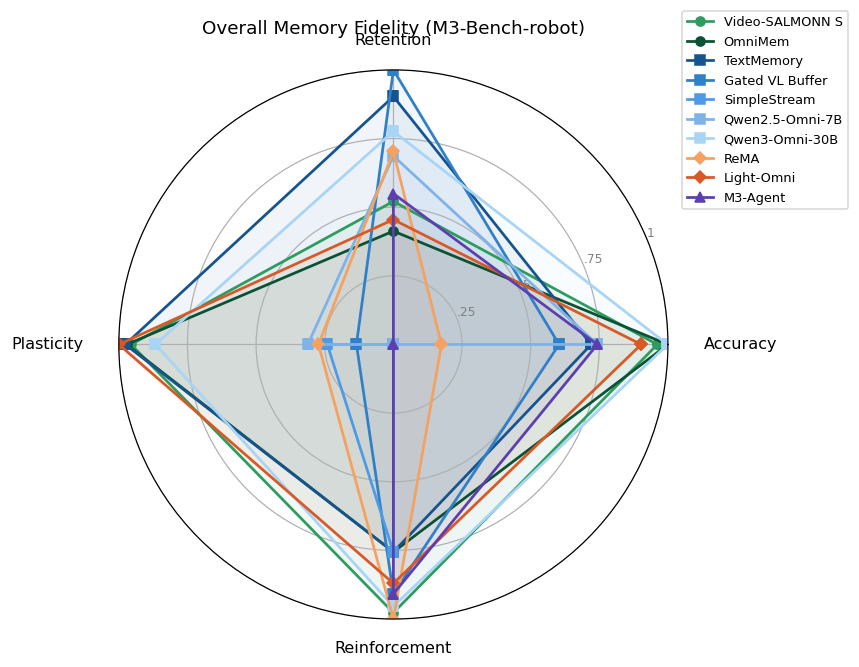}{(f) M3-Bench-robot: fidelity}\\[4pt]
  \appspider{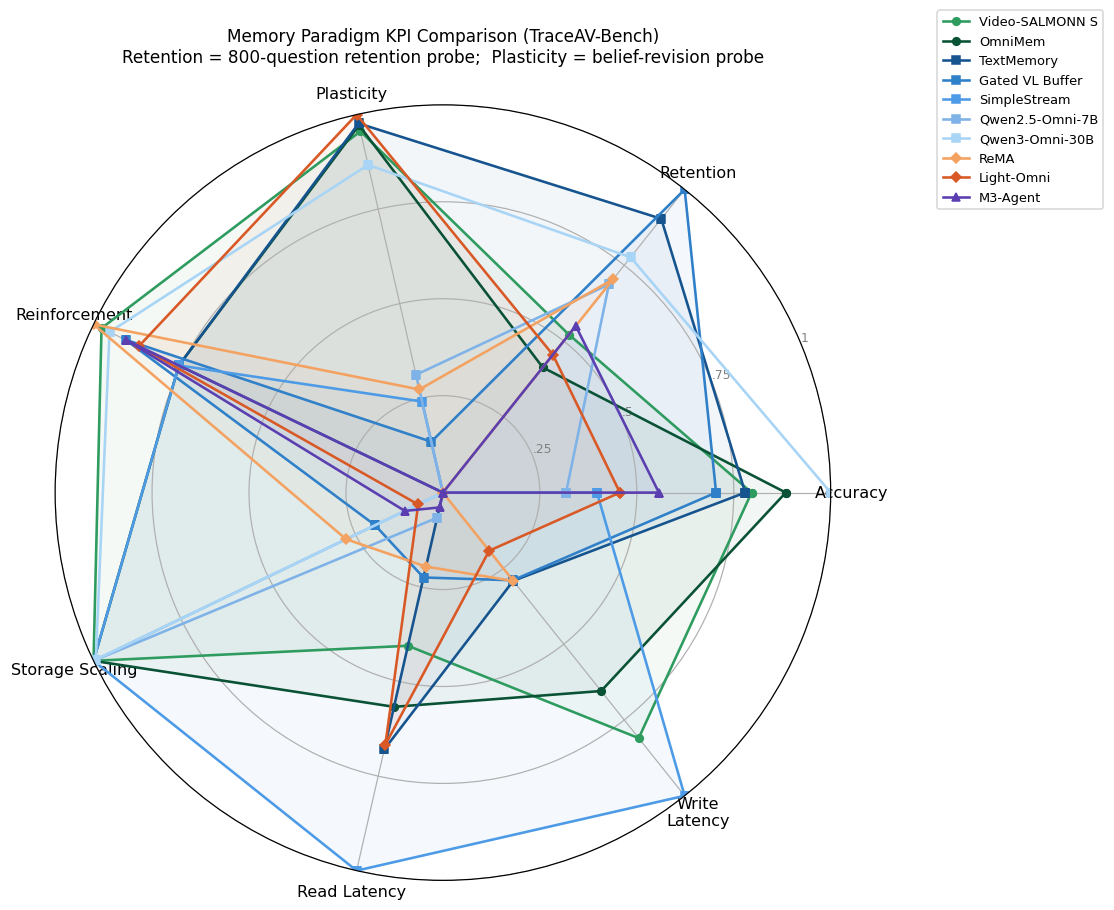}{(g) TraceAV-Bench: all KPIs}\hfill
  \appspider{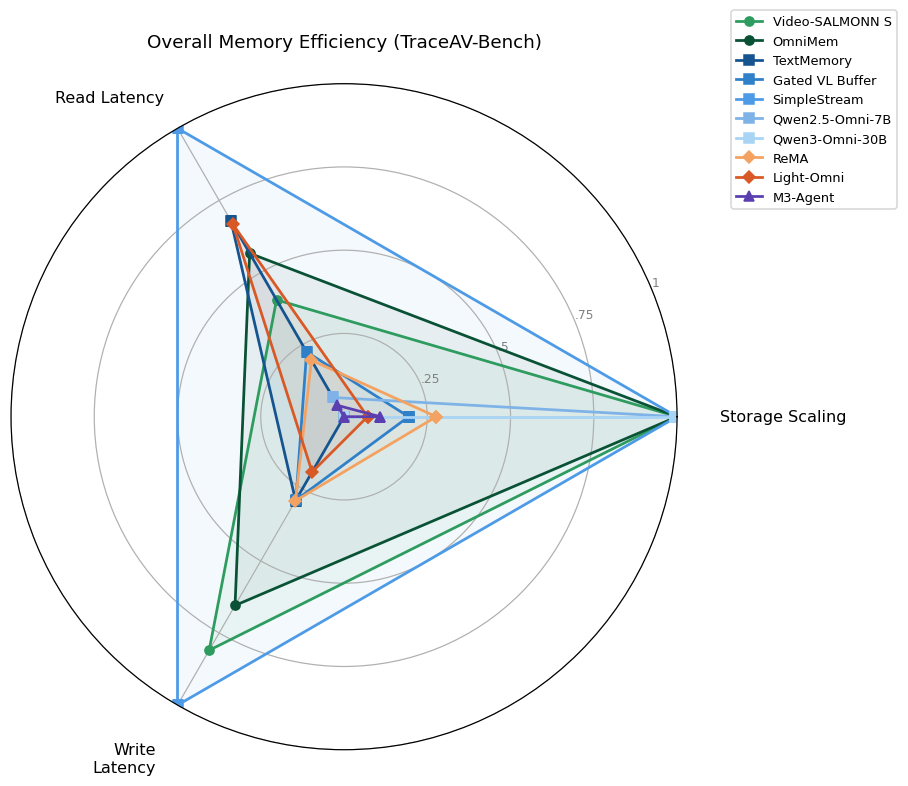}{(h) TraceAV-Bench: efficiency}\hfill
  \appspider{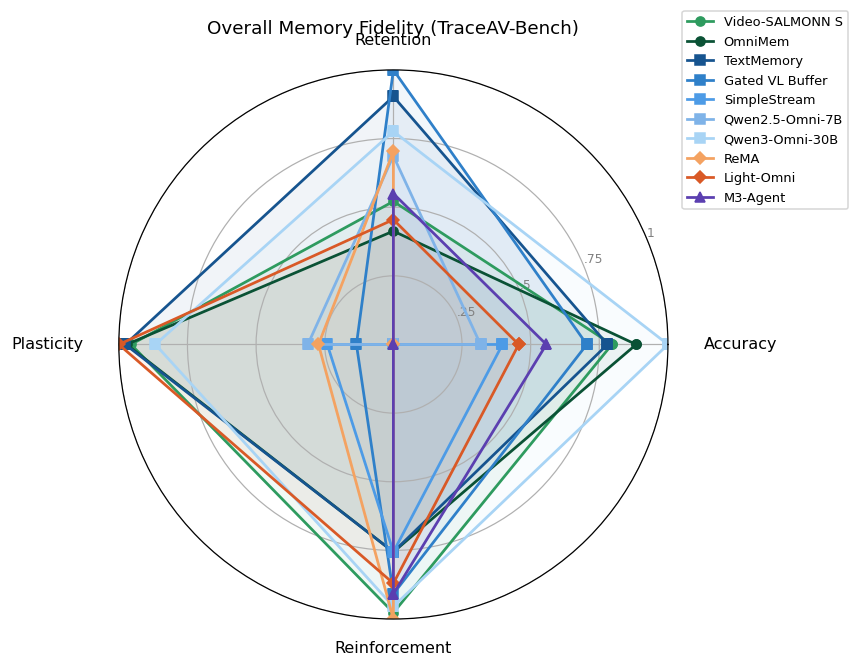}{(i) TraceAV-Bench: fidelity}
  \caption{\textbf{Detailed KPI profiles} per benchmark: all seven axes (left) and the same axes split into efficiency (middle) and fidelity (right). Each axis is min-max normalized across the methods shown for that benchmark (outward is better): Accuracy; Retention (100 - accuracy drop); Plasticity (1 - post-update accuracy dip); Reinforcement (accuracy change from 1 to 5 repetitions, \cref{tab:redundancy}); Storage scaling ($1-$ log-log storage slope); Read latency (median query time per question) and Write latency (median write time per video), both log-scaled with faster = outward.}
  \label{fig:app_spider}\label{fig:app_spider_split}
\end{figure}

\begin{figure}[!htbp]
  \centering
  \newcommand{\appspidercat}[2]{%
    \begin{subfigure}[t]{0.32\linewidth}\centering
      \includegraphics[width=\linewidth,height=0.21\textheight,keepaspectratio]{#1}
      \caption*{#2}
    \end{subfigure}}
  \includegraphics[width=0.95\linewidth]{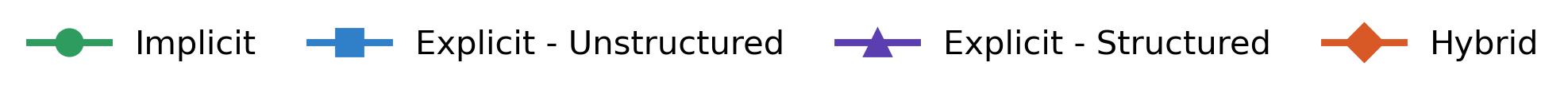}\\[2pt]
  \appspidercat{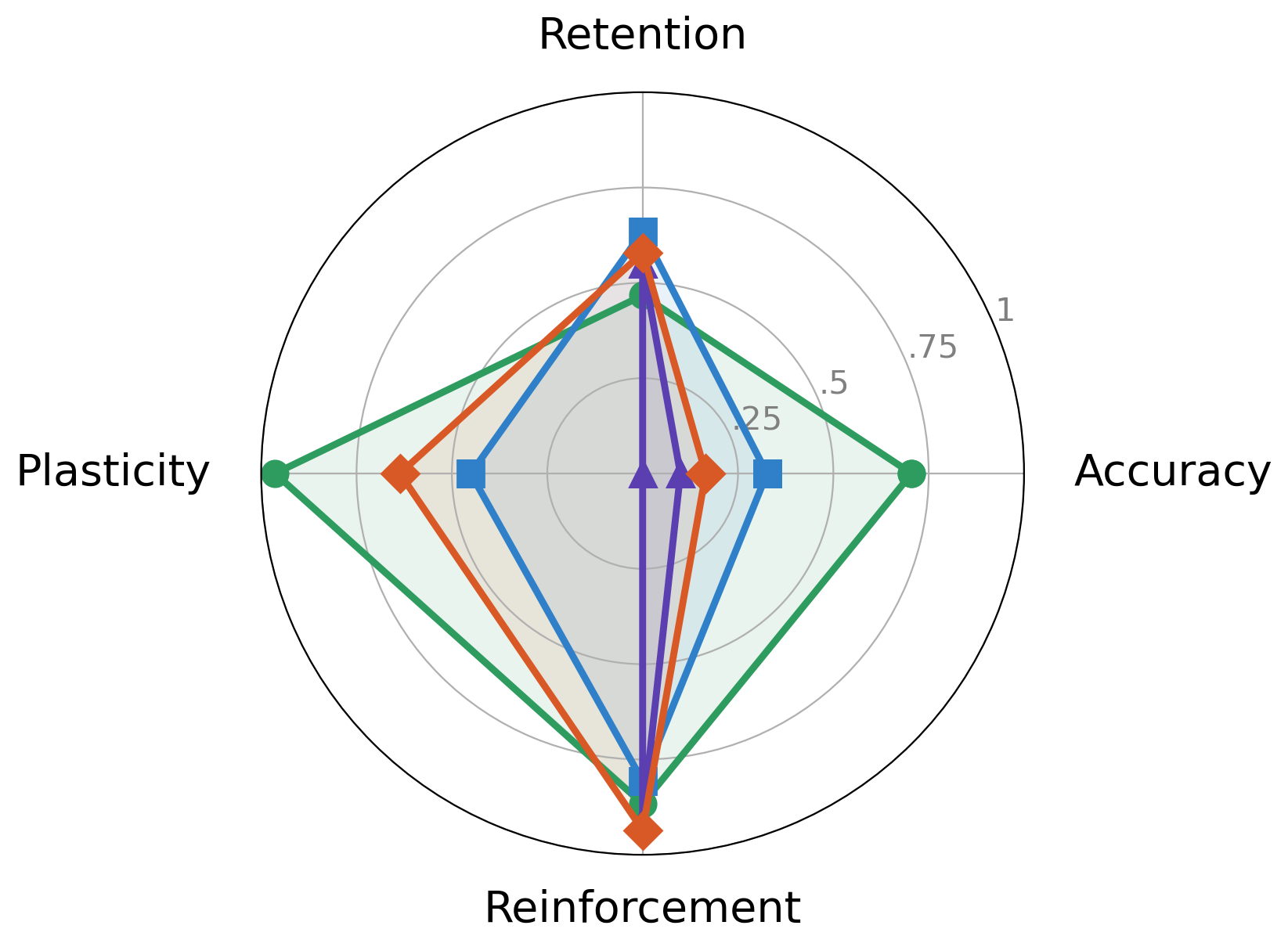}{(a) MMOU-mini: fidelity}\hfill
  \appspidercat{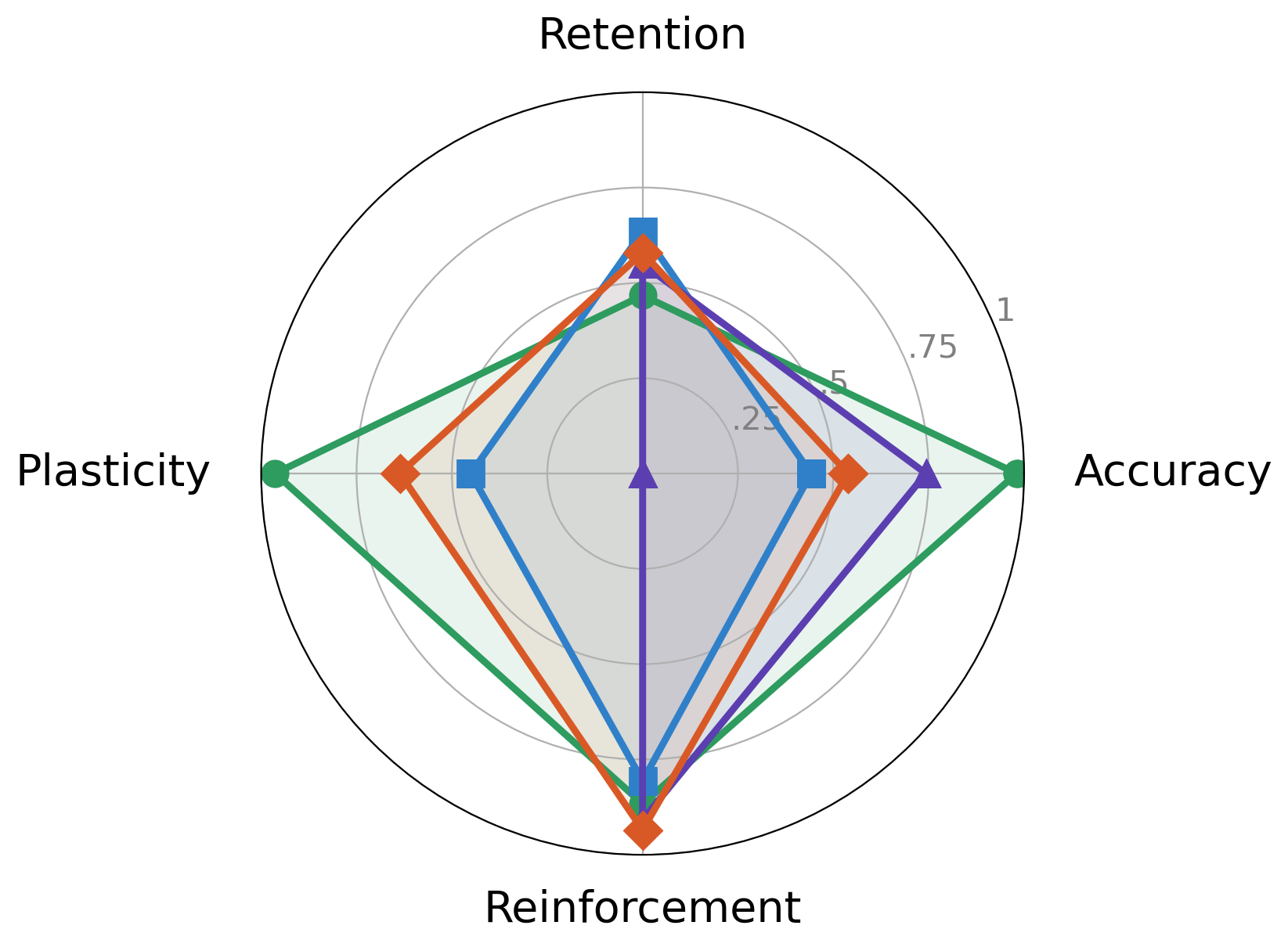}{(b) M3-Bench-robot: fidelity}\hfill
  \appspidercat{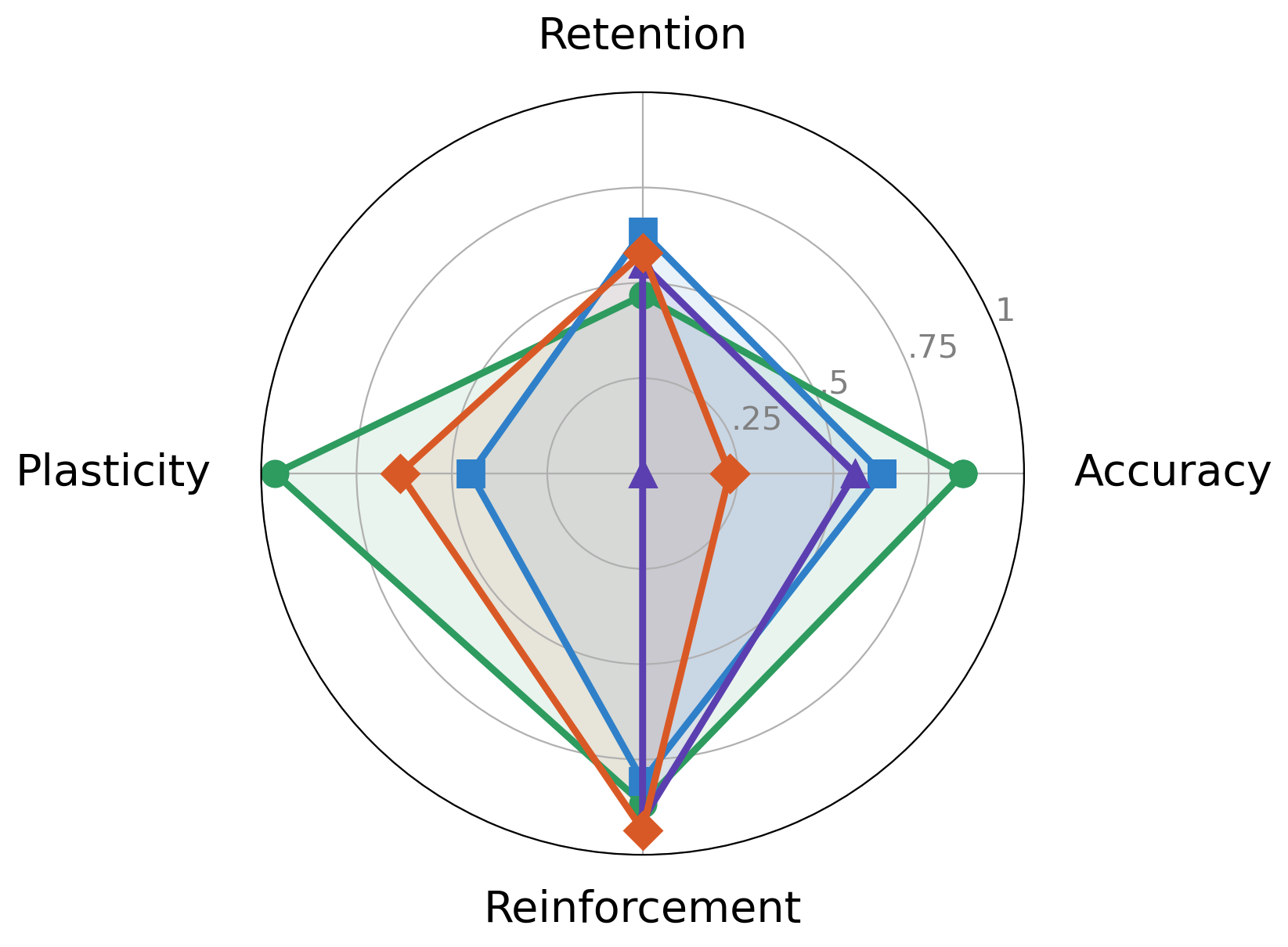}{(c) TraceAV-Bench: fidelity}\\[4pt]
  \appspidercat{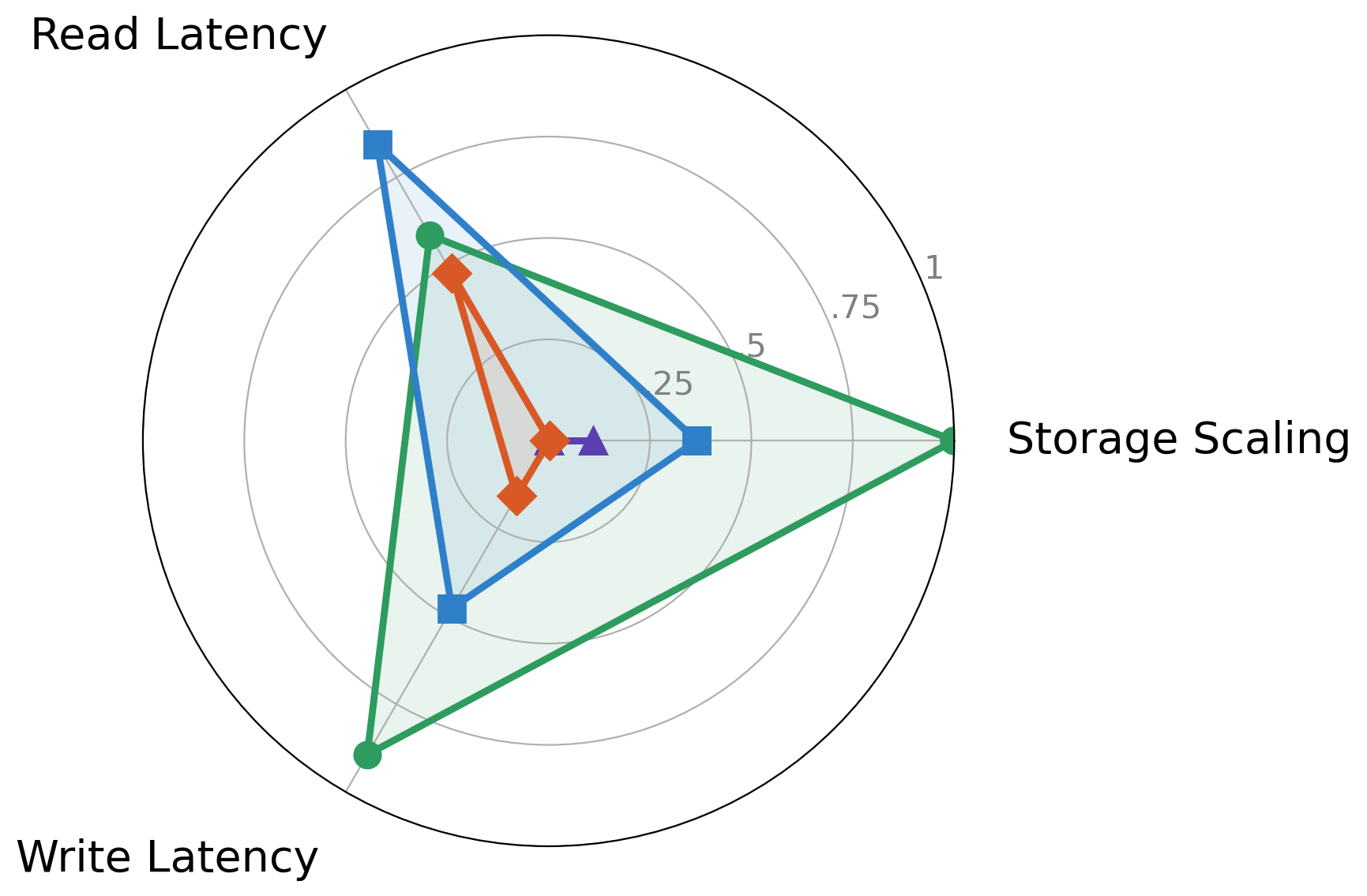}{(d) MMOU-mini: efficiency}\hfill
  \appspidercat{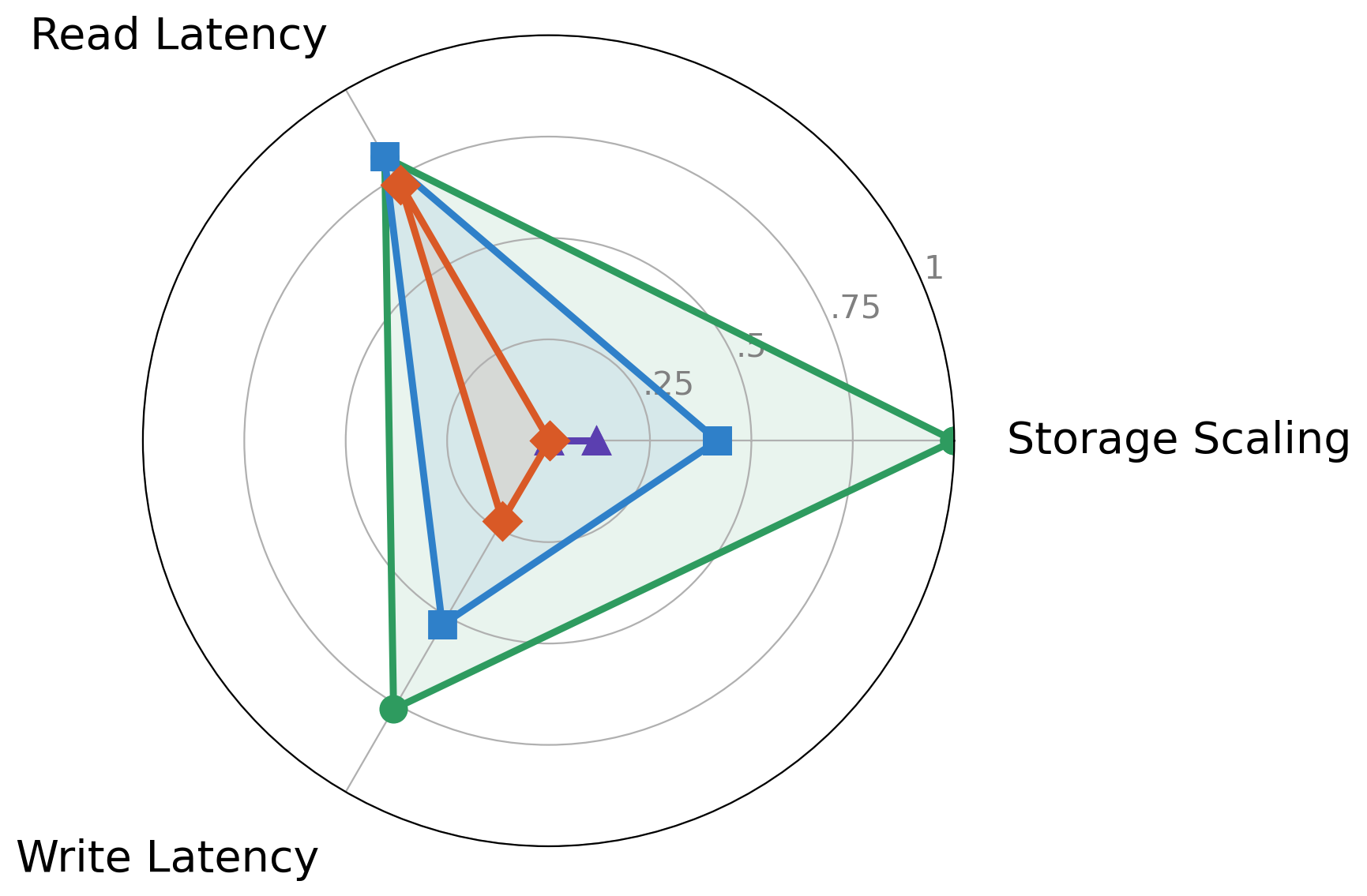}{(e) M3-Bench-robot: efficiency}\hfill
  \appspidercat{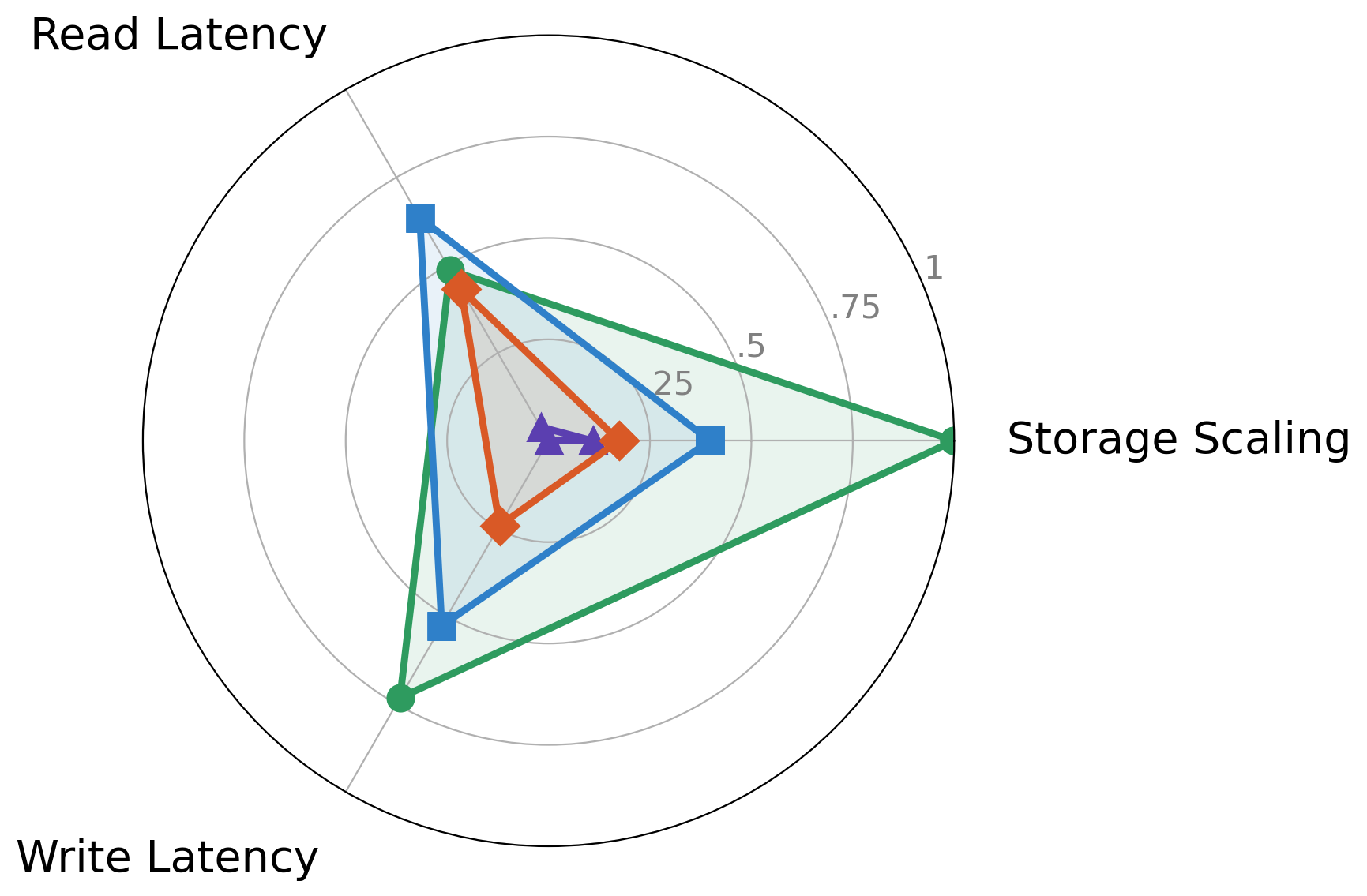}{(f) TraceAV-Bench: efficiency}
  \caption{\textbf{KPI profiles averaged by memory category.} Each line is the mean of the normalized per-method scores of \cref{fig:app_spider} over the methods in that category: implicit (Video-SALMONN S, OmniMem), explicit unstructured (TextMemory, Gated VL Buffer, SimpleStream), explicit structured (M3-Agent) and hybrid (ReMA, Light-Omni). An axis with no data for any member of a category is left as a gap.}
  \label{fig:app_spider_category}
\end{figure}

\begin{figure}[!htbp]
  \centering
  \includegraphics[width=0.85\linewidth,height=0.36\textheight,keepaspectratio]{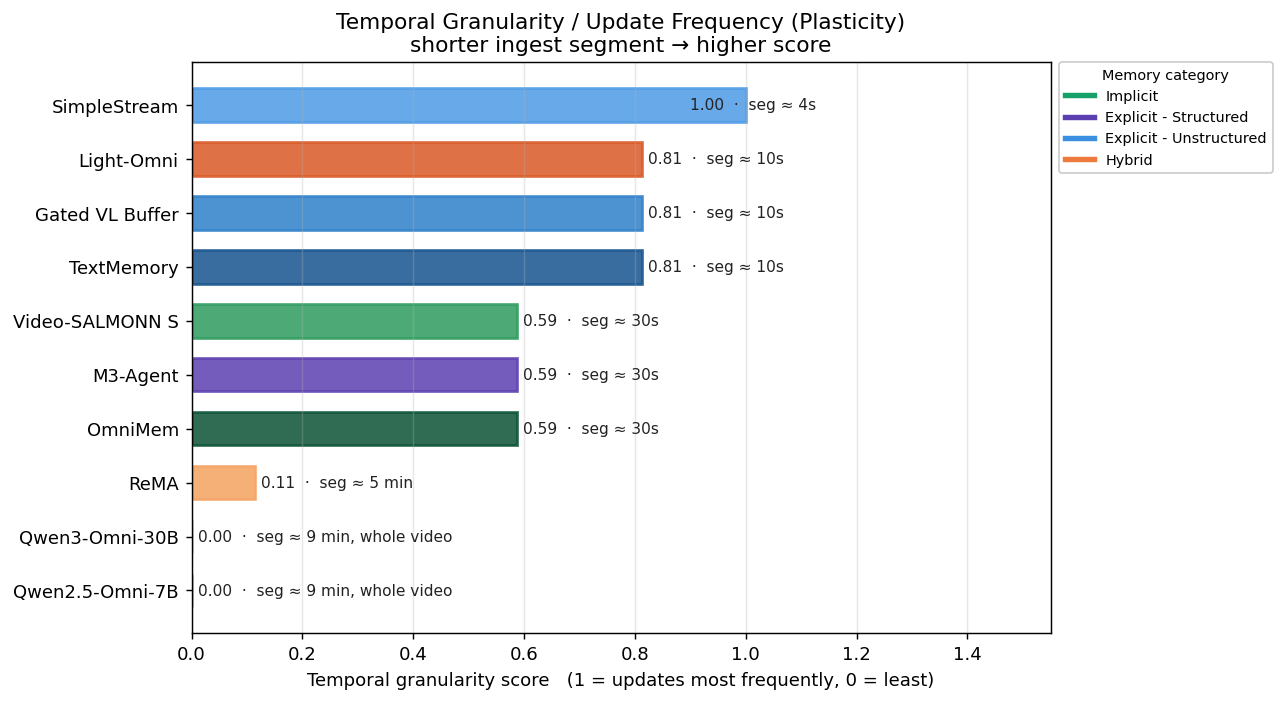}
  \caption{\textbf{Segment length / temporal granularity score} (log-normalized seconds of video per memory update; higher is finer). The full-context models take the whole video at once, so they score 0.}
  \label{fig:app_mmou_gran}
\end{figure}

\FloatBarrier
\subsection{Detailed Results}
\label{sec:appendix_plots}

\appneedspace{0.4\textheight}
\subsubsection{Detailed Accuracy}

\begin{figure}[H]
  \centering
  \appbench{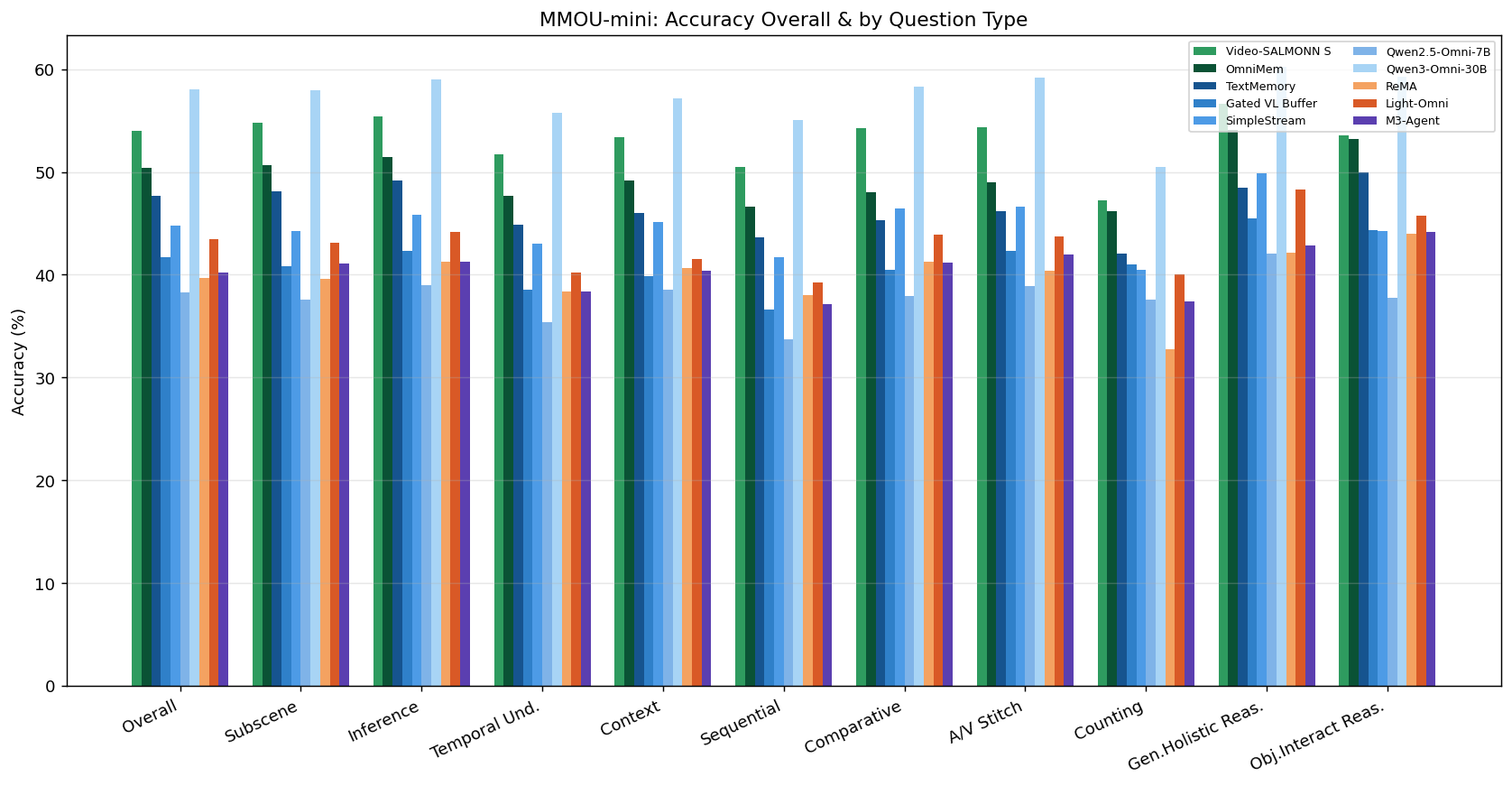}{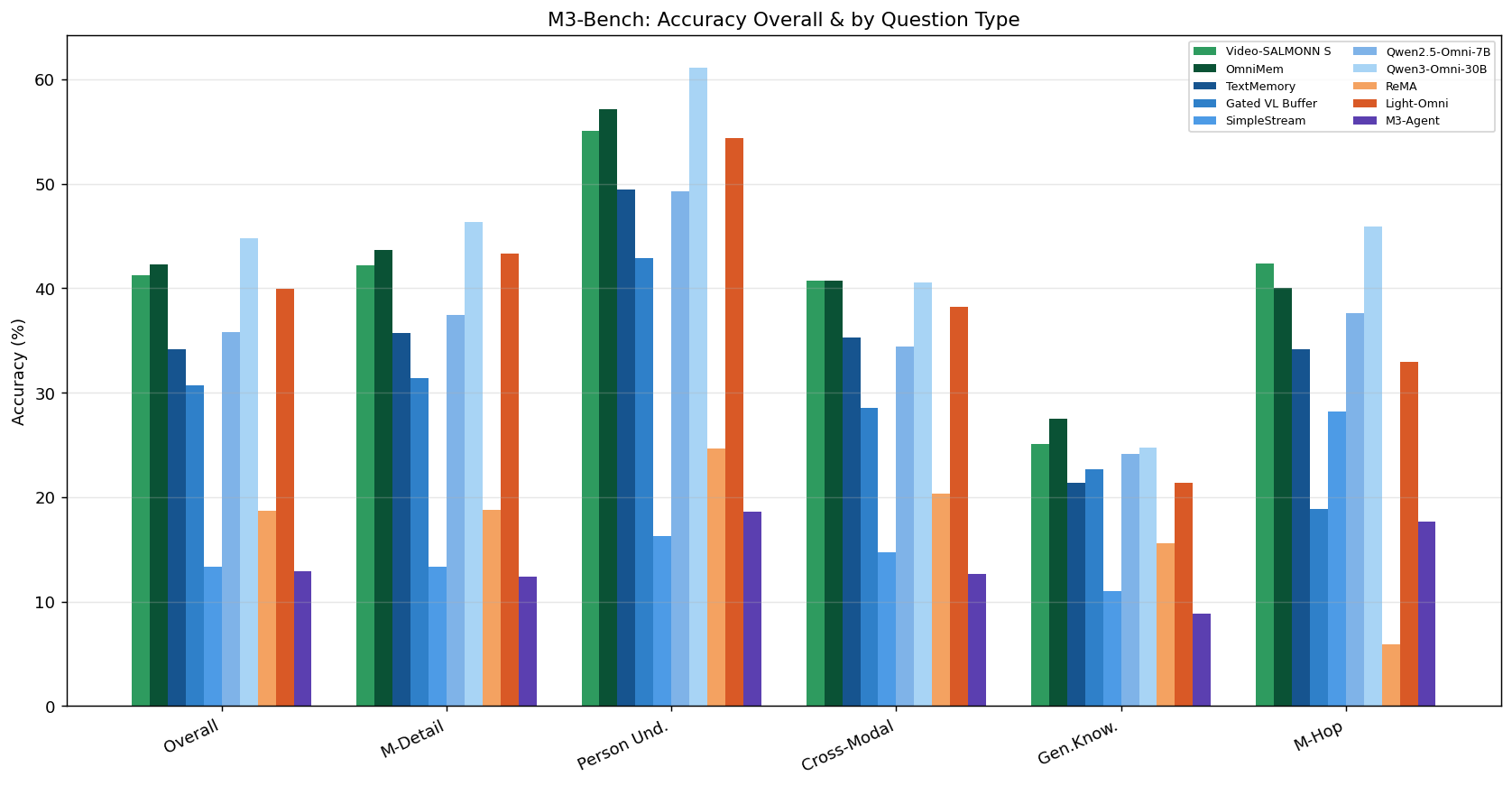}{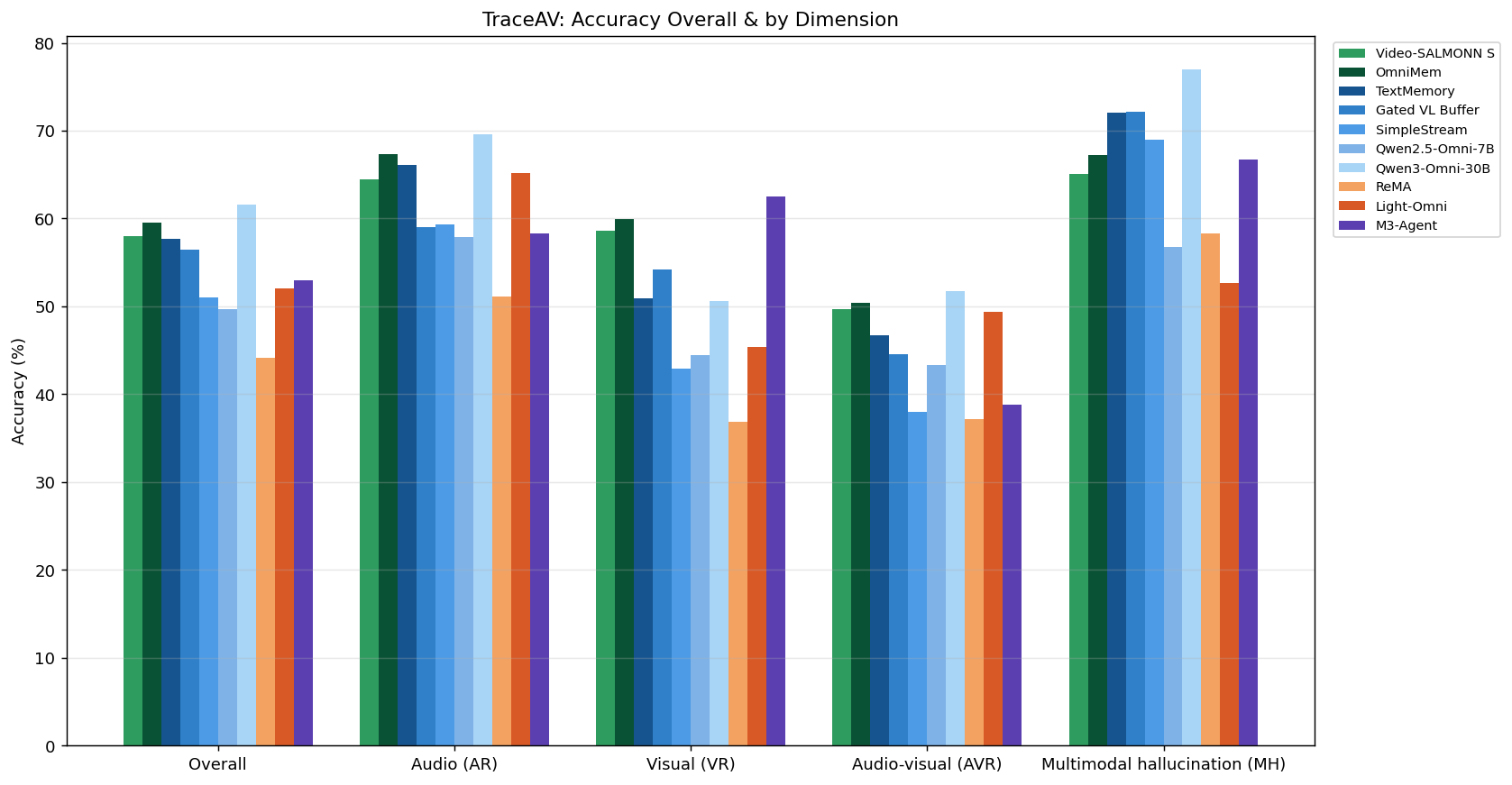}

  \caption{\textbf{Accuracy by question type.}
  (a) MMOU-mini question types. Counting is the hardest type for most methods and holistic reasoning the easiest. 
  (b) M3-Bench-robot question types. General knowledge is the hardest category on average while Person Understanding is the easiest.
  (c) TraceAV-Bench dimensions. Multimodal hallucination is the easiest dimension for most methods, and joint audio-visual reasoning is the hardest. There is more variance between methods per category here, with M3-Bench excelling on visual-only reasoning.}
  \label{fig:app_mmou_qtype}\label{fig:app_m3_qtype}\label{fig:app_tr_qtype}
\end{figure}

\appneedspace{0.4\textheight}
\subsubsection{Peak VRAM}

\appneedspace{0.4\textheight}
\subsubsection{Native Retention}
Static retention for each benchmark where accuracy is binned by the evidence lag time $\Delta t$. Plotted with accuracy at each lag time. Note that only MMOU-mini shows a decay curve while the other two benchmarks have more variance. This is likely because the higher lag bins have very few questions, e.g. M3-Bench has only $n=8$ questions at $\Delta t = 40$ minutes. Thus, for a more controlled retention decay experiment, we do the retention probe described in \cref{sec:retention_probe}.

\begin{figure}[H]
  \centering
  \includegraphics[width=0.75\linewidth,height=0.26\textheight,keepaspectratio]{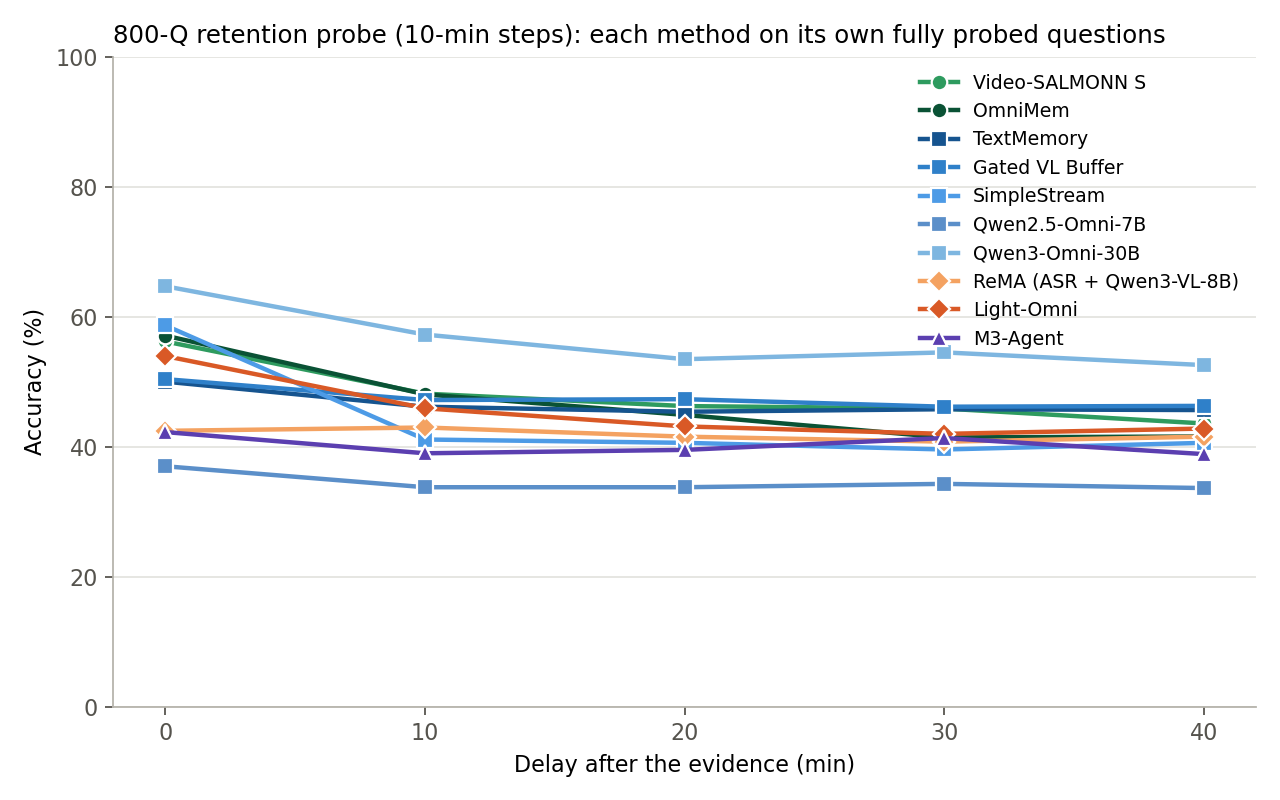}
  
  \caption{\textbf{800-question retention probe} on MMOU-mini plotted with the raw accuracy at each delay bin.}
  \label{fig:app_ret800}
\end{figure}

\subsubsection{Replay vs. Storage}
\label{sec:app_plasticity}

\subsubsection{Replay vs. Write Latency}

\subsection{Full-Context Reference: Gemini 3.8 Flash}
\label{sec:app_gemini}
As a reference for a full-context proprietary model, we choose Gemini-3.8-Flash as a SOTA representative. For each question, it receives the whole video prefix up to the query time through the API. Its numbers show what a model with the full stream in context achieves, not what a bounded memory can retain. In addition to benchmarking it on accuracy for the three benchmarks, we also test retention, plasticity, and reinforcement. 
On MMOU-mini (and the retention and reinforcement probes built on it), we give Gemini the prompt below, which follows the multiple-choice question format used in Video-SALMONN S, with the video inserted at the placeholder. Decoding uses temperature 0.

\begin{center}
\fbox{\parbox{0.92\linewidth}{\small\ttfamily
Select the best answer to the following multiple-choice question based on the video. \textrm{\textit{[video]}}\\
Respond with only the letter (A, B, C, ..., J) of the correct option.\\
\textrm{\textit{\{question\}}}\\
A. \textrm{\textit{\{option A\}}}\\
\dots\\
J. \textrm{\textit{\{option J\}}}\\
The best answer is:
}}
\end{center}

\begin{figure}[!htbp]
  \centering
  \begin{subfigure}[t]{0.32\linewidth}\centering
    \includegraphics[width=\linewidth]{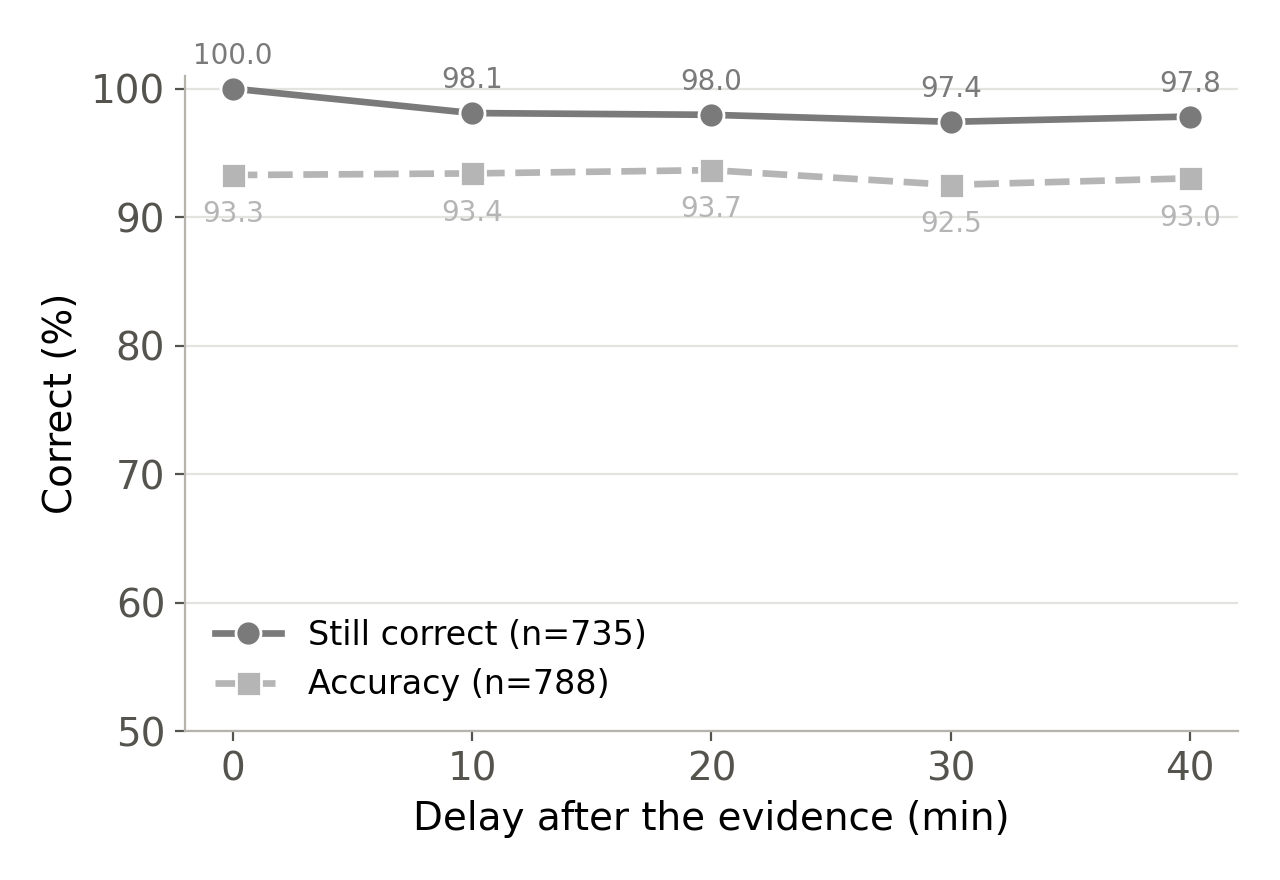}
    \caption*{(a) Retention (MMOU-mini)}
  \end{subfigure}\hfill
  \begin{subfigure}[t]{0.32\linewidth}\centering
    \includegraphics[width=\linewidth]{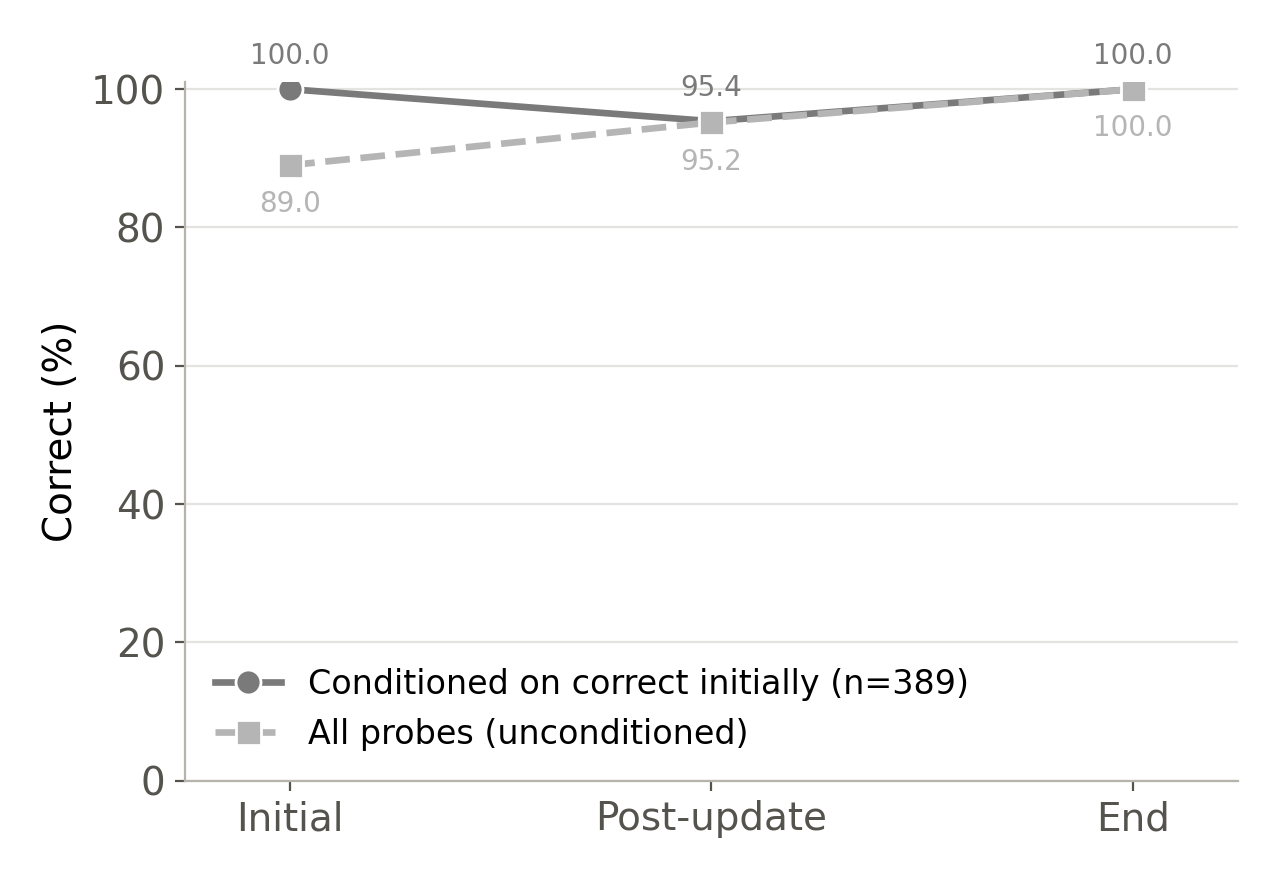}
    \caption*{(b) Plasticity (belief revision)}
  \end{subfigure}\hfill
  \begin{subfigure}[t]{0.32\linewidth}\centering
    \includegraphics[width=\linewidth]{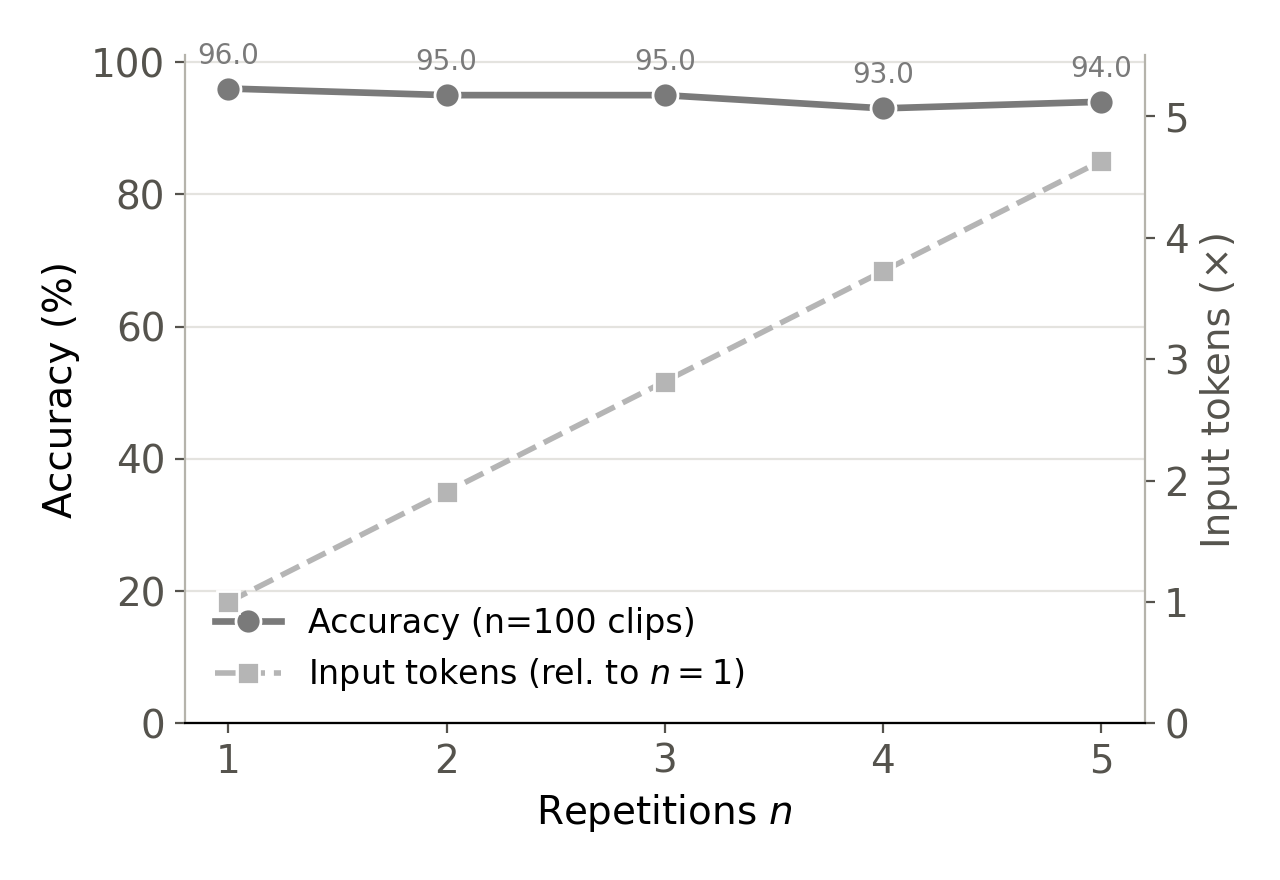}
    \caption*{(c) Reinforcement (MMOU-mini)}
  \end{subfigure}
  \caption{\textbf{Gemini 3.8 Flash on the fidelity probes.}
  (a) 800-question retention probe: accuracy stays at 93\% from 0 to 40\,min (12 questions could not be answered), and 97.8\% of the questions answered correctly at 0\,min are still correct at 40\,min.
  (b) Belief revision: 89.0\% of all threads are correct before the update; of those, 95.4\% correctly capture updated information right after, and 100\% by the end of the video. This indicates some small information overlap mistakes where recent tokens do not take precedent over previous ones.
  (c) Repetition probe: accuracy stays at 93--96\% while the input grows linearly (4.6$\times$ tokens at $n{=}5$), since the whole repeated video is sent at every query. This shows that ``forgetting'' is not the bottleneck for full-context models at these context lengths.}
  \label{fig:app_gemini_probes}
\end{figure}

\begin{figure}[!htbp]
  \centering
  \includegraphics[width=\linewidth]{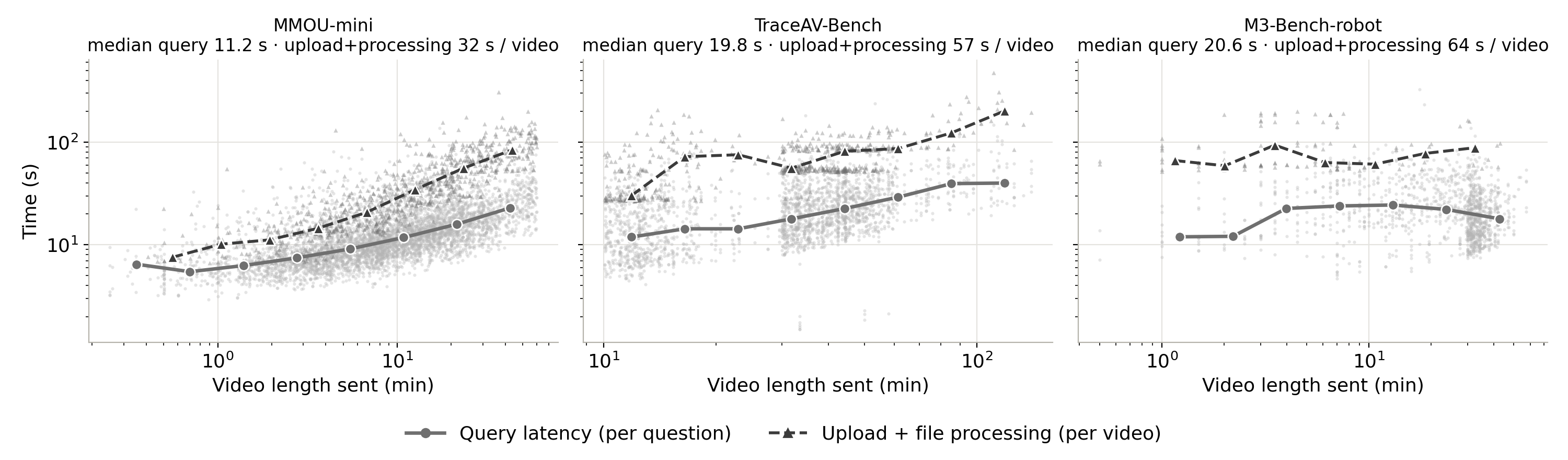}
  \caption{\textbf{Gemini 3.8 Flash runtime.} Since read and write latency cannot be fairly measured and compared when querying the API, we plot the runtime results separately here. For each question, we measure query latency as the time from request sent to full answer given, which includes model thinking time and plot against the length of the video sent.
  Median query latency is 11.2\,s on MMOU-mini, 19.8\,s on TraceAV-Bench and 20.6\,s on M3-Bench-robot, and grows with video length because the whole video is re-read at every question. As read times, these are within the range of the other baselines, though TraceAV-Bench and M3-Bench-robot API query times are on the higher end.}
  \label{fig:app_gemini_latency}
\end{figure}

\clearpage
\section{Additional Results for the Case Study}
\label{sec:app_casestudy}

\subsection{Overall Accuracy}
\label{sec:app_cs_acc}

\begin{figure}[!htbp]
  \centering
  \includegraphics[width=0.7\linewidth]{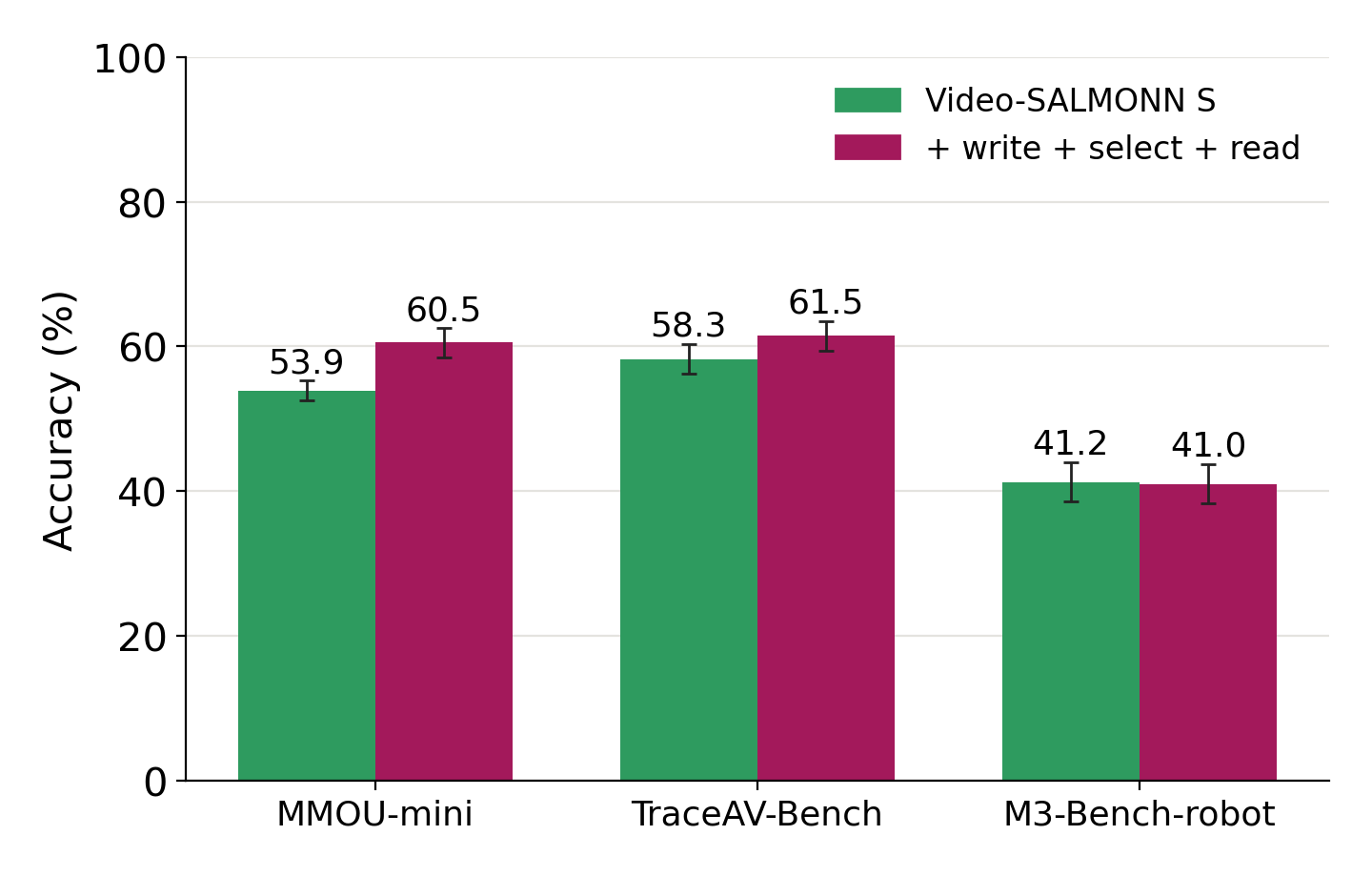}
  \caption{\textbf{Video-SALMONN S vs.\ our full method} (pruned write + learned select + LoRA read adapter trained for 400 steps). For open-answer questions, the adapted model answers more tersely (median 3 vs.\ 9 words).}
  \label{fig:app_bench_ours}
\end{figure}

\subsection{Ablations}
\label{sec:app_cs_oracle}

\begin{table}[!htbp]
  \centering
  \caption{\textbf{Full oracle loss decomposition} on 117 long video questions. Extension of \cref{tab:oracle_ladder} with intermediate rows. $\Delta$ is the paired change in accuracy from the row named in the last column.}
  \label{tab:app_oracle_full}
  \small
  \begin{tabular}{lcccl}
    \toprule
    Read / input & TTT on & TTT off & $\Delta$ (TTT on) & vs. \\
    \midrule
    Default 4K read                               & 44.4 & 43.6 & --                               & -- \\
    Full 32K read (no budget)                     & 50.4 & --   & +6.0 {\scriptsize(+8/$-$1, $p{=}0.039$)}  & default 4K \\
    No compression, full read                     & 52.3 & -- & --                     & -- \\
    Oracle read of the memory                     & 59.8 & 59.0 & +9.4 {\scriptsize(+14/$-$3, $p{=}0.013$)} & full 32K \\
    \quad + no video compression                  & 59.8 & 61.5 & +0.0 {\scriptsize(+5/$-$5)}       & oracle read \\
    \quad + no audio compression                  & 65.0 & 65.8 & +5.1 {\scriptsize(+6/$-$0, $p{=}0.031$)} & + no video comp. \\
    Oracle crop (evidence clip only)              & 70.1 & 70.9 & +9.4 {\scriptsize(+16/$-$4, $p{=}0.012$)} & oracle read, no video comp. \\
    \bottomrule
  \end{tabular}\\[2pt]
\end{table}

\begin{itemize}
  \item TTT\_MEM encoding has no measurable cost: turning it off changes the oracle read by +3/$-$1 and the oracle crop by +2/$-$1. It helps improve performance for cases where the read isn't given oracle information
  \item The largest performance increases are from a full 32k token read without budget constraints, and from having the oracle evidence clip alone.
\end{itemize}

\subsection{Read budget Experiments}
\label{sec:app_cs_budget}

\begin{table}[H]
  \centering
  \caption{\textbf{Fixed-budget reads} on long-117 (default write). The oracle rows always contain every evidence token ($\sim$1.5K); the rest of the budget $K$ is filled either by the default score or by the nearest-in-time tokens (contiguous context).}
  \label{tab:app_filler}
  \small
  \begin{tabular}{lcccc}
    \toprule
    Read & $K{=}1.5$K & $K{=}2$K & $K{=}4$K & $K{=}8$K \\
    \midrule
    Default score (no oracle)                  & 43.6 & 44.4 & 45.3 & 47.9 \\
    Evidence + default-score filler            & 55.6 & 54.7 & 51.3 & 50.4 \\
    Evidence + contiguous context              & --   & 59.0 & 56.4 & 57.3 \\
    \midrule
    Evidence only ($\sim$1.5K tokens)          & \multicolumn{4}{c}{59.8} \\
    \bottomrule
  \end{tabular}
\end{table}

\subsection{Method Details}
\label{sec:app_cs_rra}

\paragraph{Pruned write.}
Default Video-SALMONN S keeps a 32K-token video memory buffer: when new tokens arrive, it keeps the tokens that are least similar to their temporal neighbors using cosine similarity. In this way, old content keeps competing with new content and is easily gradually evicted. We change only which tokens are kept in this buffer before receiving the query.
\begin{itemize}
  \item \emph{Repeat detection.} Each token gets a redundancy score: its maximum cosine similarity to any earlier token in the buffer, computed on a fixed 256-dimensional random projection of the token embeddings. The 30\% of tokens with the highest score are treated as repeats of an earlier view.
  \item \emph{Reserved budget for old tokens.} Each time the token buffer overflows, 87.5\% of the buffer is reserved for the oldest tokens in the buffer, so content kept from early in the stream cannot be evicted immediately by newer content.
\end{itemize}

\paragraph{Learned selector.}
The default read keeps the 4K buffer tokens with the highest question-to-memory attention score. We replace half of this selection with a learned scorer that learns to extract relevant tokens better amongst distractors that might look ``similar'' to the question. The scorer is trained from scratch to predict whether a token lies in the annotated evidence window of the question (binary cross-entropy), on 13{,}299 question windows from the LLaVA-Video-178K \cite{LLaVA-Video} academic and CinePile \cite{rawal2024cinepile} video streams (550 held out), for 2 epochs with learning rate $10^{-3}$ and cosine decay.
\begin{itemize}
  \item \emph{Two passes.} One forward pass first reads the full buffer and for each token, records the maximum and mean cosine similarity between the question tokens' queries and the token's key in each of 32 heads of 12 layers of the answering LLM (768 features).
  \item \emph{Scorer.} A linear layer over these features, followed by temporal smoothing at 1, 5, 15 and 45\,s (evidence is contiguous in time), gives a per-token relevance score (774 parameters in total).
  \item \emph{Selection.} The read keeps 2K tokens by the default score and the 2K highest-scoring remaining tokens by the learned score; the second pass answers from these tokens only.
\end{itemize}

\paragraph{Read adapter training details.} A lightweight read adapter on top of the Qwen answer model backbone enables the model to leverage evidence in the 4k token input better and ignore distractor tokens in the context. The adapter is trained on data listed in \cref{tab:app_rra_data}: 16{,}743 questions on 1{,}342 long streams (1{,}100\,h), built from the LLaVA-Video-178K academic sources (ActivityNet, Charades, NExT-QA, YouCook2) and CinePile. No MMOU, TraceAV-Bench or M3-Bench videos or questions were in the training data. Checkpoints are evaluated on a held-out 120-question validation set (94 multiple-choice, 26 open-ended).

\begin{itemize}
  \item \emph{Hyperparameters.} Rank-16 LoRA ($\alpha{=}32$) on the answering LLM (43.6M parameters), trained from the released Video-SALMONN S weights. Learning rate $5{\times}10^{-5}$ with cosine decay over an 800-step schedule (20 warm-up steps), gradient accumulation 8 (effective batch of 8 questions). The reported checkpoint is step 400, i.e.\ 3{,}200 questions seen (0.19 epochs), which took about 7\,h on one NVIDIA H100 (80GB) GPU. 
  \item \emph{Data format.} Each question in the data is formatted as 10-option multiple-choice, 4-option multiple-choice, or open-ended in a 34/33/33 split, resampled at every step. Option permutation for the 10-option questions was done ($p{=}0.5$).
  \item \emph{Data augmentation.} Training videos were first concatenated to create longer videos for harder retrieval cases, with mixed-stream clips (combined from different sources) and same-source videos (combined from same data sources). The read budget is varied ($p{=}0.6$) at $K{\in}\{1024, 2048\}$ tokens. Tokens were also augmented with a hard-distractor swap ($p{=}0.5$): 12.5\% of the read's non-evidence tokens are replaced by the highest-scoring non-evidence tokens, while keeping the read size fixed.
  \item The 4k read tokens during training come from the same pipeline used at test time, consisting of the pruned write and the learned selector described above.
\end{itemize}

\begin{table}[!htbp]
  \centering
  \caption{\textbf{Read-adapter training data.} Questions are placed in long streams built by concatenating many source clips; \emph{mixed} streams combine clips from all five sources, \emph{same-source} streams concatenate clips from the same movie or setting so that the read contains many look-alike distractors. MC = multiple choice, OE = open-ended (original format of the dataset; at training time each question is re-formatted during data augmentation).}
  \label{tab:app_rra_data}
  \small
  \begin{tabular}{llrrrr}
    \toprule
    Stream type & Clip source & Questions & MC / OE & Source clips & Streams (h) \\
    \midrule
    Mixed (32--63\,min) & CinePile \cite{rawal2024cinepile}       & 4{,}734 & 3{,}740 / 994 & 2{,}710 & 993 (846\,h) \\
                        & ActivityNet \cite{caba2015activitynet}    & 4{,}283 & 3{,}348 / 935 & 3{,}028 & \\
                        & NExT-QA \cite{xiao2021next}       & 1{,}461 & 1{,}147 / 314 & 1{,}278 & \\
                        & Charades \cite{sigurdsson2016hollywood}      & 1{,}459 & 1{,}145 / 314 & 1{,}406 & \\
                        & YouCook2 \cite{zhou2018towards}      & 1{,}306 & 1{,}022 / 284 & 1{,}065 & \\
    \midrule
    Same-source (18--77\,min) & CinePile (same movie)  & 2{,}000 & 1{,}721 / 279 & 1{,}270 & 220 (179\,h) \\
                              & YouCook2 (same recipe) & 1{,}500 &   505 / 995 & 1{,}301 & 129 (75\,h) \\
    \midrule
    Total & & 16{,}743 & 12{,}628 / 4{,}115 & 10{,}657 & 1{,}342 (1{,}100\,h) \\
    \bottomrule
  \end{tabular}
\end{table}

\begin{table}[!htbp]
  \centering
  \caption{\textbf{800-question retention probe}, raw accuracy and percent of questions still correct among questions correct at 0\,min (paired set of 764 questions both models answered without error). Numbers corresponding to \cref{fig:rra_decay}.}
  \label{tab:app_rra_decay}
  \small
  \begin{tabular}{lccccc|ccccc}
    \toprule
     & \multicolumn{5}{c|}{Raw accuracy} & \multicolumn{5}{c}{Still correct (\%)} \\
    Delay (min) & 0 & 10 & 20 & 30 & 40 & 0 & 10 & 20 & 30 & 40 \\
    \midrule
    Video-SALMONN S                & 56.2 & 48.3 & 46.2 & 46.1 & 43.6 & 100 & 78.6 & 75.1 & 73.9 & 69.2 \\
    \quad + write + select         & 58.8 & 52.0 & 49.6 & 47.3 & 47.9 & 100 & 81.3 & 76.2 & 72.6 & 71.9 \\
    \quad + write + select + read   & \textbf{67.5} & \textbf{62.7} & \textbf{61.3} & \textbf{60.2} & \textbf{60.1} & 100 & \textbf{87.8} & \textbf{85.7} & \textbf{82.9} & \textbf{83.1} \\
    \bottomrule
  \end{tabular}
\end{table}

\paragraph{Cost.}
Relative to Video-SALMONN S, the full method adds up to a maximum of 10\% write time, 30\% read time, 2\% peak GPU memory and 87\,MB of adapter weights. Robust answer retrieval while having higher efficiency (lower read latency) is left for future work.

\end{document}